\documentclass[letterpaper]{article}
\usepackage{aaai2027}
\usepackage[hyphens]{url}
\usepackage{graphicx}
\usepackage{natbib}
\usepackage{caption}
\usepackage{algorithm}
\usepackage{algorithmic}

\usepackage{multirow}

\usepackage{soul}
\usepackage{graphicx}
\usepackage{caption}
\usepackage{cuted}
\makeatletter
\let\aaaiCRorig@makecol\@makecol
\def\@makecol{
  \ifvoid\aaai@thanksins\else
    \setbox\footins\vbox{\boxmaxdepth\@maxdepth\ifvoid\footins\else\unvbox\footins\fi\unvbox\aaai@thanksins}
  \fi
  \ifvoid\aaai@copyrightins\else
    \setbox\footins\vbox{\boxmaxdepth\@maxdepth\ifvoid\footins\else\unvbox\footins\fi\vskip 2pt\unvbox\aaai@copyrightins}
  \fi
  \aaaiCRorig@makecol
}
\makeatother
\usepackage{amsmath,bm ,amssymb}
\usepackage{dsfont}
\usepackage{booktabs}
\usepackage{multirow}
\usepackage[table]{xcolor}
\usepackage{xcolor}

\usepackage{algorithm}
\usepackage{algorithmic}

\usepackage{pifont}
\usepackage{enumitem}
\usepackage{subcaption}
\usepackage{caption}

\usepackage{newfloat}
\usepackage{listings}
\DeclareCaptionStyle{ruled}{labelfont=normalfont,labelsep=colon,strut=off}
\floatstyle{ruled}
\newfloat{listing}{tb}{lst}{}
\floatname{listing}{Listing}

\usepackage{booktabs}
\usepackage[capitalize]{cleveref}
\newcommand{\PaperTitle}{SensitiveSplat}

\title{\PaperTitle: Feed-Forward Controllable 3D Gaussian Splatting via Rendering Sensitivity and Self Distillation}
\author{
Badrinath Singhal\corresponding,
Srihari K G,
Ankit Dhiman,
Venkatesh Babu Radhakrishnan
}

\affiliations{
Vision and AI Lab, Indian Institute of Science, Bangalore, India\\
\{badrinaths, sriharig, ankitd, venky\}@iisc.ac.in\\
\textcolor{blue}{Project Page: \url{https://badrinaths.github.io/SensitiveSplat}}
}

\begin{document}

\maketitle

\begin{strip}
    \centering
    \includegraphics[width=0.95\textwidth]{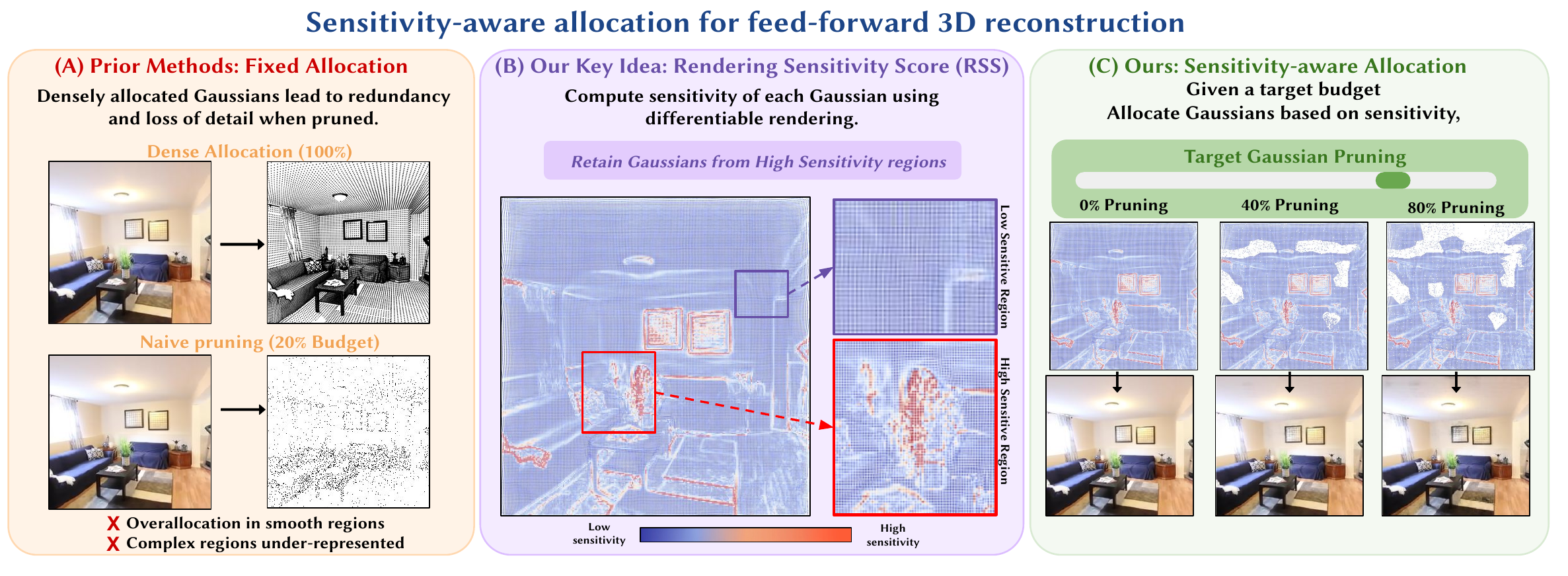}
    \captionof{figure}{Sensitivity-aware budget control. (A) Existing methods rely on dense allocation of 3D Gaussians. (B) Our contribution, the Rendering Sensitivity Score (RSS), computes the sensitivity of each Gaussian to quantify its impact on the rendered image. (C) This enables flexible, sensitivity-aware allocation of 3D Gaussians based on a user-defined target budget.}
    \label{fig:teaser}
\end{strip}

\begin{abstract}
    Feed-forward 3D Gaussian reconstruction has shown remarkable success by enabling rapid scene reconstruction through the direct prediction of fixed number of Gaussian primitives.
    Yet the resulting representations scale with the number of input views rather than the underlying scene complexity, producing redundant Gaussians in dense-view settings and unnecessarily increasing memory, storage, and rendering costs.
    Existing approaches mitigate this through post hoc pruning, but require costly per-scene optimization or rely on heuristic importance measures that fail to capture each Gaussian's true contribution to rendering.
    We introduce \PaperTitle{}, a controllable feed-forward 3D Gaussian framework that enables continuous adjustment of the primitive budget without per-scene optimization.
    Our key contribution is a Rendering Sensitivity Score (RSS), a rendering-aware importance measure that identifies low-contributing Gaussians for principled pruning, while a self-distillation strategy preserves geometric and visual fidelity in the compact representation.
    Across multiple datasets and pruning levels, \PaperTitle{} achieves state-of-the-art reconstruction quality, outperforming prior methods by up to 3 dB PSNR while delivering a 2.4× rendering speedup.
    Moreover, RSS serves as a general-purpose ranking signal that improves existing feed-forward backbones without retraining.
\end{abstract}

\section{Introduction}
\label{sec:intro}

3D Gaussian Splatting (3DGS) achieves impressive reconstruction and rendering quality, but its reliance on costly per-scene optimization limits scalability. Feed-forward methods address this by predicting 3D Gaussian representations from input images in a single forward pass \cite{noposplat, jiang2025anysplat, pixelsplat, mvsplat, zhang2024gaussiangraphnetwork, Sharp2025apple}, enabling optimization-free reconstruction. However, they predict a fixed number of Gaussians per view, allocating uniformly regardless of content. Textureless surfaces such as walls or floors need few primitives, while intricate structures (foliage, thin branches) need many. As input views grow, the total Gaussian count scales proportionally, slowing rendering, raising memory use, and reducing suitability for downstream tasks. This motivates a growing line of work on reducing Gaussian count in feed-forward models.

Existing methods reduce Gaussian count through three broad 
strategies, each limited in the feed-forward setting. First, pruning based methods \cite{lightgaussian, HansonTuPUP3DGS, eagles_compression} rely on geometric heuristics \cite{lightgaussian} or importance scores \cite{HansonTuPUP3DGS} designed for per-scene 3DGS optimization, whose assumptions break down in feed-forward settings lacking iterative refinement or dense supervision. Second, feed-forward-specific approaches reduce Gaussian count via overlap-based removal~\cite{zhang2024gaussiangraphnetwork}, voxelization~\cite{jiang2025anysplat, wang2025volsplat}, frequency-domain re-prediction~\cite{park2025ecosplat, singhal2026adaptivesplat} etc; none measure the influence of individual Gaussians on the rendered output, and they discard primitives that are jointly essential for complex geometry~\cite{GenerativeDensification}. And lastly, token/query-based methods~\cite{an2025c3g, itkin2026globalsplat} uses fixed number of tokens and decodes fixed number of Gaussians per token, producing rigid outputs. Together, these methods share two limitations: none measures per-Gaussian influence, and none provides inference-time control over the primitive budget on top of arbitrary pretrained 
backbones.

\begin{figure}[t]
    \centering
    \includegraphics[width=0.85\linewidth]{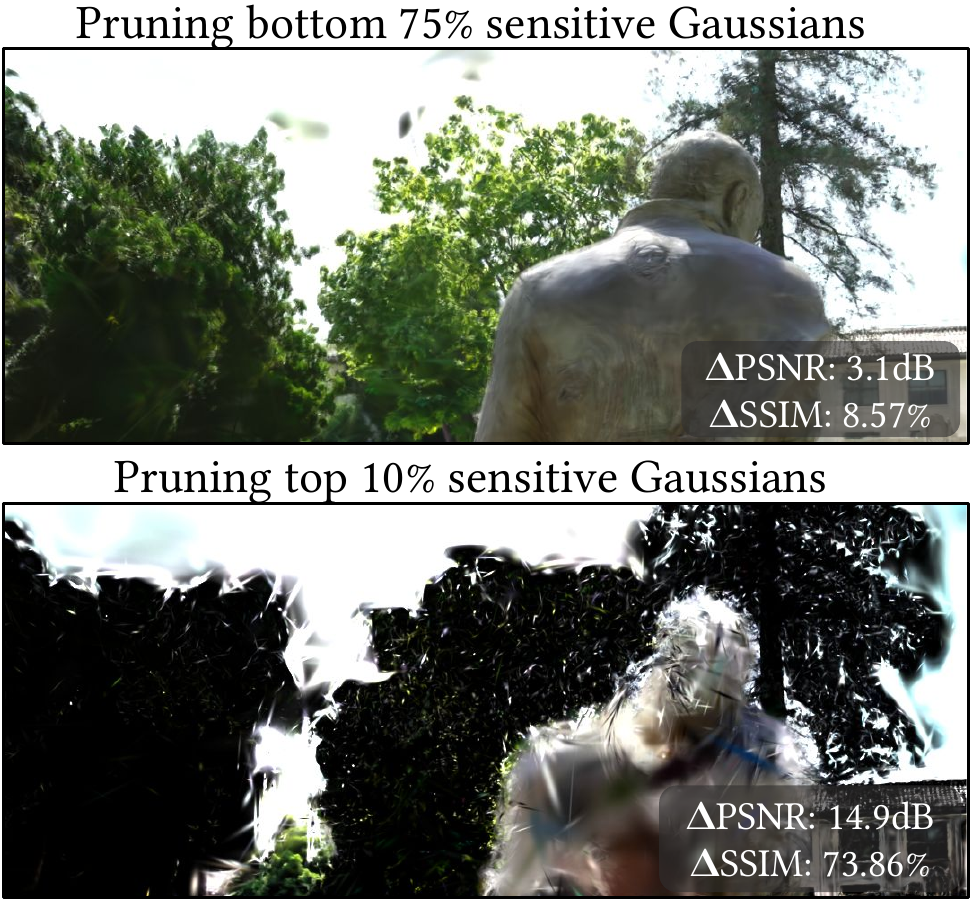}
    \caption{\textbf{RSS-based pruning:} Our sensitivity metric is validated by pruning two distinct sets of Gaussians. Pruning the bottom $75\%$ (low-sensitive) Gaussians (top) results in small degradation. In contrast, pruning top $10\%$ (high-sensitive) Gaussians (bottom) causes severe artifacts.}
    \label{fig:motivation}
\end{figure}

Our central observation is that the rendering function directly measures per-Gaussian importance: if perturbing a Gaussian changes the rendered image, that Gaussian contributes substantially to the reconstruction. We formalize this as the \textit{Rendering Sensitivity Score (RSS)}, magnitude of first order change in rendered image $I^{v}$ relative to perturbation in mean $\mu_i$ of Gaussian $g_i$ summed across context views:

\begin{equation}
S_i= \sum_{(x,y) \in \Omega} \left\{ \left| \frac{\partial I^{v_1}_{x,y}}{\partial \mu_i} \right| + \left| \frac{\partial I^{v_2}_{x,y}}{\partial \mu_i} \right| + \dots + \left| \frac{\partial I^{v_m}_{x,y}}{\partial \mu_i} \right| \right\}
\label{eq:sensitivity}
\end{equation}

where $\Omega$ denotes the image pixel grid and $v_1, \cdots v_m$ the context camera poses. 

While conceptually related to view-space positional gradients in 3DGS, which compute gradients of a reconstruction loss against reference images to guide densification, RSS directly measures rendering influence without reference images in an optimization-free setting. We further show RSS can replace the native pruning criterion of existing feed-forward backbones~\cite{jiang2025anysplat, park2025ecosplat} at matched primitive counts, improving novel view synthesis quality without retraining or architectural changes.

In Figure~\ref{fig:motivation} we demonstrate effectiveness of RSS via toy experiment on optimized 3D Gaussians of Tanks and Temples's \cite{tanksandtemples} Ignatius scene. Removing the bottom $75\%$ Gaussians by RSS costs far less quality than removing the top $10\%$, indicating a small high-RSS subset governs scene fidelity while low-RSS Gaussians contribute marginally. However, RSS alone is a scoring signal. Directly removing low-RSS Gaussians leaves spatial holes in uniformly low-sensitivity regions, and the retained Gaussians, predicted under the assumption that all their neighbors are present, cannot compensate.

To address these limitations, we devise a novel formulation, \PaperTitle{}, that uses RSS to enable controllable Gaussian allocation in feed-forward models. Given input views and a user-specified budget, \PaperTitle{} produces a compact representation in a single forward pass, through three steps. First, since naively removing low-RSS Gaussians would leave spatial holes, we allocate the budget region-wise: the scene is partitioned into homogeneous regions, and each region retains a share of Gaussians proportional to its aggregate importance. Second, because the retained Gaussians were originally predicted to share work with neighbors that the budget removes, we re-predict their parameters through our sensitivity-aware decoder that adapts each retained primitive to the gaps left by pruning. Third, to prevent the decoder from drifting away from the backbone's reliable geometric priors, we regularize its predictions against the backbone through a self-distillation objective. Figure~\ref{fig:teaser} shows an overview of our approach

In summary, our main     contributions are:

$\bullet$ We introduce RSS, a novel metric quantifying each Gaussian's contribution.

$\bullet$ We show that replacing the native pruning rule of feed-forward backbones with RSS-ranked retention at matched primitive count improves quality across all four, with no retraining or architectural change, indicating RSS captures a signal other heuristics only partially recover.

$\bullet$ We propose a Sensitivity Aware Decoder that restores pruned regions using input-view cues and binary masks, improving visual fidelity without scene-specific optimization.

$\bullet$ We use self-distillation guiding retained Gaussians to mimic the rendering outputs of the full Gaussian set.

$\bullet$ Experiments on various datasets demonstrate state-of-the-art performance under aggressive pruning (up to $80\%$), highlighting the framework's efficiency and generality.

\section{Related Work}
\label{sec:relatedwork}

\subsection{3D Gaussian Splatting and Feed-Forward Models}
3DGS~\cite{3dgs_paper} achieved state-of-the-art novel view synthesis with real-time rendering, enabling a rich ecosystem spanning dynamic scene capture \cite{kdeformablegaussians, dynamicgauss, cat4d, dynamicgsmonocularvideo,dhimanalias2026}, faster fitting~\cite{turbogs}, interactive editing \cite{GaussianEditor, ye2025nano3d}, and generative 3D asset creation \cite{trellis1, xiang2025trellis2, bahmani2026lyra, shen2026lyra, gaussianobject}. However, its reliance on dense multi-view inputs and per-scene optimization precludes rapid, optimization-free deployment. Feed-forward methods \cite{MAST3R, wang2025vggt, keetha2026mapanything, wang2025pi3, depthanything3, wang2026vggtomega} instead leverage ViT \cite{vitmodel} backbones to directly regress 3D Gaussian parameters \cite{noposplat, jiang2025anysplat, xu2025resplat, tang2024hisplat, wang2025volsplat, zhang2024gaussiangraphnetwork, xu2024depthsplat} from minimal inputs in a single forward pass, for both static \cite{jiang2025anysplat, noposplat, splatt3r} and dynamic \cite{balice2026poseproblem4dfeedforwardnopo4d, 4dgt, yang2026neoverse} scenes. Token/query-based method \cite{itkin2026globalsplat, li2026tokensplat, an2025c3g} uses a fixed number of tokens and assigns a fixed number of Gaussians per token. Despite their performance, they predict a fixed number of primitives irrespective of scene complexity, overallocating in simple regions and under-representing intricate ones.

\subsection{Pruning 3D Gaussian Primitives}

Pruning 3D Gaussians reduces storage and improves rendering speed. Optimization-based methods identify low-contribution Gaussians via opacity, scale, or ray-hit frequency \cite{eagles_compression, lightgaussian}, second-order reconstruction-error approximations \cite{HansonTuPUP3DGS, HansonSpeedysplat, lee2026gaussianpop, trimminggaussian}, alpha-blending importance \cite{minisplatting}, or image compression \cite{SOG3DGS}, but require iterative per-scene refinement, making them incompatible with the feed-forward setting. Feed-forward-specific approaches instead use post-prediction heuristics such as spatial voxelization \cite{jiang2025anysplat, wang2025volsplat}, overlap-based removal \cite{zhang2024gaussiangraphnetwork}, and multi-view feature compression \cite{wang2025zpressor}. AdaptiveSplat\cite{singhal2026adaptivesplat}, EcoSplat \cite{park2025ecosplat}, offers inference-time control but uses frequency/wavelet transform to discard primitives in low detailed regions. Crucially, none directly measure each Gaussian's contribution to the rendered output, discarding primitives essential for complex geometry. In contrast, our Rendering Sensitivity Score (RSS) is a principled, rendering-grounded importance metric that plugs into any pretrained feed-forward backbone without retraining, enabling continuous user-controllable allocation at inference.

\begin{figure*}[t]
    \centering
    \includegraphics[width=0.9\linewidth]{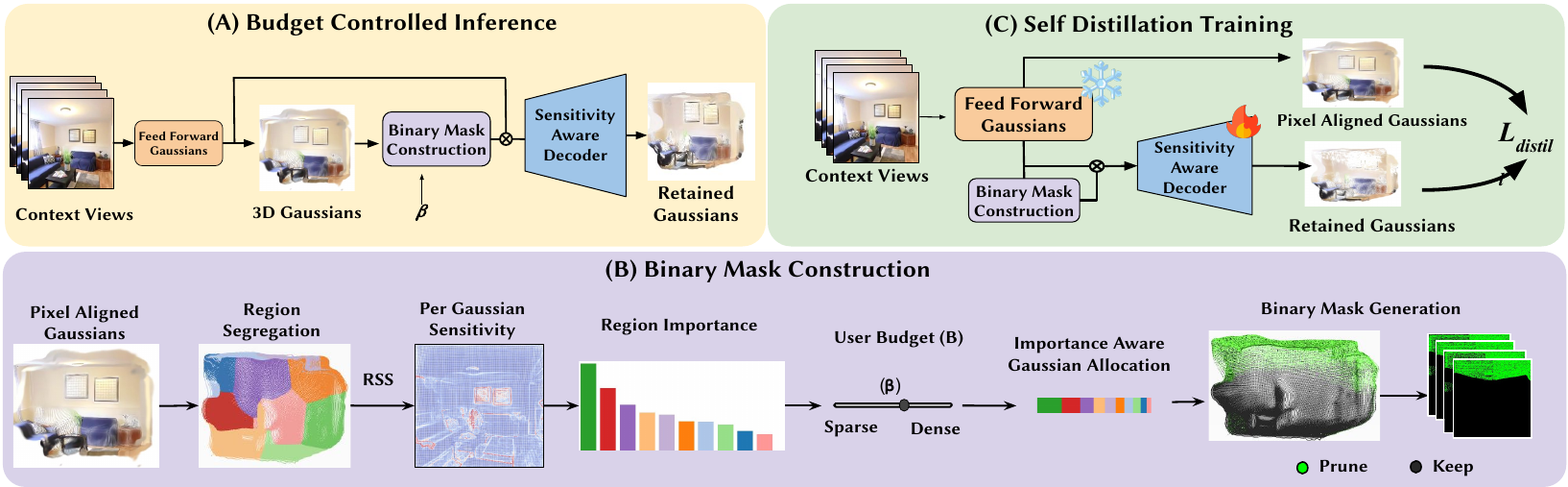}
     \caption{\textbf{Architectural Overview:} \textbf{(a) Inference:} A feed-forward backbone predicts per pixel 3D Gaussians from input views. Sensitivity is computed and a user-specified budget $\beta$ value determines \# 3D Gaussians primitives in a single forward pass. \textbf{(b) Mask construction:} Gaussians are grouped into homogeneous regions, region-level sensitivity guides mask generation under the target budget. \textbf{(c) Self-Distillation:} A decoder refines retained Gaussians using masks, while self-distillation loss preserves geometric and photometric consistency with the pretrained model. }
    \label{fig:pipeline}
\end{figure*}

\section{Method}
\label{sec:method}

We introduce \PaperTitle{}, a controllable feed forward Gaussian framework for multi-view reconstruction. Given the dense Gaussian representation $\mathcal{G}$, our method first maps $\mathcal{G} \to \mathbf{M}$ through RSS-based Mask Creation (Section~\ref{sec:rss_mask_creation}), where binary mask $\mathbf{M}$ specifies which Gaussians are retained in $\mathcal{G}_{\text{ret}}$ under the target budget.
The Sensitivity-Aware Decoder predicts refined attributes for the retained Gaussians using backbone extracted multi-view features $\mathbf{F}$ and the binary mask $\mathbf{M}$ (Section~\ref{sec:sensitivity_aware_decoder}).
Finally, Self Distillation regularizes the refined Gaussian attributes using the pretrained Gaussian estimates to preserve geometric fidelity (Section~\ref{sec:self-distilation}).Figure~\ref{fig:pipeline} shows the overall pipeline.

\textbf{Problem Formulation:}
Given $m$ input views $\{(I_k, v_k)\}_{k=1}^{m}$, where $I_k \in \mathbb{R}^{H \times W \times 3}$  denotes the RGB image and $v_k$ the corresponding camera pose, a pretrained feed-forward model predicts a pixel-aligned set of 3D Gaussians $\mathcal{G}_k$ for each context view. Each view produces $\mathcal{G}_k = \{ g_{k,p} \}_{p=1}^{HW}$, yielding one Gaussian per pixel. 
The global scene representation is defined as $\mathcal{G} = \bigcup_{k=1}^{m} \mathcal{G}_k$, where $|\mathcal{G}| = N = mHW$. Each Gaussian $g_i \in \mathcal{G}$ is parameterized as
$g_i = \{\bm{\mu}_i, \bm{s}_i, \bm{q}_i, \alpha_i, \bm{\rho}_i\}$, where $\bm{\mu}_i \in \mathbb{R}^3$ denotes the 3D mean, $\bm{s}_i \in \mathbb{R}^3$ denotes anisotropic scale, $\bm{q} \in \mathbb{R}^4$ denotes rotation quaternion, $\alpha_i \in [0,1]$ represents opacity, and $\bm{\rho}_i \in \mathbb{R}^{h}$ denotes spherical harmonics coefficients modeling view-dependent color. Given a pruning budget $\beta \in [0,1)$, our objective is to predict a compact set of refined Gaussians $\mathcal{G}_{\mathrm{ret}}$ where $|\mathcal{G}_{\mathrm{ret}}| = 
B = \left\lfloor (1-\beta)N \right\rfloor$, while preserving rendering quality.

\subsection{RSS-based Mask Creation}
\label{sec:rss_mask_creation}

Naively pruning Gaussians based on individual sensitivity scores ignores spatial correlations in the reconstructed scene, leading to structural voids and geometric discontinuities (see Figure~\ref{fig:motivation}). To avoid this, we constrain pruning to operate region-wise: we partition the scene into spatially homogeneous regions, allocate the pruning budget across regions according to their aggregated importance, and retain a small set of anchor Gaussians within each region to maintain spatial coverage. Low-sensitivity regions absorb most of the budget reduction, while high-sensitivity regions remain largely intact.
We partition $\mathcal{G}$ into $K$ regions $\{\mathcal{R}_j\}_{j=1}^K$ via $K$-means clustering over the 3D means $\bm{\mu}_i$, with $\bigcup_{j=1}^K \mathcal{R}_j = \mathcal{G}$ and $\mathcal{R}_j \cap \mathcal{R}_k = \emptyset$ for $j \neq k$.
For each region, we aggregate per-Gaussian RSS $S_{\mathcal{R}_j} = \sum_{g_i \in \mathcal{R}_j} S_i,$
where $S_i$ is the RSS of Gaussian $g_i$ as defined in Equation~\ref{eq:sensitivity}. The regional sensitivity $S_{\mathcal{R}_j}$ quantifies the cumulative contribution of region $\mathcal{R}_j$ and drives per-region budget allocation described next.

\paragraph{\textbf{Binary Mask Construction:}} 
To construct the binary mask under a global budget $B$, we sort the $K$ regions in ascending sensitivity, $S_{\mathcal{R}_1} \le S_{\mathcal{R}_2} \le \dots \le S_{\mathcal{R}_K}$. Rather than discarding entire low-sensitivity regions, which creates severe spatial voids, we preserve a minimal geometric scaffold: starting from the least sensitive region $\mathcal{R}_1$, we retain the top $\gamma |\mathcal{R}_1|$ Gaussians by individual RSS and prune the rest, where $\gamma \in (0,1]$ is a minimal retention ratio. We iterate through the sorted regions until the total unpruned count exactly meets $B$. These retained primitives serve as spatial anchors and are re-predicted with refined parameters to compensate for removed ones, ensuring geometric consistency and coverage under the budget. A binary mask specifies which Gaussians are re-predicted; owing to the backbone's pixel-aligned structure, it is defined per context view $v_i$ as $M_{i,p}=\mathds{1}\left[ g_{i,p} \in \mathcal{G}_{\mathrm{ret}} \right]$, $p \in \{1,\dots,HW\}$. See Figure~\ref{fig:pipeline}(b)

\subsection{Sensitivity-Aware Decoder}
\label{sec:sensitivity_aware_decoder}
After pruning, the retained Gaussians set are in a configuration the backbone was never trained to produce. We refine their parameters with Sensitivity-Aware Decoder $f_\theta$ that re-predicts Gaussian attributes from the multi-view features $\bm{F} = \{\bm{F}_1, \dots, \bm{F}_m\}$, where $\bm{F}_i \in \mathbb{R}^{H \times W \times C}$, and the per-view binary retention masks $\bm{M} = \{\bm{M}_1, \dots, \bm{M}_m\}$. For each view, we concatenate the feature map with its retention mask along the channel dimension, then stack across views:
\begin{flushleft}
\begin{equation*}
\begin{aligned}
\tilde{\bm{F}}_i = \mathrm{Concat}(\bm{F}_i, \bm{M}_i) \in 
\mathbb{R}^{H \times W \times (C+1)}, \\
\tilde{\bm{F}} = \mathrm{Concat}(\tilde{\bm{F}}_1, \dots, 
\tilde{\bm{F}}_m) \in \mathbb{R}^{H \times W \times m(C+1)}.    
\end{aligned}
\end{equation*}
\end{flushleft}
We extend the DPT architecture~\cite{dpt_paper} with a convolutional layer after the fusion stage that maps $\tilde{\bm{F}}$ to a feature tensor in $\mathbb{R}^{H \times W \times mC}$, fusing the mask information with the multi-view features. The fused features are then passed through the output head to predict refined Gaussian attributes $f_\theta(\tilde{\bm{F}}) \rightarrow \mathcal{G}_{\mathrm{ret}}$. Using $\bm{M}$ allows the decoder to redistribute representational capacity toward sparsified regions.

\noindent Given target view $v_t$, we render the predicted Gaussians to obtain $\hat{I}_{v_t}$ and supervise with MSE and perceptual loss:
\begin{equation}
\mathcal{L}_{photometric} = \|I_{v_t} - \hat{I}_{v_t}\|_2^2 + \lambda \cdot \mathrm{LPIPS}(I_{v_t}, \hat{I}_{v_t}),
\label{eq:loss-function}
\end{equation}
where $I_{v_t}$ is the ground truth. To promote test-time controllability, we randomize the pruning budget during training, $\beta \sim \mathcal{U}(0,0.8)$, exposing the decoder to varied sparsity so it generalizes across budgets at inference.

\subsection{Self Distillation}
\label{sec:self-distilation}
Predicting Gaussian parameters under a pruning constraint can drift from the pretrained backbone's reliable estimates. Self-distillation mitigates this by anchoring predictions to the pretrained ones while permitting adaptation:
\begin{equation}
\begin{split}
\mathcal{L}_{\text{distill}} = \sum_{i \in \mathcal{G}_{\mathrm{ret}}} \big[ & (\bm{\mu}_i - \hat{\bm{\mu}}_i)^2 + (\bm{s}_i - \hat{\bm{s}}_i)^2 + (\bm{q}_i - \hat{\bm{q}}_i)^2 \\
& + (\alpha_i - \hat{\alpha}_i)^2 + (\bm{\rho}_i - \hat{\bm{\rho}}_i)^2 \big]
\end{split}
\end{equation}
where $\{\bm{\mu}_i, \bm{s}_i, \bm{q}_i, \alpha_i, \bm{\rho}_i\}$ are from the pretrained model and $\{\hat{\bm{\mu}}_i, \hat{\bm{s}}_i, \hat{\bm{q}}_i, \hat{\alpha}_i, \hat{\bm{\rho}}_i\}$ from $f_\theta$. This keeps geometric structure consistent in unpruned regions while allowing refinement where pruning occurs. The final loss in Equation~\ref{eq:loss-function} becomes:
\begin{equation}
\mathcal{L}_{total} = \mathcal{L}_{photometric} + \lambda_2 \cdot \mathcal{L}_{\text{distill}}
\label{eq:loss-function-withdistillation}
\end{equation}

\subsection{Inference}
At inference, user selects desired sparsity level $\beta \in [0 ,0.8]$. We first estimate $\mathcal{G}$ from the pretrained backbone followed by scene segregation into homogeneous regions $\{\mathcal{R}_j \}_{j=1}^K$. $S_{\mathcal{R}_j}$ is computed for each homogeneous region $\mathcal{R}_j$, followed by Binary Mask Construction $\{ M_i\}_{i=1}^m$ based on sorted homogeneous regions $\{ \mathcal{R}_j\}_{j=1}^K$. The binary mask and multi view features $\bm{F} = \{ \bm{F}_1, \dots , \bm{F}_m\}$ are concatenated to $\tilde{\bm{F}}$ which is used in Sensitivity-Aware Decoder $f_\theta$ to directly predict $B$ 3D Gaussians $\mathcal{G}_{ret}$. 

\section{Experiments}
\label{sec:experiments}

\subsection{Experimental Setup}
\paragraph{\textbf{Implementation Details:}}
For our main experiments, we use NoPoSplat~\cite{noposplat} for 
sparse-view inputs and AnySplat~\cite{jiang2025anysplat} for 
dense-view inputs. Both backbones produce pixel-aligned 3D Gaussians and generalize strongly through their 
MASt3R~\cite{MAST3R}/VGGT~\cite{wang2025vggt} architectures. To 
demonstrate that \PaperTitle{} integrates across 
feed-forward architectures, we further apply it to two additional 
backbones: the recent token/query-based method 
GlobalSplat~\cite{itkin2026globalsplat} and 
MVSplat~\cite{mvsplat}, which requires camera poses as input.
We set $K=100$ for Scene Segregation and $\gamma=0.1$ for Gaussian retention ratio across datasets (ablations provided). We trained the network for $20k$ iterations (or till convergence) using NVIDIA A6000 GPU. We use $\lambda =0.01$ and $\lambda_2 = 0.001$ throughout training.

\textbf{Datasets:} We train and evaluate on three multi-view datasets. Specifically, we use RealEstate10K~\cite{re10kdataset} (indoor, view-diverse scenes), ACID~\cite{acid_dataset} (large-scale outdoor drone scenes), and DL3DV~\cite{dl3dv_dataset} (large-scale multi-view scenes). We additionally report results on the Tanks and Temples dataset~\cite{tanksandtemples} for a harder novel view setting.

\textbf{Evaluation Criteria:} We evaluate novel-view synthesis performance using standard image quality metrics: Peak Signal-to-Noise Ratio (PSNR), Structural Similarity Index (SSIM)~\cite{ssim}, and Learned Perceptual Image Patch Similarity (LPIPS)~\cite{lpips}. 

\textbf{Evaluation Protocol:} We evaluate in both sparse-view and dense-view feed-forward settings. For sparse views, we follow the pixelSplat protocol~\cite{pixelsplat} using two input views. For dense views, we adopt the AnySplat protocol~\cite{jiang2025anysplat} with 6, 9, 16, and 32 view inputs. 
\subsection{Comparison with Baselines}
Direct comparison with existing feed-forward methods is non-trivial, as they target fixed Gaussian prediction and do not support controllable representation. For fair comparison, we organize baselines into two categories: \textit{post-hoc pruning baselines}, which apply an external pruning method to a pretrained feed-forward backbone's output, and \textit{compression baselines}, which natively produce a compact representation. We follow comparison criteria used in EcoSplat\cite{park2025ecosplat} and AdaptiveSplat \cite{singhal2026adaptivesplat, singhal2026gaussiantrimr}.

\textit{Post-hoc pruning baselines:} We prune a pretrained backbone's dense Gaussians to the target budget. As most pruning methods target per-scene 3DGS optimization, we evaluate two configurations: \textit{without fine-tuning}, using pruned primitives directly (preserving the feed-forward property), and \textit{with fine-tuning}, refining via per-scene optimization (recovering quality but violating the feed-forward setting). We pair four sparse-view backbones pixelSplat~\cite{pixelsplat}, MVSplat~\cite{mvsplat}, NoPoSplat~\cite{noposplat}, HiSplat~\cite{tang2024hisplat} and two dense-view backbones GGN~\cite{zhang2024gaussiangraphnetwork}, AnySplat~\cite{jiang2025anysplat} with three pruning methods EAGLES~\cite{eagles_compression}, LightGaussian~\cite{lightgaussian}, PUP3DGS~\cite{HansonTuPUP3DGS}, plus two trivial baselines: random pruning and opacity thresholding.

\textit{Compression-based baseline:} These feed-forward methods produce natively compact representations rather than post-hoc pruning: ZPressor~\cite{wang2025zpressor} and EcoSplat~\cite{park2025ecosplat}. ZPressor exposes no user-controllable budget: its cluster-merging parameter can be varied at inference but does not map smoothly to Gaussian count and collapses beyond $\beta \approx 0.6$. We sweep it to obtain two operating points approximately matching our $\beta = 0.4$ and $\beta = 0.6$, evaluating on the backbones with available ZPressor checkpoints: MVSplat~\cite{mvsplat} on RE10K and DepthSplat~\cite{xu2024depthsplat} on DL3DV. We further evaluate on token/query based methods like C3G \cite{an2025c3g} and GlobalSplat \cite{itkin2026globalsplat} on provided checkpoints which decodes fixed number of 3D Gaussians per token using predefined number of tokens thus making them architecturally rigid. Nevertheless for fair comparison we introduce flexibility by reducing tokens for $\beta=\{0.4, 0.6, 0.8\}$.

\subsection{Plug-in Pruning with RSS}
\label{sec:plug_in_prunning}
So far RSS has been evaluated within our full framework (region-aware allocation, mask-conditioned decoder, self-distillation). To test whether RSS is intrinsic to our pipeline or can replace hand-crafted heuristics in other feed-forward models without retraining, we substitute it for the native pruning criterion in four backbones spanning structurally distinct heuristics, leaving architectures, weights, and rendering untouched: \textit{GGN} (removes Gaussians in inter-view overlap regions), \textit{AnySplat} and \textit{VolSplat} (voxelization, one primitive per voxel), and \textit{EcoSplat} (targets low-frequency regions via the Discrete Fourier Transform). For each, we match the native primitive count and replace only the ranking with RSS.
\subsection{Ablation Study}
To analyze the contribution of each design component, we perform ablation experiments isolating individual modules and evaluating their impact on reconstruction. \textit{Sensitivity Analysis:} Since our method explicitly uses RSS to guide Gaussian allocation, we perform qualitative comparison with baselines focusing on reconstruction trends. \textit{No Binary Mask:} We evaluate the mask's effect by comparing our Sensitivity-Aware Decoder trained with mask against a Gaussian prediction head trained end-to-end without mask. \textit{No Distillation:} We assess self-distillation by training without the distillation objective and measuring reconstruction performance. \textit{Hyperparameters $K$ and $\gamma$:} We analyze the influence of the number of regions $K$ and the retention ratio $\gamma$ controlling the Gaussians preserved per region. Collectively, these ablations demonstrate the importance of each key component in achieving improved performance.

\subsection{Inference Time Analysis}
We evaluate the efficiency of our approach by measuring rendering throughput under different pruning ratios. We render $1000$ novel views for $\beta \in \{0.0, 0.4, 0.5, 0.6, 0.7, 0.8\}$ with $10$ input views and report the average FPS.

\section{Results}
\label{sec:results}

\subsection{Comparisons with Baselines}

\paragraph{\textbf{Quantitative Analysis: }}
Table~\ref{tab:results_hisplat_only} reports sparse-view results on 
ACID and RE10K with per-scene fine-tuning, using 
NoPoSplat~\cite{noposplat} as the backbone for \PaperTitle{} and two 
input views. Table~\ref{tab:results_finetuning_anysplatt_comparison_dl3dv} 
reports dense-view results on DL3DV with per-scene fine-tuning, 
using AnySplat~\cite{jiang2025anysplat} as the backbone. Baselines 
include post-hoc pruning methods and compression-based methods. 
Performance is evaluated at $\beta \in \{0.4, 0.6, 0.8\}$ (following Ecosplat and AdaptiveSplat protocol). The main paper reports results for the best-performing backbone in each setting.
\begin{table}[t]
\centering
\small
\setlength{\tabcolsep}{4pt}
\caption{\textbf{Quantitative results on ACID and RE10K} with post-hoc pruning (with HiSplat backbone) and compression based baselines.
}
\label{tab:results_hisplat_only}
\resizebox{\columnwidth}{!}{%
\begin{tabular}{@{}ll ccc ccc ccc@{}}
\toprule
 & & \multicolumn{3}{c}{$\beta=0.4$} & \multicolumn{3}{c}{$\beta=0.6$} & \multicolumn{3}{c}{$\beta=0.8$} \\ \cmidrule(l){3-5} \cmidrule(l){6-8} \cmidrule(l){9-11} 
$\quad$ & Method & PSNR$\uparrow$ & LPIPS$\downarrow$ & SSIM$\uparrow$ & PSNR$\uparrow$ & LPIPS$\downarrow$ & SSIM$\uparrow$ & PSNR$\uparrow$ & LPIPS$\downarrow$ & SSIM$\uparrow$ \\ \midrule

\multirow{4}{*}{\rotatebox[origin=c]{90}{ACID}} 
 & EAGLES & 19.43 & 0.620 & 0.555 & \cellcolor{orange!40}19.77 & \cellcolor{orange!40}0.605 & \cellcolor{orange!40}0.565 & \cellcolor{orange!40}19.46 & \cellcolor{orange!40}0.618 & \cellcolor{orange!40}0.556 \\
 & LightGauss. & \cellcolor{orange!40}19.79 & \cellcolor{orange!40}0.605 & \cellcolor{orange!40}0.566 & 19.59 & 0.612 & 0.560 & 18.66 & 0.628 & 0.541 \\
 & PUP-3DGS & 19.38 & 0.617 & 0.558 & 18.53 & 0.643 & 0.538 & 18.00 & 0.659 & 0.527 \\
 & Ours & \cellcolor{red!40}22.55 & \cellcolor{red!40}0.288 & \cellcolor{red!40}0.668 & \cellcolor{red!40}21.99 & \cellcolor{red!40}0.313 & \cellcolor{red!40}0.652 & \cellcolor{red!40}20.48 & \cellcolor{red!40}0.371 & \cellcolor{red!40}0.604 \\ \midrule

\multirow{8}{*}{\rotatebox[origin=c]{90}{RE10K}} 
 & EAGLES & 16.53 & 0.598 & 0.556 & 16.40 & 0.606 & 0.552 & 16.24 & 0.614 & 0.547 \\
 & LightGauss. & 16.60 & 0.596 & 0.558 & 16.42 & 0.604 & 0.552 & 16.06 & 0.618 & 0.542 \\
 & PUP-3DGS & 16.47 & 0.601 & 0.558 & 16.08 & 0.618 & 0.543 & 15.59 & 0.638 & 0.529 \\
 & ZPressor & 15.68 & 0.396 & 0.526 & 14.66 & 0.382 & 0.555 & - & - & - \\
 & C3G & \cellcolor{orange!40}17.47 & 0.392 & 0.551 & 13.45 & 0.482 & 0.412 & 9.51 & 0.594 & 0.239 \\
 & GlobalSplat & 14.85 & 0.387 & 0.652 & 11.56 & 0.477 & 0.514 & 8.03 & 0.592 & 0.304 \\
 & EcoSplat & \cellcolor{red!40}22.30 & \cellcolor{orange!40}0.242 & \cellcolor{red!40}0.766 & \cellcolor{orange!40}21.24 & \cellcolor{orange!40}0.273 & \cellcolor{orange!40}0.733 & \cellcolor{orange!40}19.44 & \cellcolor{orange!40}0.321 & \cellcolor{orange!40}0.677 \\
 & Ours & \cellcolor{red!40}22.30 & \cellcolor{red!40}0.223 & \cellcolor{orange!40}0.756 & \cellcolor{red!40}21.55 & \cellcolor{red!40}0.245 & \cellcolor{red!40}0.738 & \cellcolor{red!40}19.69 & \cellcolor{red!40}0.298 & \cellcolor{red!40}0.684 \\ \bottomrule
\end{tabular}%
}
\end{table}

\begin{figure}[t]
    \centering
    \includegraphics[width=0.76\linewidth]{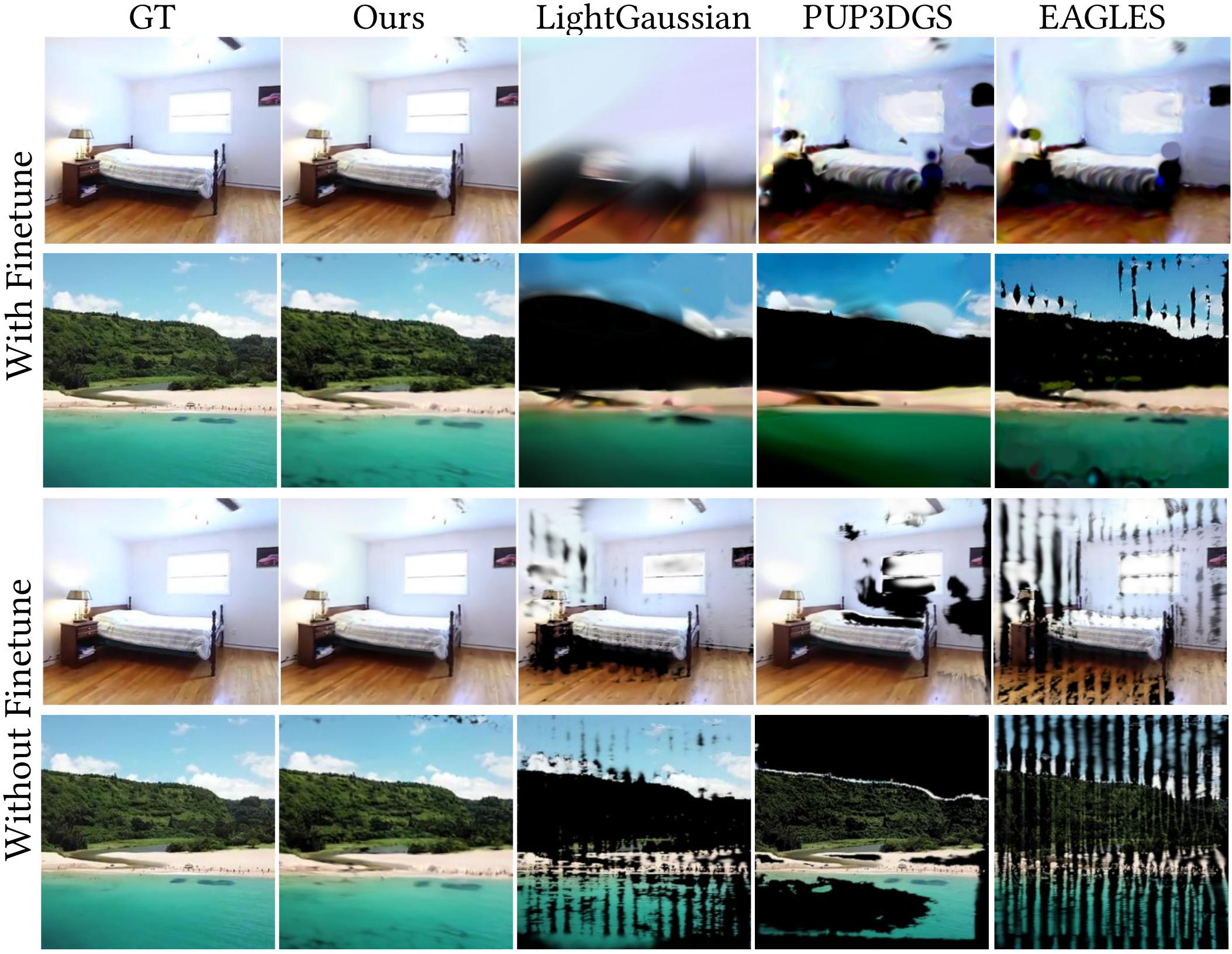}
    \caption{\textbf{Qualitative results on RE10K ($\beta=0.4$) and ACID ($\beta=0.8$)} Baselines exhibit missing-coverage artifacts (black patches) and develop blobby distortions after fine-tuning due to Gaussian expansion. In contrast, our method preserves scene coverage and visual fidelity.}
    \label{fig:combined_results_with_and_without_finetuning}
\end{figure}

\begin{figure}[t]
    \centering
    \includegraphics[width=0.7\linewidth]{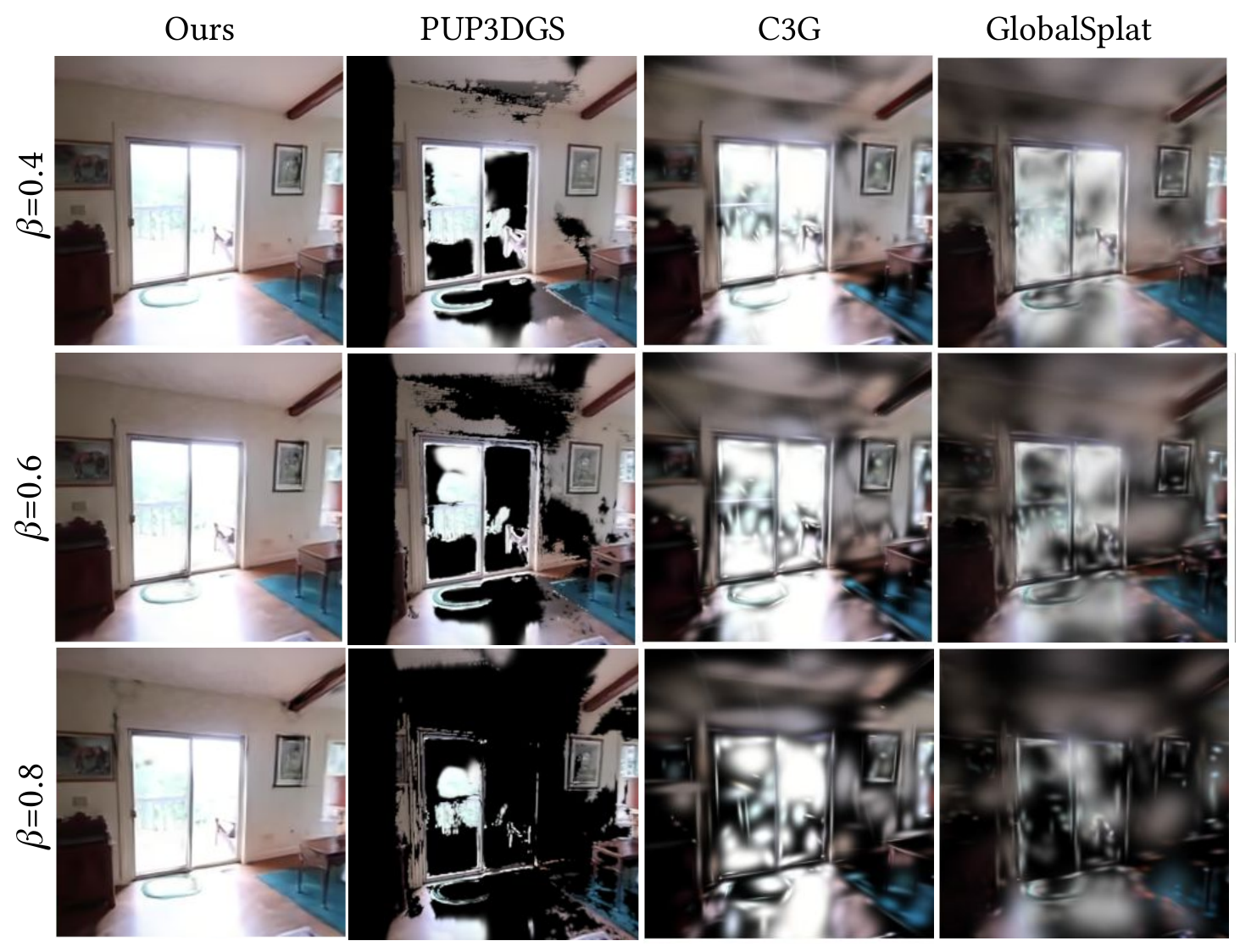}
\caption{\textbf{Qualitative comparison with PUP3DGS and token/query based method at different $\beta$.} Our method preserves detail and structural fidelity, while baselines degrade with blurring and structural distortion at higher $\beta$.}
    \label{fig:re10k_c3g_globalsplat}
\end{figure}

\begin{table}[t]
\centering
\small
\setlength{\tabcolsep}{4pt}
\caption{\textbf{Results on DL3DV dataset: } We use AnySplat as base for dense view evaluation on post-hoc pruning method.}
\label{tab:results_finetuning_anysplatt_comparison_dl3dv}
\resizebox{\columnwidth}{!}{%
\begin{tabular}{@{}llccccccccc@{}}
\toprule
& & \multicolumn{3}{c}{$\beta=0.4$} & \multicolumn{3}{c}{$\beta=0.6$} & \multicolumn{3}{c}{$\beta=0.8$} \\
\cmidrule(lr){3-5} \cmidrule(lr){6-8} \cmidrule(lr){9-11}
$\quad$ & Method & PSNR$\uparrow$ & LPIPS$\downarrow$ & SSIM$\uparrow$ & PSNR$\uparrow$ & LPIPS$\downarrow$ & SSIM$\uparrow$ & PSNR$\uparrow$ & LPIPS$\downarrow$ & SSIM$\uparrow$ \\ \midrule

\multirow{4}{*}{\rotatebox[origin=c]{90}{6 Views}} 
& EAGLES     & 10.46 & 0.68 & 0.24 &  9.21 & 0.69 & 0.19 &  7.69 & \cellcolor{orange!40}0.70 & 0.13 \\
& LightGauss. & \cellcolor{orange!40}11.36 & \cellcolor{orange!40}0.67 & \cellcolor{orange!40}0.26 & \cellcolor{orange!40}10.30 & \cellcolor{orange!40}0.68 & \cellcolor{orange!40}0.22 & \cellcolor{orange!40}9.17 & \cellcolor{orange!40}0.70 & \cellcolor{orange!40}0.18 \\
& PUP3DGS    & 10.75 & \cellcolor{orange!40}0.67 & 0.25 &  9.70 & \cellcolor{orange!40}0.68 & 0.21 &  8.42 & \cellcolor{orange!40}0.70 & 0.16 \\
& \textbf{Ours} & \cellcolor{red!40}19.80 & \cellcolor{red!40}0.38 & \cellcolor{red!40}0.56 & \cellcolor{red!40}19.47 & \cellcolor{red!40}0.44 & \cellcolor{red!40}0.53 & \cellcolor{red!40}19.02 & \cellcolor{red!40}0.51 & \cellcolor{red!40}0.49 \\

\midrule

\multirow{4}{*}{\rotatebox[origin=c]{90}{9 Views}} 
& EAGLES     & 11.38 & 0.66 & 0.29 &  9.81 & 0.68 & 0.23 &  8.15 & 0.70 & 0.16 \\
& LightGauss. & \cellcolor{orange!40}13.25 & \cellcolor{orange!40}0.65 & \cellcolor{orange!40}0.33 & \cellcolor{orange!40}12.27 & \cellcolor{orange!40}0.67 & \cellcolor{orange!40}0.29 & \cellcolor{orange!40}10.87 & \cellcolor{orange!40}0.68 & \cellcolor{orange!40}0.24 \\
& PUP3DGS    & 12.24 & \cellcolor{orange!40}0.65 & 0.31 & 10.75 & \cellcolor{orange!40}0.67 & 0.26 &  9.18 & 0.69 & 0.20 \\ 
& \textbf{Ours} & \cellcolor{red!40}19.14 & \cellcolor{red!40}0.39 & \cellcolor{red!40}0.54 & \cellcolor{red!40}18.94 & \cellcolor{red!40}0.44 & \cellcolor{red!40}0.52 & \cellcolor{red!40}18.66 & \cellcolor{red!40}0.50 & \cellcolor{red!40}0.49 \\

\midrule

\multirow{5}{*}{\rotatebox[origin=c]{90}{16 Views}} 
& EAGLES & 12.79 & 0.66 & 0.34 & 11.03 & 0.67 & 0.28 & 9.00 & 0.69 & 0.21 \\
& LightGauss. & 14.58 & 0.65 & 0.37 & 13.81 & 0.66 & 0.34 & \cellcolor{orange!40}12.38 & \cellcolor{orange!40}0.68 & \cellcolor{orange!40}0.30 \\
& PUP3DGS & 13.85 & 0.66 & 0.35 & 12.40 & 0.66 & 0.31 & 10.49 & \cellcolor{orange!40}0.68 & 0.25 \\
& ZPressor & \cellcolor{orange!40}16.33 & \cellcolor{red!40}0.38 & \cellcolor{red!40}0.53 & \cellcolor{orange!40}12.65 & \cellcolor{orange!40}0.51 & \cellcolor{orange!40}0.37 & --- & --- & --- \\
& \textbf{Ours} & \cellcolor{red!40}18.60 & \cellcolor{orange!40}0.42 & \cellcolor{orange!40}0.49 & \cellcolor{red!40}18.49 & \cellcolor{red!40}0.46 & \cellcolor{red!40}0.48 & \cellcolor{red!40}18.33 & \cellcolor{red!40}0.50 & \cellcolor{red!40}0.46 \\ \midrule

\multirow{5}{*}{\rotatebox[origin=c]{90}{32 Views}} 
& EAGLES & 13.94 & 0.67 & 0.37 & 12.83 & 0.67 & 0.35 & 10.82 & 0.69 & 0.28 \\
& LightGauss. & \cellcolor{orange!40}14.36 & 0.66 & 0.38 & \cellcolor{orange!40}13.84 & 0.67 & \cellcolor{orange!40}0.36 & \cellcolor{orange!40}12.53 & \cellcolor{orange!40}0.68 & \cellcolor{orange!40}0.32 \\
& PUP3DGS & 14.34 & 0.66 & 0.38 & 13.63 & 0.67 & \cellcolor{orange!40}0.36 & 11.94 & 0.69 & 0.31 \\ 
& ZPressor & 13.71 & \cellcolor{orange!40}0.49 & \cellcolor{orange!40}0.39 & 10.56 & \cellcolor{orange!40}0.60 & 0.26 & --- & --- & --- \\
& \textbf{Ours} & \cellcolor{red!40}17.24 & \cellcolor{red!40}0.48 & \cellcolor{red!40}0.45 & \cellcolor{red!40}17.19 & \cellcolor{red!40}0.50 & \cellcolor{red!40}0.44 & \cellcolor{red!40}17.19 & \cellcolor{red!40}0.50 & \cellcolor{red!40}0.44 \\ \bottomrule
\end{tabular}%
}
\end{table}

Across all datasets and pruning levels, our method substantially outperforms post-hoc baselines. On ACID at $\beta=0.4$, EAGLES, LightGaussian, and PUP-3DGS reach $19.43$, $19.79$, and $19.38$\,dB PSNR versus our $22.55$\,dB at lower LPIPS. The gap recurs on RE10K ($\sim$$16.5$\,dB vs. our $22.30$\,dB) and widens in dense-view: on DL3DV, baselines collapse to $8$--$14$\,dB across view counts and pruning ratios while ours holds $17$--$21$\,dB. This stems from a mismatch with the feed-forward setting: built for per-scene optimized 3DGS, these heuristics rely on importance signals accumulated over thousands of iterations that feed-forward backbones never produce. 
For a fair comparison, ZPressor is evaluated only at $\geq 16$ views for DL3DV, following operating regime reported in its original paper~\cite{wang2025zpressor}. On this regime, our method outperforms ZPressor by $2$--$7$\,dB across pruning rates. ZPressor also degrades steeply with increased pruning (a $3$--$4$\,dB drop from $\beta = 0.4$ to $\beta = 0.6$) and does not operate at $\beta = 0.8$, while our method varies by less than $1$\,dB throughout. We attribute these gaps to ZPressor's across-view clustering bottleneck that compresses proportionally more as views or pruning rise.
EcoSplat matches our PSNR at low pruning and trails by under $0.4$\,dB at higher budgets, but we consistently outperform on LPIPS, since its removal of low-frequency Gaussians does not directly measure each Gaussian's contribution. Token/query-based methods such as C3G and GlobalSplat produce a fixed number of tokens and making them controllable (by varying token count at inference) causes their reconstruction quality to degrade sharply ($8-9$\,dB PSNR at $\beta=0.8$) highlighting the importance of \PaperTitle{} to provide flexibility in representation.

\textbf{Qualitative analysis:} Figure~\ref{fig:combined_results_with_and_without_finetuning} show RE10K and ACID comparisons, highlighting two baseline failure modes. (a) Finetuned: pruning removes all Gaussians from some regions, so neighbors expand to fill gaps, producing distorted ``blobby Gaussian'' artifacts that persist even after finetuning. (b) Non-finetuned: empty regions left unadjusted yield ``black patch'' artifacts. Analyzing increasing pruning ratios on single RE10K and ACID scenes, baselines degrade across $\beta=\{0.4, 0.6, 0.8\}$ from poor allocation, whereas \PaperTitle{} readjusts retained Gaussians to preserve structure even at high sparsity. Figure~\ref{fig:re10k_c3g_globalsplat} compares our approach against token/query-based methods (C3G and GlobalSplat) on RE10K, where our method retains fine detail across all pruning ratios while the others degrade into visible distortion, we attribute this failure to architectural rigidity of such methods. We additionally extend our approach to integrate with InstantSplat~\cite{fan2024instantsplat} on the Tanks and Temples dataset~\cite{tanksandtemples} for a harder novel view setting.

\begin{figure}[t]
    \centering
    \includegraphics[width=0.72\linewidth]{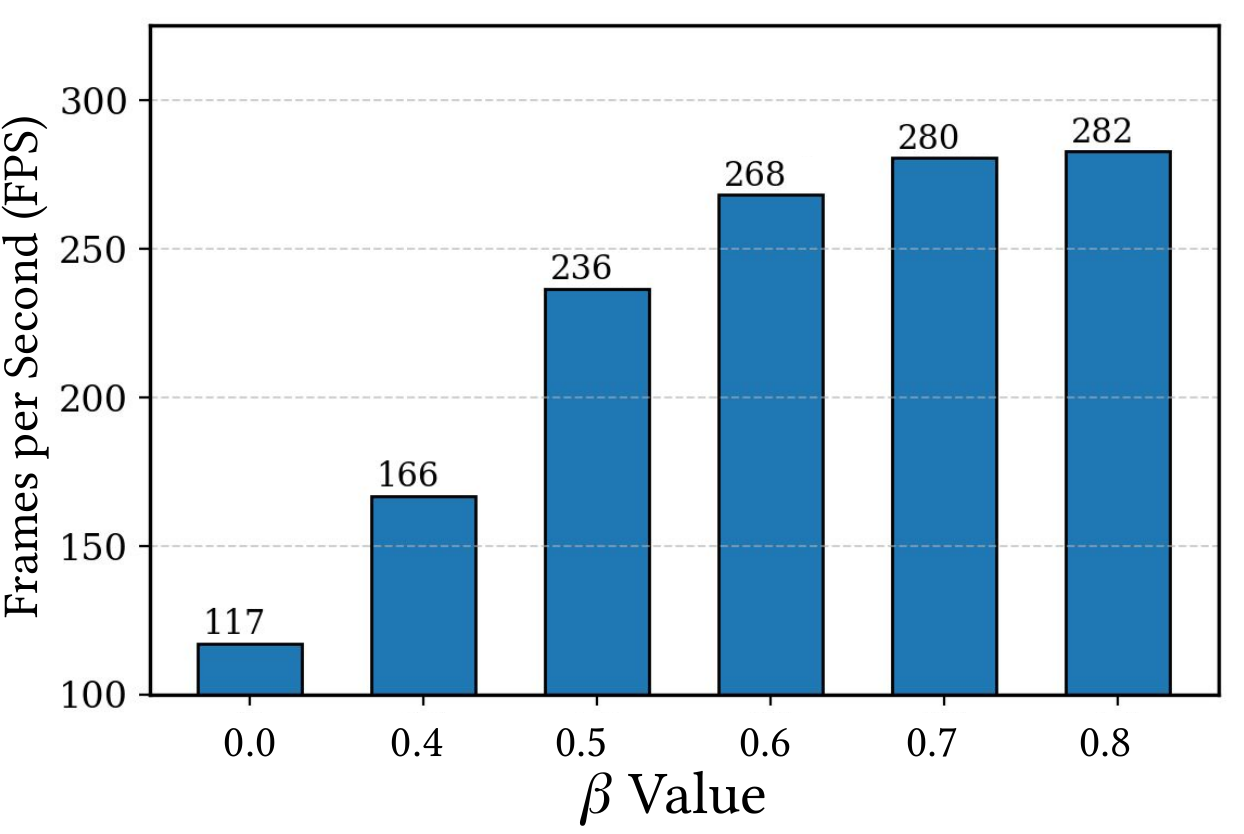}
    \caption{Frame-Per-Second analysis with different strength of $\beta$; consistent increase in FPS as $\beta$ increases demonstrates significant gain in inference time performance.}
    \label{fig:FPS-Combined_mainpaper}
\end{figure}

\begin{figure}[h]
    \centering
    \includegraphics[width=0.8\linewidth]{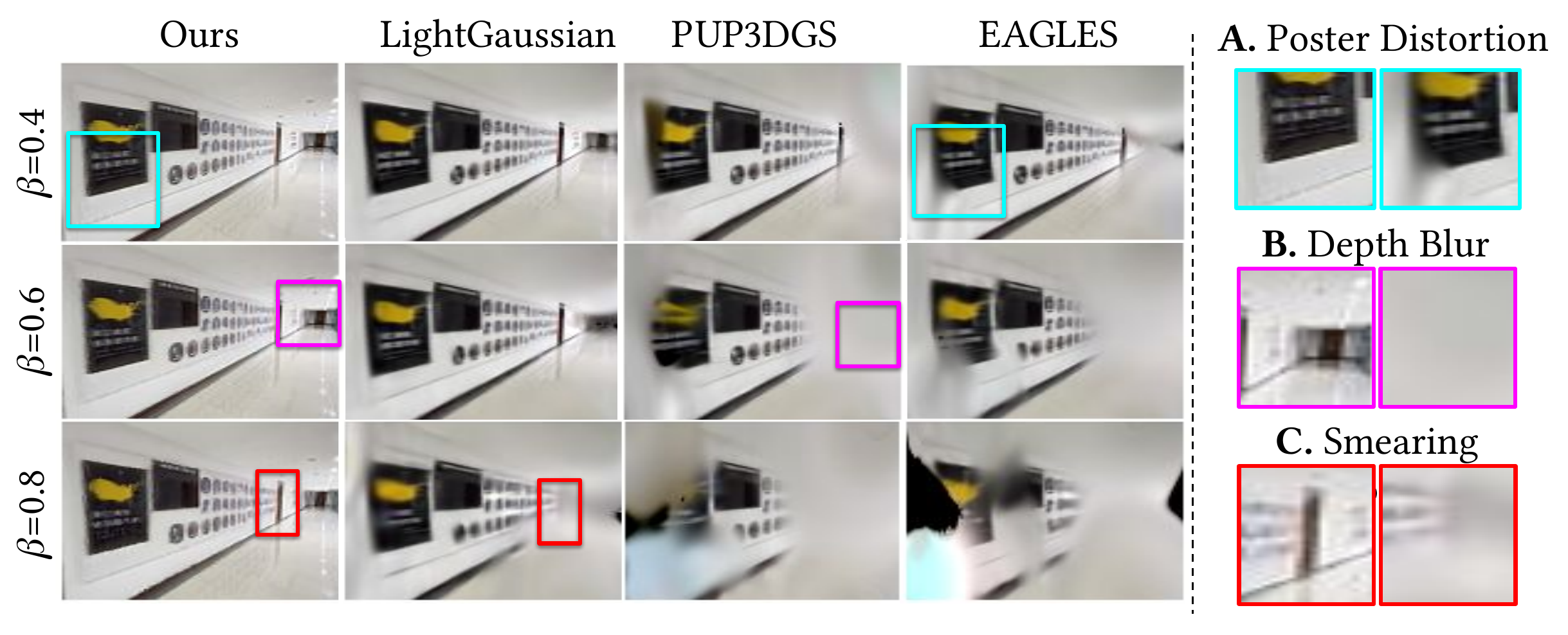}
    \caption{\textbf{Sensitivity Analysis:} As $\beta$ increases, baseline methods exhibit progressive Gaussian removal and oversmoothing, leading to loss of high-frequency detail.}
    \label{fig:texture_analysis_9view}
\end{figure}

\subsection{Plug-in Pruning with RSS}
\label{sec:results_plug_in_prunning}
Table~\ref{tab:dropin} shows the results on replacing the native heuristic with RSS-ranked retention at the same primitive count. On GGN, RSS improves PSNR by up to $1.06$\,dB across all four protocol settings. Whereas on AnySplat and VolSplat, RSS improves PSNR by up to $0.65$dB. On EcoSplat, RSS yields consistent improvement in PSNR and SSIM on RE10K. These results show that RSS captures a signal that hand-crafted spatial, quantization, and frequency-domain heuristics each only partially recover, and that existing methods can be strengthened by substituting RSS as the underlying ranking criterion\textit{ without modifying the backbone, the training procedure, or the inference pipeline}.
\begin{table}[t!]
\centering
\small
\setlength{\tabcolsep}{6pt}
\caption{\textbf{Plug-in Pruning with RSS.} We follow each method's evaluation protocol; primitive counts are matched to each backbone's native pruning rule, and only the pruning criterion changes. EcoSplat is evaluated with $\beta=0.4$}
\label{tab:dropin}
\resizebox{\columnwidth}{!}{%
\begin{tabular}{llc ccc ccc}
\toprule
& & & \multicolumn{3}{c}{Native} & \multicolumn{3}{c}{RSS (Ours)} \\
\cmidrule(lr){4-6} \cmidrule(lr){7-9}
$\quad$ & Dataset & Setting
& PSNR$\uparrow$ & LPIPS$\downarrow$ & SSIM$\uparrow$
& PSNR$\uparrow$ & LPIPS$\downarrow$ & SSIM$\uparrow$ \\
\midrule
\multirow{4}{*}{\rotatebox[origin=c]{90}{GGN}}
   & ACID & 4 views & 26.46 & \cellcolor{red!40}0.17 & 0.78 & \cellcolor{red!40}27.36 & 0.20 & \cellcolor{red!40}0.82 \\
   & ACID & 8 views & 26.94 & \cellcolor{red!40}0.17 & 0.79 & \cellcolor{red!40}26.95 & 0.20 & \cellcolor{red!40}0.81 \\
   & RE10K & 4 views & 24.76 & 0.17 & 0.78 & \cellcolor{red!40}25.69 & 0.17 & \cellcolor{red!40}0.86 \\
   & RE10K & 8 views & 25.15 & 0.16 & 0.79 & \cellcolor{red!40}26.21 & \cellcolor{red!40}0.15 & \cellcolor{red!40}0.87 \\
\midrule
\multirow{4}{*}{\rotatebox[origin=c]{90}{AnySplat}}
   & RE10K & 3 views & 21.351 & 0.15 & 0.55 & \cellcolor{red!40}21.47 & 0.15 & \cellcolor{red!40}0.55 \\
   & RE10K & 6 views & 25.745 & 0.14 & 0.74 & \cellcolor{red!40}26.39 & \cellcolor{red!40}0.13 & \cellcolor{red!40}0.766 \\
   & DL3DV & 16 views &  \cellcolor{red!40}18.63 &  \cellcolor{red!40}0.367 & 0.520 &  \cellcolor{red!40}18.63 &  \cellcolor{red!40}0.367 & \cellcolor{red!40}0.521 \\
   & DL3DV & 32 views &  \cellcolor{red!40}17.03 & \cellcolor{red!40} 0.426 &  \cellcolor{red!40}0.469 &  \cellcolor{red!40}17.03 &  \cellcolor{red!40}0.426 &  \cellcolor{red!40}0.469 \\
\midrule
Vol
   & RE10K & 6 views & 30.97 & 0.079 & 0.938 & \cellcolor{red!40}31.23 & \cellcolor{red!40}0.074 & \cellcolor{red!40}0.940\\
\midrule
Eco
   & RE10K & 2 views & 22.30 & \cellcolor{red!40}0.242 & 0.766 & \cellcolor{red!40}22.38 & 0.263 & \cellcolor{red!40}0.767 \\
\bottomrule
\end{tabular}%
}
\end{table}

\begin{table}[t!]
\centering
\small
\caption{\textbf{Ablation on ACID.} We ablate various components of our method, demonstrating their importance at $\beta=0.8$}
\begin{tabular}{@{}lccc@{}}
\toprule
\multicolumn{1}{c|}{Ablation}           & PSNR$\uparrow$ & LPIPS$\downarrow$ & SSIM$\uparrow$ \\ \midrule
\multicolumn{1}{l|}{No Distillation}    & \cellcolor{orange!40}19.26                  & \cellcolor{orange!40}0.400                      & \cellcolor{orange!40}0.562                   \\
\multicolumn{1}{l|}{No Binary Mask} & 10.32                  & 0.616                      & 0.218                   \\
\multicolumn{1}{l|}{Ours}               & \cellcolor{red!40}20.48         & \cellcolor{red!40}0.371             & \cellcolor{red!40}0.604          \\ \bottomrule

\end{tabular}
\label{tab:withoutmaskanddistillation-ablation_results}
\end{table}
\\
\subsection{Ablation Study}
\label{sec:ablation_result}
\textbf{Sensitivity Analysis: }  Figure~\ref{fig:texture_analysis_9view} presents qualitative comparisons under different pruning strengths controlled by parameter $\beta$ for $9$ views. At $\beta=0.4$, baseline methods exhibit oversmoothing in textured regions. As $\beta$ increases, this effect intensifies, leading to structural degradation and partial removal of scene content. In contrast, our approach preserves scene integrity while maintaining high-frequency texture across regions. 

\noindent
\textbf{Ablation on Self Distillation: } Table~\ref{tab:withoutmaskanddistillation-ablation_results} shows results for the ablation on Self Distillation component indicating degraded reconstruction quality. The self-distillation loss effectively transfers priors from  pretrained feed-forward backbone, guiding the decoder toward stable and geometry-consistent solutions. 

\noindent
\textbf{Importance of Binary Mask: } Table~\ref{tab:withoutmaskanddistillation-ablation_results} shows the ablation for Binary Mask. The mask indicates retained Gaussian positions and provides spatial cues to the decoder. Without it, the network cannot distinguish between pruned and retained regions, resulting in collapsed geometry and near-zero reconstruction scores. The mask is essential for localized refinement and fine-grained control. 
Distillation provides gains, adding the binary mask further improves performance, showing that both components are complementary and necessary.

\subsection{Inference Time Analysis}
Figure~\ref{fig:FPS-Combined_mainpaper} shows that rendering throughput increases monotonically with $\beta$, yielding up to a $2.4\times$ speedup at $\beta = 0.8$ relative to $\beta=0$. By systematically eliminating low-sensitivity Gaussians, our method significantly reduces the rendering cost while preserving structural fidelity.

\section{Conclusion}
We presented \PaperTitle{}, a controllable feed-forward 3D Gaussian framework using RSS and self-distillation. It operates on any backbone and supports continuous, user-specified budgets at inference. Beyond our framework, RSS is a general-purpose ranking signal: substituting it for the native pruning criterion of existing feed-forward models improves reconstruction quality without retraining. Our method achieves state-of-the-art results in sparse and dense-view settings. RSS computation takes about $18\%$ of inference time; future work will estimate RSS without a differentiable renderer, extending it to non-differentiable pipelines.

\section*{Acknowledgments}

We thank Anudeep A.S. and Miroojin Bakshi for their valuable feedback and suggestions that helped improve the manuscript. We also thank Aakash Kumar Singh and Sreehari Iyer for their contributions to the experiments. This work is partially supported by the Qualcomm Innovation Fellowship, and Badrinath is supported by the TCS Research Scholar program.

{\small
\bibliography{aaai2027}
}

\clearpage
\clearpage
\appendix
\pagenumbering{arabic} 

\renewcommand{\thepage}{\Alph{section}-\arabic{page}}
\renewcommand{\thesection}{\Alph{section}}
\renewcommand{\thefigure}{\Alph{figure}}
\renewcommand{\thetable}{\Alph{table}}
\setcounter{section}{0}
\setcounter{figure}{0}
\setcounter{table}{0}
\setcounter{page}{1}

\section*{Table of Contents}
\vspace{0.5em}
\noindent
\begin{tabular}{@{}p{0.38\linewidth} p{0.58\linewidth}@{}}
\toprule
\textbf{Section} & \textbf{Description} \\
\midrule
\textcolor{red}{A. Additional Results} & 
Further Quantitative and qualitative evaluation of pruning performance on RE10K and ACID, comparing "With Finetuning" and "Without Finetuning" regimes. \\
\addlinespace[0.8em]
\textcolor{red}{B. Additional Baselines} & 
Comparison against stronger baselines constructed by integrating existing pruning heuristics (EAGLES, LightGaussian, PUP-3DGS) with our Sensitivity-Aware Decoder. \\
\addlinespace[0.8em]
\textcolor{red}{C. Comparison of Sensitivity with 3DGS} & 
Comparison of our sensitivity metric with 3DGS viewspace positional gradients. \\
\addlinespace[0.8em]
\textcolor{red}{D. Additional Ablations} & 
Ablation studies analyzing the specific contributions of the Self-Distillation loss and the Contextual Mask. \\
\addlinespace[0.8em]
\textcolor{red}{E. Multi View Input} & 
Evaluation of the framework's generalization to multi-view settings on the Tanks and Temples dataset. \\
\addlinespace[0.8em]
\textcolor{red}{F. Algorithm} & 
Detailed pseudocode for the One-Shot Sensitivity-Guided Pruning and refinement procedure. \\
\addlinespace[0.8em]
\textcolor{red}{G. Rendering Speed Analysis} & 
Computational efficiency analysis, reporting Frames Per Second (FPS) improvements and generation latency. \\
\addlinespace[0.8em]
\textcolor{red}{H. Results on Add. Backbones} & 
Performance verification on two additional feed-forward backbones: pixelSplat and MVSplat. \\
\addlinespace[0.8em]
\textcolor{red}{I. Qualitative Results} & 
Extended visual comparisons for baselines and visualizations of hyperparameter ablations (Region count $K$ and Retention ratio $\gamma$). \\
\bottomrule
\end{tabular}

\section{Additional Results}
\label{sec:additional-results}

\paragraph{With Finetuning: } We additionally evaluate all pruning baselines in a setting where the remaining Gaussians are fine-tuned after pruning. Table~\ref{tab:results_re10k_comparison_withfinetune} and Table~\ref{tab:results_finetuningacid_comparison_main_finetune} reports detailed results on RE10K and ACID for both NoPoSplat and HiSplat backbones. Even with full finetuning, existing pruning methods remain significantly below our approach across all pruning levels.

\begin{table}
\begin{minipage}{\linewidth}
\centering
\setlength{\tabcolsep}{6pt}
\captionof{table}{\textbf{Results on RE10K with fine-tuning}  Fine-tuning remaining Gaussians fails to recover scene quality, as primitives expand to fill pruned regions, leading to "blobby" artifacts.
}
\resizebox{\linewidth}{!}{
\begin{tabular}{ll ccc ccc ccc}
\toprule
& & \multicolumn{3}{c}{$\beta=0.4$} & \multicolumn{3}{c}{$\beta=0.6$} & \multicolumn{3}{c}{$\beta=0.8$} \\
\cmidrule(lr){3-5} \cmidrule(lr){6-8} \cmidrule(lr){9-11}
$\quad$ & Method & PSNR$\uparrow$ & LPIPS$\downarrow$ & SSIM$\uparrow$ & PSNR$\uparrow$ & LPIPS$\downarrow$ & SSIM$\uparrow$ & PSNR$\uparrow$ & LPIPS$\downarrow$ & SSIM$\uparrow$ \\
\midrule
\multirow{5}{*}{\rotatebox[origin=c]{90}{NoPoSplat}} 
& Random         & 4.87 & 0.713 & 0.006 & 4.86 & 0.717 & 0.005 & 4.86 & 0.714 & 0.005 \\
& Opacity        & 4.87 & 0.714 & 0.005 & 4.86 & 0.714 & 0.005 & 4.86 & 0.715 & 0.005 \\
& EAGLES         & 11.02 & \cellcolor{orange!40}0.573 & 0.415 & 10.85 & \cellcolor{orange!40}0.588 & 0.399 & 10.53 & 0.615 & 0.367 \\
& LightGaussian  & 10.19 & 0.625 & 0.394 & 10.28 & 0.625 & 0.397 & 10.37 & 0.623 & 0.398 \\
& PUP-3DGS       & 10.30 & 0.600 & 0.371 & 9.74  & 0.623 & 0.332 & 8.77  & 0.657 & 0.263 \\
\addlinespace[0.5em]
\multirow{3}{*}{\rotatebox[origin=c]{90}{HiSplat}}   
& EAGLES         & 16.53 & 0.598 & 0.556 & 16.40 & 0.606 & \cellcolor{orange!40}0.552 & \cellcolor{orange!40}16.24 & \cellcolor{orange!40}0.614 & \cellcolor{orange!40}0.547 \\
& LightGaussian  & \cellcolor{orange!40}16.60 & 0.596 & \cellcolor{orange!40}0.558 & \cellcolor{orange!40}16.42 & 0.604 & \cellcolor{orange!40}0.552 & 16.06 & 0.618 & 0.542 \\
& PUP-3DGS       & 16.47 & 0.601 & \cellcolor{orange!40}0.558 & 16.08 & 0.618 & 0.543 & 15.59 & 0.638 & 0.529 \\
\midrule
\textbf{Ours} & & \cellcolor{red!40}22.30 & \cellcolor{red!40}0.223 & \cellcolor{red!40}0.756 & \cellcolor{red!40}21.55 & \cellcolor{red!40}0.245 & \cellcolor{red!40}0.738 & \cellcolor{red!40}19.69 & \cellcolor{red!40}0.298 & \cellcolor{red!40}0.684 \\
\bottomrule
\end{tabular}
}

\label{tab:results_re10k_comparison_withfinetune}
\vspace{20pt}
\end{minipage}

\end{table}

\begin{table}
\centering
\setlength{\tabcolsep}{4pt}
\caption{\textbf{Results on ACID with fine-tuned pruning Gaussians.}
Fine-tuning the remaining Gaussians after pruning fails to recover scene continuity; instead, surviving primitives expand to fill removed regions, producing characteristic "blobby" artifacts.
}
\resizebox{\linewidth}{!}{
\begin{tabular}{ll ccc ccc ccc}
\toprule
& & \multicolumn{3}{c}{$\beta=0.4$} & \multicolumn{3}{c}{$\beta=0.6$} & \multicolumn{3}{c}{$\beta=0.8$} \\
\cmidrule(lr){3-5} \cmidrule(lr){6-8} \cmidrule(lr){9-11}
Base & Method & PSNR$\uparrow$ & LPIPS$\downarrow$ & SSIM$\uparrow$ & PSNR$\uparrow$ & LPIPS$\downarrow$ & SSIM$\uparrow$ & PSNR$\uparrow$ & LPIPS$\downarrow$ & SSIM$\uparrow$ \\
\midrule
\multirow{5}{*}{\rotatebox[origin=c]{90}{NoPoSplat}} 
& Random         & 6.00 & 0.735 & 0.010 & 6.00 & 0.735 & 0.008 & 5.90 & 0.734 & 0.008 \\
& Opacity        & 5.97 & 0.734 & 0.010 & 5.96 & 0.735 & 0.009 & 5.93 & 0.734 & 0.007 \\
& EAGLES         & 11.12 & \cellcolor{orange!40}0.592 & 0.345 & 10.84 & 0.617 & 0.316 & 10.32 & 0.656 & 0.265 \\
& LightGaussian  & 10.61 & 0.639 & 0.343 & 10.71 & 0.637 & 0.346 & 10.84 & 0.632 & 0.350 \\
& PUP-3DGS       & 9.67  & 0.640 & 0.266 & 8.62  & 0.673 & 0.204 & 7.72  & 0.705 & 0.138 \\
\midrule
\multirow{3}{*}{\rotatebox[origin=c]{90}{HiSplat}}   
& EAGLES         & 19.43 & 0.620 & 0.555 & \cellcolor{orange!40}19.77 & \cellcolor{orange!40}0.605 & \cellcolor{orange!40}0.565 & \cellcolor{orange!40}19.46 & \cellcolor{orange!40}0.618 & \cellcolor{orange!40}0.556 \\
& LightGaussian  & \cellcolor{orange!40}19.79 & 0.605 & \cellcolor{orange!40}0.566 & 19.59 & 0.612 & 0.560 & 18.66 & 0.628 & 0.541 \\
& PUP-3DGS       & 19.38 & 0.617 & 0.558 & 18.53 & 0.643 & 0.538 & 18.00 & 0.659 & 0.527 \\
\midrule
\textbf{Ours} & & \cellcolor{red!40}22.55 & \cellcolor{red!40}0.288 & \cellcolor{red!40}0.668 & \cellcolor{red!40}21.99 & \cellcolor{red!40}0.313 & \cellcolor{red!40}0.652 & \cellcolor{red!40}20.48 & \cellcolor{red!40}0.371 & \cellcolor{red!40}0.604 \\
\bottomrule
\end{tabular}
}
\label{tab:results_finetuningacid_comparison_main_finetune}
\end{table}

\begin{figure*}
\includegraphics[width=\linewidth, height=0.30\textheight, ]{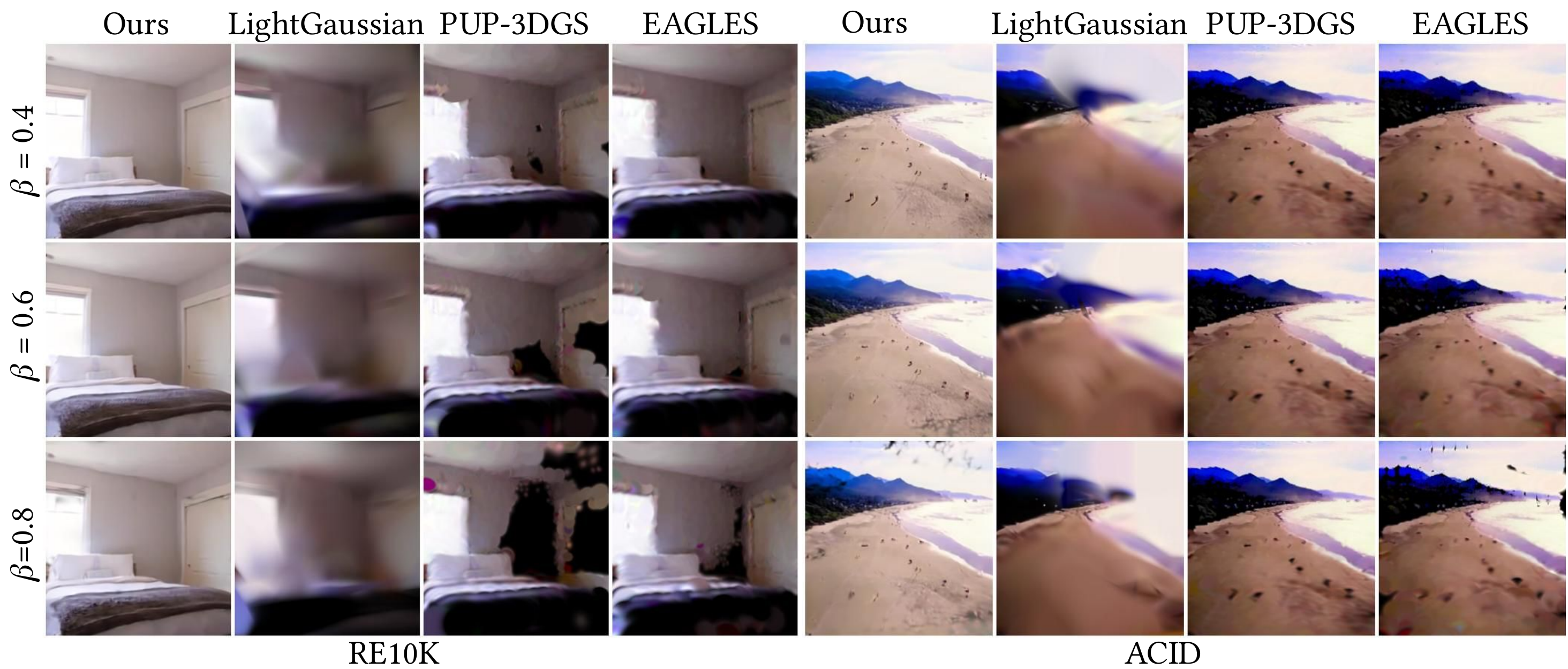}
\captionof{figure}{\textbf{Qualitative comparison of pruning under different $\beta$ for RE10K and ACID dataset using HiSplat as backbone.} Our method faithfully represents the scene, while baseline methods exhibit progressively degrading coverage as the $\beta$ strength increases.}
\label{fig:GradualPruning_HiSplat_RE10K_ACID_withfinetuning}
\end{figure*}

\begin{figure*}
\centering
\begin{subfigure}[t]{0.49\linewidth}
    \centering
    \includegraphics[width=0.95\linewidth, height=0.23\textheight,]{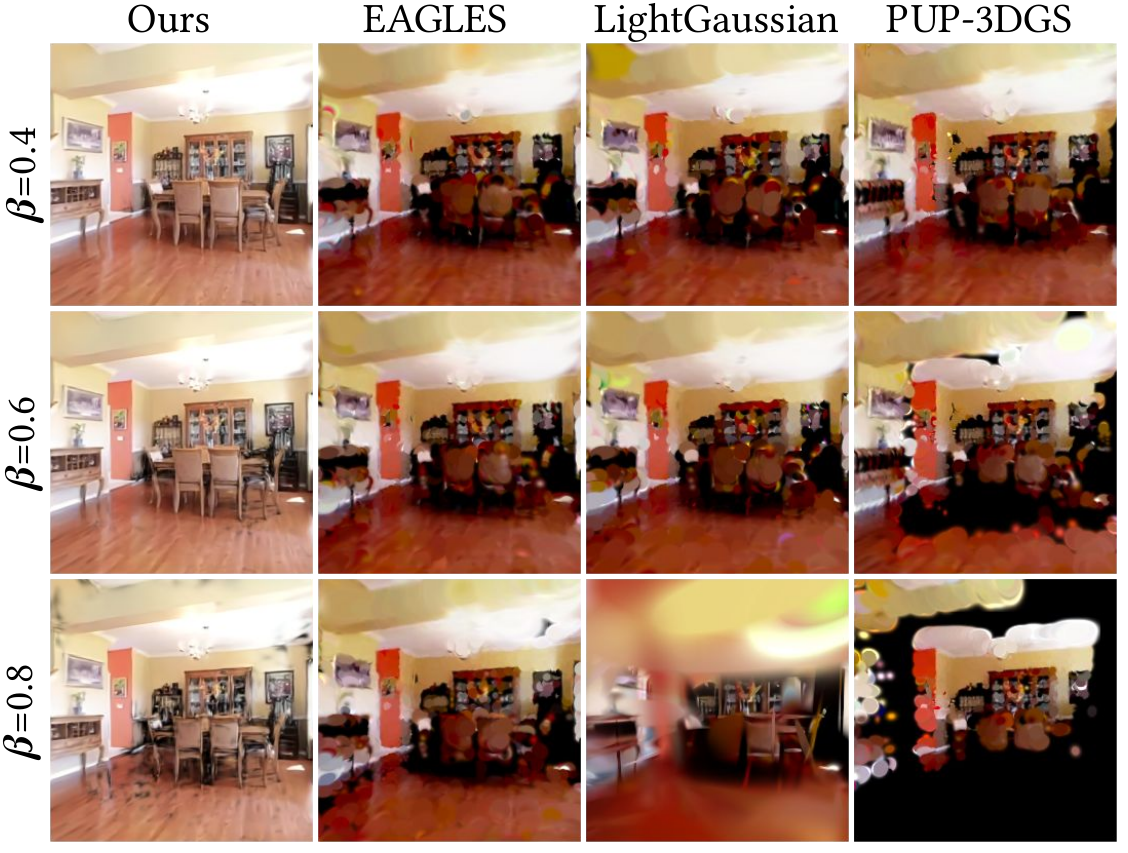}
    \caption{}
    \label{fig:re10k_nopo_ft}
\end{subfigure}
\hfill
\begin{subfigure}[t]{0.49\linewidth}
    \centering
    \includegraphics[width=0.95\linewidth, height=0.23\textheight,]{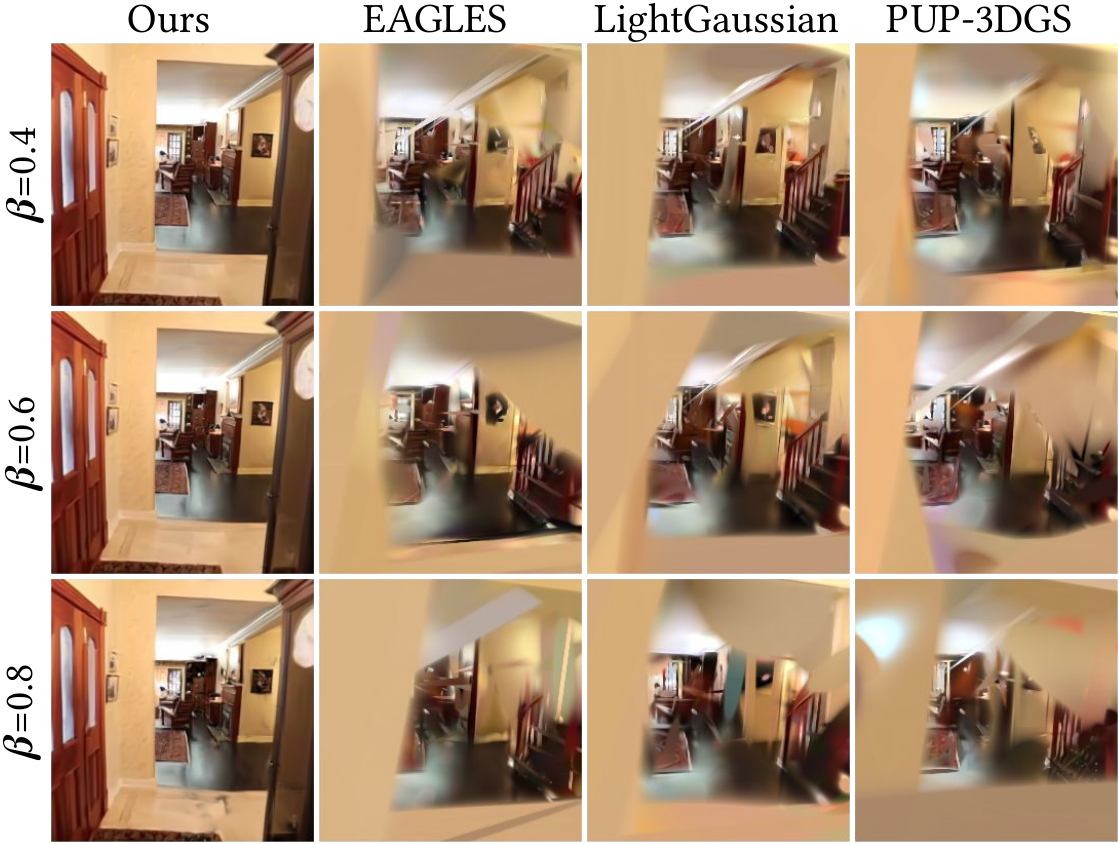}
    \caption{}
    \label{fig:re10k_hi_ft}
\end{subfigure}

\vspace{0.3em}

\begin{subfigure}[t]{0.49\linewidth}
    \centering
    \includegraphics[width=0.95\linewidth, height=0.23\textheight,]{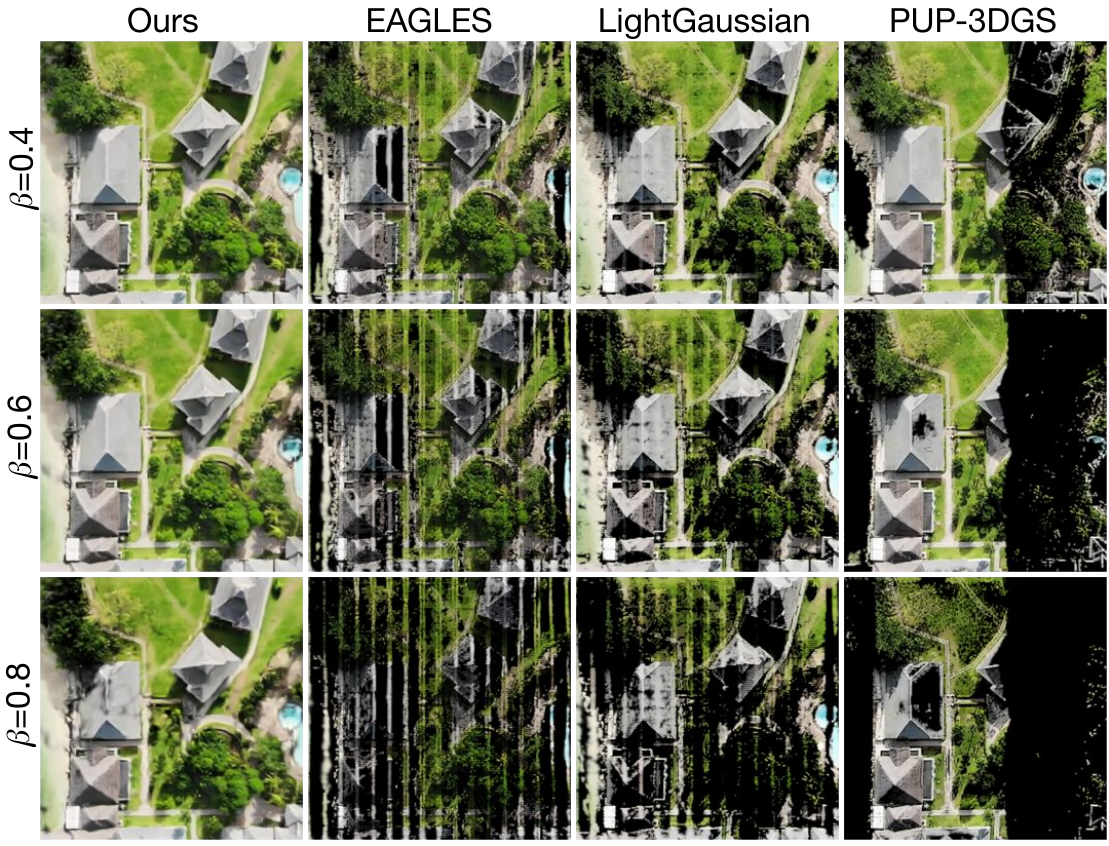}
    \caption{}
    \label{fig:acid_nopo_woft}
\end{subfigure}
\hfill
\begin{subfigure}[t]{0.49\linewidth}
    \centering
    \includegraphics[width=0.95\linewidth, height=0.23\textheight,]{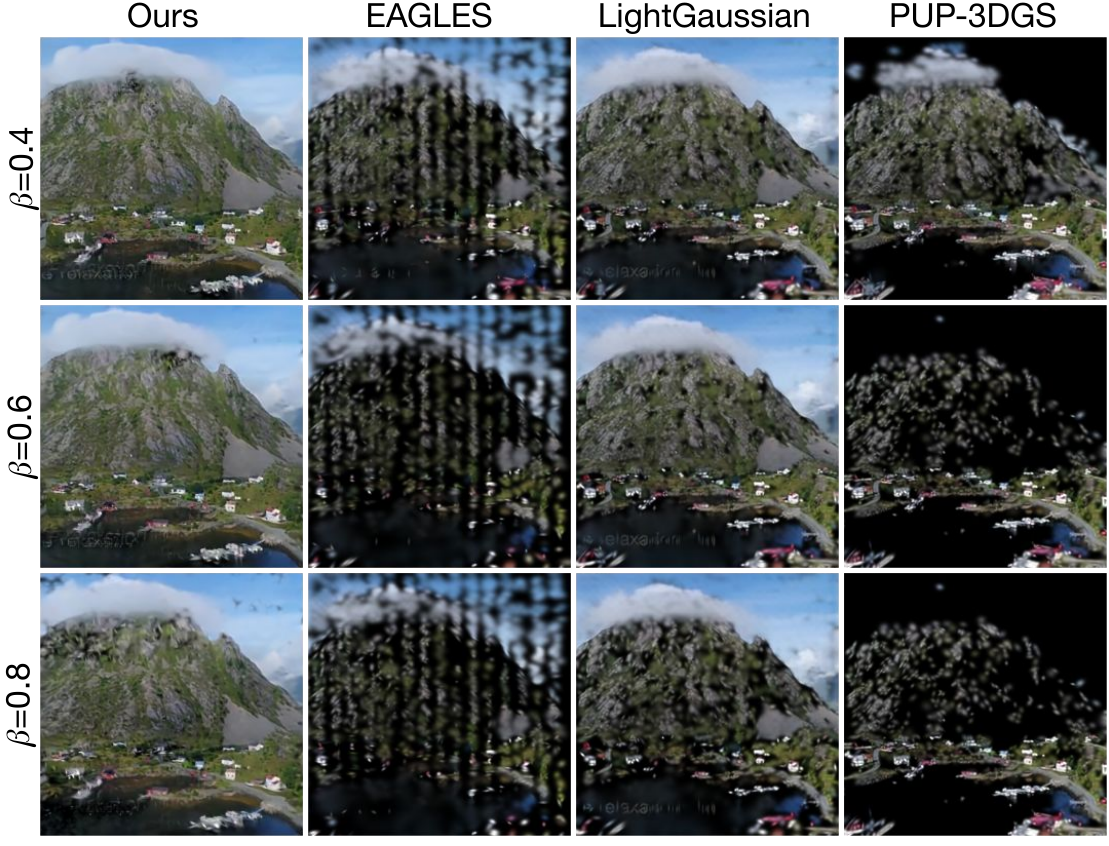}
    \caption{}
    \label{fig:acid_hi_woft}
\end{subfigure}

\caption{\textbf{Qualitative Comparison} across $\beta \in \{0.4, 0.6, 0.8\}$ on Re10K and ACID datasets. Baselines on NoPoSplat exhibit discoloration and ``blobby'' artifacts (a, c); baselines on HiSplat show blur, dark patches, and geometric distortion (b, d).  Our method maintains structural coherence and visual fidelity throughout. Baselines are fine-tuned in Figure~\ref{fig:re10k_nopo_ft} and Figure~\ref{fig:re10k_hi_ft}, and not fine-tuned in Figure~\ref{fig:acid_nopo_woft} and Figure~\ref{fig:acid_hi_woft}}
\label{fig:with_and_wo_finetuning_analysis}
\end{figure*}

\begin{figure*}
    \centering
    \includegraphics[width=0.85\linewidth]{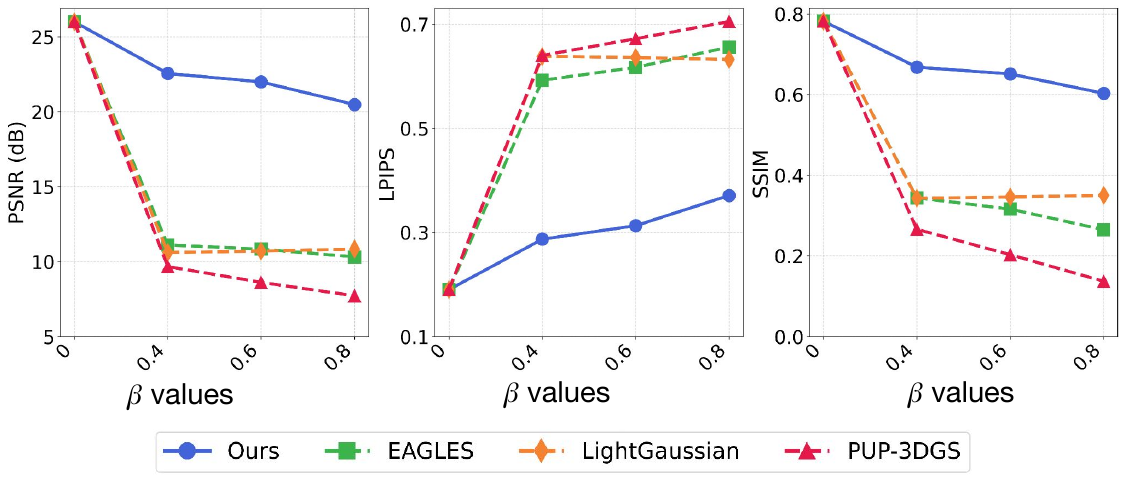}
    \caption{\textbf{Sensitivity analysis on ACID with finetuning} Across all metrics, our method consistently outperforms baselines (EAGLES, LightGaussian, PUP-3DGS) at all pruning levels. While baselines exhibit sharp performance drops at lower budgets due to coverage failures, our sensitivity-guided approach maintains structural integrity and smooth scaling, even after post-pruning finetuning.}
    \label{fig:sensitivity_withfinetune_acid_plots_horizontal}
\end{figure*}

\begin{figure*}
    \centering
    \includegraphics[width=0.85\linewidth]{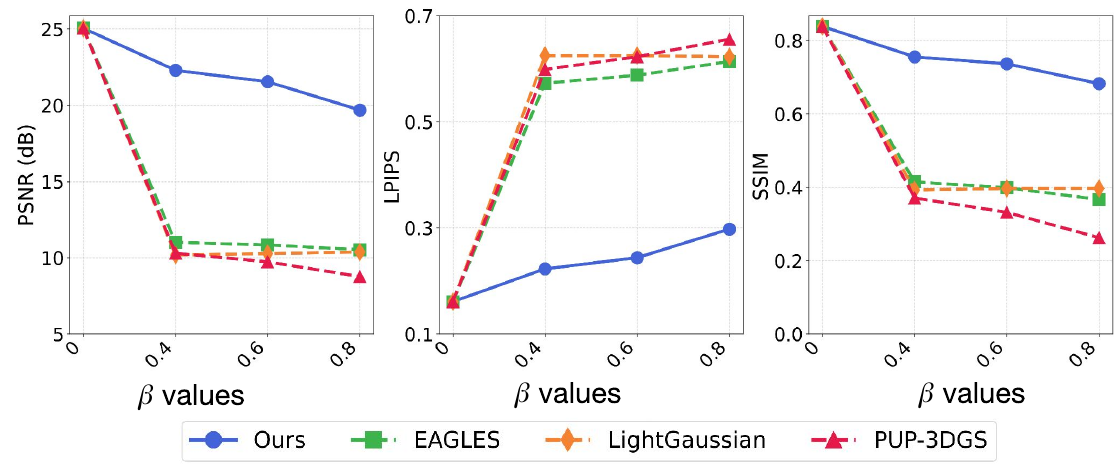}
    \caption{\textbf{Sensitivity analysis on RE10K with post-pruning fine-tuning} Our sensitivity-guided approach yields stable, monotonic quality improvements as the Gaussian budget increases. In contrast, baselines suffer from severe artifacts and abrupt performance drops at lower budgets, indicating the removal of structurally critical splats. These coverage gaps remain irreversible even after fine-tuning, validating region-aware sensitivity as a superior pruning criterion.}
    \label{fig:sensitivity_withfinetune_re10k_plots_horizontal}
\end{figure*}

This behavior is consistent with the qualitative trends shown in Figure~\ref{fig:GradualPruning_HiSplat_RE10K_ACID_withfinetuning} on the ACID dataset, where pruning heuristics such as EAGLES, LightGaussian, and PUP-3DGS often remove all Gaussians in large contiguous regions. During finetuning, the surviving Gaussians attempt to compensate by expanding their scales to fill these holes, producing the characteristic “blobby” and over-smoothed artifacts. The qualitative comparison in Figure~\ref{fig:with_and_wo_finetuning_analysis} (Figure~\ref{fig:re10k_nopo_ft} and Figure~\ref{fig:re10k_hi_ft}) illustrates how this failure intensifies as pruning becomes more aggressive: fine detail collapses, surfaces lose structure, and major parts of the scene become washed out.
Quantitatively, this failure mode prevents baselines from recovering meaningful geometry: at $\beta=0.8$, even after optimization, they remain more than \textbf{4 dB} PSNR below our method and exhibit substantially worse LPIPS and SSIM. In contrast, our sensitivity-guided approach retains a small fraction of Gaussians in each spatial region, providing a minimal geometric scaffold that the decoder can refine during optimization. This preserves local support and enables genuine recovery of pruned content, yielding strong reconstruction quality even under extreme sparsity. Figure~\ref{fig:sensitivity_withfinetune_acid_plots_horizontal} and Figure~\ref{fig:sensitivity_withfinetune_re10k_plots_horizontal} show the trends in reconstruction quality across pruning levels for ACID and RE10K, respectively. The plots illustrate how each method responds to increasingly aggressive pruning when fine-tuned. Figure~\ref{fig:acid_sensitivity_trends_finetune_nopo} additionally reports quantitative ACID trends with the NoPoSplat backbone.

\vspace{0.8em}

\begin{table}[!htb]
\begin{minipage}{\linewidth}
\centering
\setlength{\tabcolsep}{6pt}
\caption{\textbf{Results on ACID dataset} with existing pruning methods \textbf{without finetuning the remaining Gaussians.} We see baselines performance degrades with increase in pruning strength. We observe absence of 3D Gaussians in regions as black patches which degrades the quality of the scene. In extreme pruning scenario, our method outperforms the baselines by a large margin.
}
\resizebox{\linewidth}{!}{
\begin{tabular}{ll ccc ccc ccc}
\toprule
& & \multicolumn{3}{c}{$\beta=0.4$} & \multicolumn{3}{c}{$\beta=0.6$} & \multicolumn{3}{c}{$\beta=0.8$} \\
\cmidrule(lr){3-5} \cmidrule(lr){6-8} \cmidrule(lr){9-11}
Base & Method & PSNR$\uparrow$ & LPIPS$\downarrow$ & SSIM$\uparrow$ & PSNR$\uparrow$ & LPIPS$\downarrow$ & SSIM$\uparrow$ & PSNR$\uparrow$ & LPIPS$\downarrow$ & SSIM$\uparrow$ \\
\midrule
\multirow{6}{*}{\rotatebox[origin=c]{90}{NoPoSplat}} 
& Random         & 6.0253 & 0.735 & 0.013 & 6.014 & 0.735 & 0.012 & 6.001 & 0.735 & 0.011 \\
& Opacity        & 6.02 & 0.735 & 0.012 & 6.00 & 0.734 & 0.011 & 5.98 & 0.735 & 0.01 \\
& EAGLES         & 15.03 & 0.512 & 0.415 & 11.88 & 0.605 & 0.264 & 8.98  & 0.683 & 0.131 \\
& LightGaussian  & 17.94 & 0.381 & 0.552 & 14.16 & 0.498 & 0.405 & 10.44 & 0.628 & 0.211 \\
& PUP-3DGS       & 11.85 & 0.424 & 0.478 & 9.26  & 0.515 & 0.332 & 7.52  & 0.617 & 0.171 \\
& EfficientGS    & 15.19 & 0.446 & 0.468 & 12.32 & 0.524 & 0.376 & 8.87  & 0.653 & 0.196 \\
\addlinespace[0.5em]
\multirow{4}{*}{\rotatebox[origin=c]{90}{HiSplat}}   
& EAGLES         & 14.92 & 0.538 & 0.452 & 11.00 & 0.636 & 0.272 & 11.00 & 0.636 & 0.272 \\
& LightGaussian  & \cellcolor{orange!40}21.99 & \cellcolor{orange!40}0.320 & \cellcolor{red!40}0.705 & \cellcolor{red!40}21.99 & \cellcolor{orange!40}0.320 & \cellcolor{red!40}0.705 & \cellcolor{orange!40}17.10 & \cellcolor{orange!40}0.455 & \cellcolor{orange!40}0.549 \\
& PUP-3DGS       & 10.22 & 0.492 & 0.438 & 8.13  & 0.614 & 0.245 & 8.13  & 0.614 & 0.245 \\
& EfficientGS    & 14.33 & 0.416 & 0.528 & 10.87 & 0.571 & 0.320 & 8.39  & 0.682 & 0.158 \\
\midrule
\textbf{Ours} & & \cellcolor{red!40}22.55 & \cellcolor{red!40}0.288 & \cellcolor{orange!40}0.668 & \cellcolor{red!40}21.99 & \cellcolor{red!40}0.313 & \cellcolor{orange!40}0.652 & \cellcolor{red!40}20.48 & \cellcolor{red!40}0.371 & \cellcolor{red!40}0.604 \\
\bottomrule
\end{tabular}
}
\label{tab:results_finetuningacid_comparison_main_wofinetune}
\vspace{20pt}
\end{minipage}
\end{table}

\begin{table}
\centering
\setlength{\tabcolsep}{4pt}
\caption{\textbf{Results on RE10K dataset without finetuning the remaining Gaussians.} Baselines performance degrades with increase in pruning strength. Absence of 3D Gaussians from regions translates to black patches, degrading scene quality.}
\resizebox{\linewidth}{!}{
\begin{tabular}{ll ccc ccc ccc}
\toprule
& & \multicolumn{3}{c}{$\beta=0.4$} & \multicolumn{3}{c}{$\beta=0.6$} & \multicolumn{3}{c}{$\beta=0.8$} \\
\cmidrule(lr){3-5} \cmidrule(lr){6-8} \cmidrule(lr){9-11}
Base & Method & PSNR$\uparrow$ & LPIPS$\downarrow$ & SSIM$\uparrow$ & PSNR$\uparrow$ & LPIPS$\downarrow$ & SSIM$\uparrow$ & PSNR$\uparrow$ & LPIPS$\downarrow$ & SSIM$\uparrow$ \\
\midrule
\multirow{6}{*}{\rotatebox[origin=c]{90}{NoPoSplat}} 
& Random         & 4.878 & 0.713 & 0.007 & 4.876 & 0.713 & 0.006 & 4.871 & 0.714 & 0.006 \\
& Opacity        & 4.88  & 0.713 & 0.007 & 4.87  & 0.714 & 0.006 & 4.87  & 0.715 & 0.006 \\
& EAGLES         & 13.77 & 0.483 & 0.461 & 10.91 & 0.588 & 0.289 & 8.12  & 0.669 & 0.139 \\
& LightGaussian  & 15.04 & 0.377 & 0.579 & 11.58 & 0.498 & 0.408 & 8.45  & 0.621 & 0.207 \\
& PUP-3DGS       & 11.65 & 0.396 & 0.510 & 8.90  & 0.490 & 0.352 & 6.74  & 0.589 & 0.175 \\
& EfficientGS    & 13.76 & 0.407 & 0.520 & 10.69 & 0.512 & 0.384 & 7.84  & 0.631 & 0.209 \\
\addlinespace[0.5em]
\multirow{4}{*}{\rotatebox[origin=c]{90}{HiSplat}}   
& EAGLES         & \cellcolor{orange!40}16.26 & 0.415 & 0.581 & \cellcolor{orange!40}16.27 & 0.416 & \cellcolor{orange!40}0.580 & \cellcolor{orange!40}12.77 & 0.516 & 0.414 \\
& LightGaussian  & 14.43 & 0.461 & 0.505 & 14.43 & 0.462 & 0.504 & 10.33 & 0.589 & 0.297 \\
& PUP-3DGS       & 13.58 & \cellcolor{orange!40}0.355 & \cellcolor{orange!40}0.630 & 13.58 & \cellcolor{orange!40}0.356 & 0.629 & 10.13 & \cellcolor{orange!40}0.465 & \cellcolor{orange!40}0.460 \\
& EfficientGS    & 13.64 & 0.359 & 0.576 & 10.29 & 0.485 & 0.397 & 7.89  & 0.606 & 0.226 \\
\midrule
\textbf{Ours} & & \cellcolor{red!40}22.30 & \cellcolor{red!40}0.223 & \cellcolor{red!40}0.765 & \cellcolor{red!40}21.55 & \cellcolor{red!40}0.245 & \cellcolor{red!40}0.738 & \cellcolor{red!40}19.69 & \cellcolor{red!40}0.298 & \cellcolor{red!40}0.684 \\
\bottomrule
\end{tabular}
}
\label{tab:results_re10k_comparison_short_withoutfinetune}
\end{table}

\begin{table}
\centering
\setlength{\tabcolsep}{8pt}
\caption{\textbf{RE10K results with additional baselines} To ensure fairness, baselines (EAGLES, LightGaussian, PUP-3DGS) are retrained using our decoder and their respective pruning masks. Despite this strengthening, our method consistently outperforms all baselines, demonstrating that sensitivity-guided pruning provides more reliable structural coverage than existing heuristics.}
\resizebox{\linewidth}{!}{
\begin{tabular}{l ccc ccc ccc}
\toprule
& \multicolumn{3}{c}{$\beta=0.5$} & \multicolumn{3}{c}{$\beta=0.6$} & \multicolumn{3}{c}{$\beta=0.8$} \\
\cmidrule(lr){2-4} \cmidrule(lr){5-7} \cmidrule(lr){8-10}
Method & PSNR$\uparrow$ & LPIPS$\downarrow$ & SSIM$\uparrow$ & PSNR$\uparrow$ & LPIPS$\downarrow$ & SSIM$\uparrow$ & PSNR$\uparrow$ & LPIPS$\downarrow$ & SSIM$\uparrow$ \\
\midrule
EAGLES         & \cellcolor{orange!40}17.66 & \cellcolor{orange!40}0.406 & \cellcolor{orange!40}0.552 & \cellcolor{orange!40}17.34 & \cellcolor{orange!40}0.425 & 0.543 & \cellcolor{orange!40}16.71 & \cellcolor{orange!40}0.455 & 0.525 \\
LightGaussian  & 17.13 & 0.460 & 0.544 & 17.28 & 0.461 & \cellcolor{orange!40}0.549 & 16.33 & 0.484 & \cellcolor{orange!40}0.526 \\
PUP-3DGS       & 14.32 & 0.643 & 0.470 & 14.10 & 0.648 & 0.465 & 13.56 & 0.662 & 0.447 \\
\midrule
\textbf{Ours}  & \cellcolor{red!40}22.30 & \cellcolor{red!40}0.223 & \cellcolor{red!40}0.756 & \cellcolor{red!40}21.55 & \cellcolor{red!40}0.245 & \cellcolor{red!40}0.738 & \cellcolor{red!40}19.69 & \cellcolor{red!40}0.298 & \cellcolor{red!40}0.684 \\
\bottomrule
\end{tabular}
}
\label{tab:additional-baselines-withmask-re10k}
\end{table}

\begin{center}
    \includegraphics[width=0.95\linewidth, height=0.22\textheight, keepaspectratio]{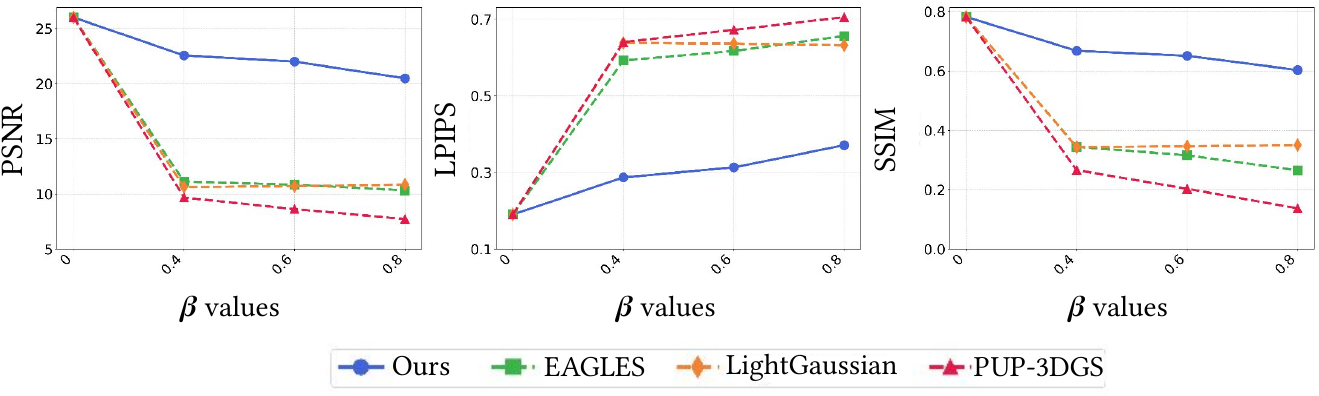}
    \captionof{figure}{\textbf{Quantitative Trends on ACID} Across all metrics, our method consistently outperforms baselines (EAGLES, LightGaussian, PUP-3DGS) at all pruning levels. While baselines (NoPoSplat as backbone) exhibit sharp performance drops at lower budgets due to coverage failures, our sensitivity-guided approach maintains structural integrity and smooth scaling, even after post-pruning finetuning.}
    \label{fig:acid_sensitivity_trends_finetune_nopo}
\end{center}
\begin{figure*}[!htb]
    \centering
    \includegraphics[width=0.85\linewidth]{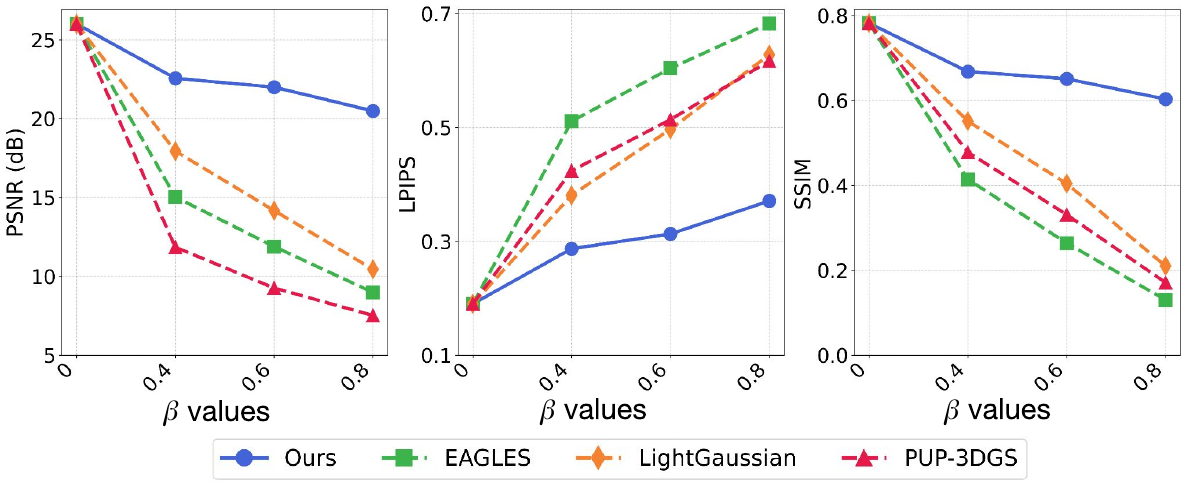}
    \caption{\textbf{Sensitivity analysis on ACID without fine-tuning} Our method maintains high performance across all metrics even at aggressive pruning levels, demonstrating its ability to preserve critical Gaussians. Conversely, baselines (EAGLES, LightGaussian, PUP-3DGS) suffer sharp degradation and region-level failures at lower budgets. The smooth, monotonic scaling of our curves confirms that sensitivity-aware pruning provides superior stability in true feed-forward settings.}  
    \label{fig:sensitivity_withoutfinetune_acid_plots_horizontal}
\end{figure*}

\begin{figure*}[!htb]
    \centering
    \includegraphics[width=0.85\linewidth]{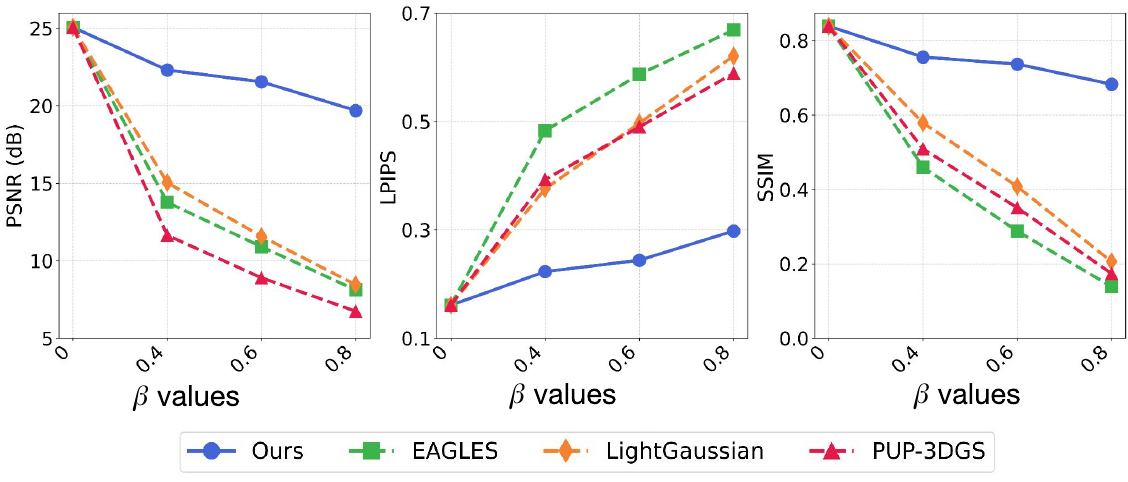}
    \caption{\textbf{Sensitivity analysis on RE10K without fine-tuning} Our method shows consistent robustness across pruning budgets, with performance scaling smoothly as Gaussian count increases. In contrast, existing baselines exhibit steep degradation and high variance at lower budgets, failing to preserve critical regions in a feed-forward regime. These results validate region-aware sensitivity as a superior pruning criterion for maintaining high fidelity without post-processing.}
    \label{fig:sensitivity_withoutfinetune_re10k_plots_horizontal}
\end{figure*}

\paragraph{Without Finetuning: } We also evaluate all pruning baselines in the pure feed-forward setting, where the remaining Gaussians are used as-is without any optimization. Table~\ref{tab:results_finetuningacid_comparison_main_wofinetune} and Table~\ref{tab:results_re10k_comparison_short_withoutfinetune} summarizes results on ACID and RE10K, and qualitative comparisons are shown in Figure~\ref{fig:acid_nopo_woft} and Figure~\ref{fig:acid_hi_woft}. Across all pruning levels and both backbones, our method consistently outperforms the baselines by a large margin.

\begin{table}
\centering
\setlength{\tabcolsep}{8pt}
\caption{\textbf{ACID results with additional baselines} To ensure a rigorous comparison, baselines are retrained end-to-end using our decoder and their respective pruning masks. Even in this strengthened setting, our method consistently outperforms EAGLES, LightGaussian, and PUP-3DGS across all pruning levels, validating the superiority of sensitivity-driven pruning for structural preservation.}
\resizebox{\linewidth}{!}{
\begin{tabular}{l ccc ccc ccc}
\toprule
& \multicolumn{3}{c}{$\beta=0.4$} & \multicolumn{3}{c}{$\beta=0.6$} & \multicolumn{3}{c}{$\beta=0.8$} \\
\cmidrule(lr){2-4} \cmidrule(lr){5-7} \cmidrule(lr){8-10}
Method & PSNR$\uparrow$ & LPIPS$\downarrow$ & SSIM$\uparrow$ & PSNR$\uparrow$ & LPIPS$\downarrow$ & SSIM$\uparrow$ & PSNR$\uparrow$ & LPIPS$\downarrow$ & SSIM$\uparrow$ \\
\midrule
EAGLES         & \cellcolor{orange!40}19.43 & \cellcolor{orange!40}0.430 & \cellcolor{orange!40}0.518 & \cellcolor{orange!40}19.46 & \cellcolor{orange!40}0.434 & \cellcolor{orange!40}0.521 & \cellcolor{orange!40}18.64 & \cellcolor{orange!40}0.469 & \cellcolor{orange!40}0.514 \\
LightGaussian  & 19.21 & 0.459 & 0.517 & 19.13 & 0.466 & 0.520 & 17.87 & 0.498 & 0.500 \\
PUP-3DGS       & 18.40 & 0.481 & 0.503 & 18.20 & 0.492 & 0.501 & 16.88 & 0.545 & 0.475 \\
\midrule
\textbf{Ours}  & \cellcolor{red!40}22.55 & \cellcolor{red!40}0.288 & \cellcolor{red!40}0.668 & \cellcolor{red!40}21.99 & \cellcolor{red!40}0.313 & \cellcolor{red!40}0.652 & \cellcolor{red!40}20.48 & \cellcolor{red!40}0.371 & \cellcolor{red!40}0.604 \\
\bottomrule
\end{tabular}
}
\label{tab:additional-baselines-withmask-acid}
\end{table}

The degradation of prior pruning strategies is evident both numerically and visually. Since these methods remove entire spatial regions, the resulting representation contains large holes visible as the pronounced ``black patches" in Figure~\ref{fig:acid_hi_woft}. Without any finetuning, the remaining Gaussians cannot compensate for missing regions, causing severe PSNR drops (e.g., $17$–$20$dB gaps at $\beta=0.8$ pruning under NoPoSplat) and poor perceptual quality with high LPIPS and low SSIM. As pruning increases, this failure becomes more extreme: large areas of the scene vanish entirely, and structural cues collapse, as illustrated in Figure~\ref{fig:acid_nopo_woft}. Figure~\ref{fig:sensitivity_withoutfinetune_acid_plots_horizontal} and Figure~\ref{fig:sensitivity_withoutfinetune_re10k_plots_horizontal} visualize the evolution of reconstruction quality on ACID and RE10K, respectively, as the pruning strength decreases. In both datasets, our method exhibits smooth, monotonic improvement across PSNR, LPIPS, and SSIM, whereas baseline pruning strategies show sharp degradation especially at high pruning strength highlighting their vulnerability to missing-coverage artifacts in the feed-forward setting.

\subsection{Results on Feed-Forward Backbones with Camera Pose Input}

We integrate our method with MVSplat, which takes 
camera poses as input alongside multi-view images. Table~\ref{tab:mvsplat_nopruning} reports results at $\beta = 0$ on ACID and RE10K for $4$, $8$, and $16$ input views. On RE10K, our method outperforms MVSplat on all metrics across every view count, by $0.8$--$1.4$\,dB PSNR. On ACID, our method outperforms MVSplat on PSNR by $0.5$--$3.8$\,dB, while MVSplat retains an edge on LPIPS and SSIM. These results demonstrate that \PaperTitle{} integrates with pose-conditioned feed-forward architectures without modification, delivering consistent PSNR gains across datasets and view counts.

\begin{table}[t]
\centering
\setlength{\tabcolsep}{4pt}
\caption{\textbf{Integration with MVSplat at $\beta = 0$ on ACID and 
RE10K.} \PaperTitle{} applied to the MVSplat backbone, evaluated at 
$2$, $4$, $8$, and $16$ input views. Red highlights best result per 
row per metric.}
\label{tab:mvsplat_nopruning}
\resizebox{\linewidth}{!}{
\begin{tabular}{@{}llccc ccc@{}}
\toprule
 & & \multicolumn{3}{c}{MVSplat} & \multicolumn{3}{c}{Ours} \\
\cmidrule(lr){3-5} \cmidrule(lr){6-8}
 & Input Views & PSNR$\uparrow$ & LPIPS$\downarrow$ & SSIM$\uparrow$ 
 & PSNR$\uparrow$ & LPIPS$\downarrow$ & SSIM$\uparrow$ \\ \midrule
\multirow{3}{*}{\rotatebox[origin=c]{90}{RE10K}}
 & 4 views  & 22.21 & 0.29 & 0.69 & \cellcolor{red!40}22.96 & \cellcolor{red!40}0.26 & \cellcolor{red!40}0.80 \\
 & 8 views  & 21.64 & 0.29 & 0.68 & \cellcolor{red!40}23.09 & \cellcolor{red!40}0.26 & \cellcolor{red!40}0.80 \\
 & 16 views & 21.91 & 0.29 & 0.69 & \cellcolor{red!40}23.18 & \cellcolor{red!40}0.25 & \cellcolor{red!40}0.80 \\ \midrule
\multirow{3}{*}{\rotatebox[origin=c]{90}{ACID}}
 & 4 views  & 18.22 & \cellcolor{red!40}0.29 & \cellcolor{red!40}0.69 & \cellcolor{red!40}21.57 & 0.41 & 0.66 \\
 & 8 views  & 17.64 & \cellcolor{red!40}0.31 & \cellcolor{red!40}0.67 & \cellcolor{red!40}21.46 & 0.41 & 0.66 \\
 & 16 views & 20.86 & \cellcolor{red!40}0.20 & \cellcolor{red!40}0.79 & \cellcolor{red!40}21.37 & 0.42 & 0.65 \\ \bottomrule
\end{tabular}
}
\end{table}

\subsection{Integration with Token-Based Methods}

\begin{table}[t]
\centering
\setlength{\tabcolsep}{4pt}
\caption{\textbf{Query/Token based baselines on RE10K and ACID.}}
\label{tab:query_tokenbaselines}
\resizebox{\linewidth}{!}{
\begin{tabular}{@{}clccccccccc@{}}
\toprule
& & \multicolumn{3}{c}{$\beta=0.4$} & \multicolumn{3}{c}{$\beta=0.6$} & \multicolumn{3}{c}{$\beta=0.8$} \\
\cmidrule(lr){3-5} \cmidrule(lr){6-8} \cmidrule(lr){9-11}
& Method & PSNR$\uparrow$ & LPIPS$\downarrow$ & SSIM$\uparrow$ & PSNR$\uparrow$ & LPIPS$\downarrow$ & SSIM$\uparrow$ & PSNR$\uparrow$ & LPIPS$\downarrow$ & SSIM$\uparrow$ \\ \midrule
\multirow{3}{*}{\rotatebox[origin=c]{90}{RE10K}}
& C3G         & 17.34 & 0.392 & 0.551 & 13.44 & 0.483 & 0.412 & 9.515 & 0.594 & 0.239 \\
& GlobalSplat & \cellcolor{red!40}20.28 & \cellcolor{orange!40}0.364 & \cellcolor{orange!40}0.658 & \cellcolor{orange!40}18.77 & \cellcolor{orange!40}0.432 & \cellcolor{orange!40}0.612 & \cellcolor{orange!40}16.036 & \cellcolor{orange!40}0.526 & \cellcolor{orange!40}0.528 \\
& Ours        & \cellcolor{orange!40}20.42 & \cellcolor{red!40}0.360 & \cellcolor{red!40}0.665 & \cellcolor{red!40}20.07 & \cellcolor{red!40}0.385 & \cellcolor{red!40}0.642 & \cellcolor{red!40}18.44 & \cellcolor{red!40}0.455 & \cellcolor{red!40}0.598 \\
\midrule
\multirow{3}{*}{\rotatebox[origin=c]{90}{ACID}}
& C3G         & 16.67 & 0.533 & 0.417 & 13.32 & 0.599 & 0.308 & 9.96 & 0.670 & 0.189 \\
& GlobalSplat & \cellcolor{red!40}22.50 & \cellcolor{red!40}0.410 & \cellcolor{red!40}0.621 & \cellcolor{orange!40}21.73 & \cellcolor{orange!40}0.466 & \cellcolor{red!40}0.599 & \cellcolor{orange!40}19.70 & \cellcolor{orange!40}0.547 & \cellcolor{orange!40}0.546 \\
& Ours        & \cellcolor{orange!40}22.18 & \cellcolor{orange!40}0.429 & \cellcolor{orange!40}0.617 & \cellcolor{red!40}21.93 & \cellcolor{red!40}0.458 & \cellcolor{orange!40}0.598 & \cellcolor{red!40}21.12 & \cellcolor{red!40}0.517 & \cellcolor{red!40}0.580 \\
\bottomrule
\end{tabular}
}
\end{table}

We integrate \PaperTitle{} with GlobalSplat, a recent token-based feed-forward method. Table~\ref{tab:query_tokenbaselines} reports results on ACID and RE10K across pruning ratios. Our method outperforms GlobalSplat on RE10K at all budgets, with the margin growing from $0.1$\,dB at $\beta=0.4$ to $2.4$\,dB at $\beta=0.8$. On ACID, our method matches GlobalSplat at low pruning and outperforms it by $1.4$\,dB at $\beta=0.8$. C3G, a related token-based method, is dominated by both approaches. These results show that \PaperTitle{} adds controllable, budget-aware pruning to token-based backbones, with the largest gains at aggressive pruning rates where GlobalSplat's fixed-token design breaks down.

\section{Additional baselines}
\label{sec:add_baselines}
To enable a fairer comparison, we construct stronger baselines by combining existing pruning schemes with our decoder training procedure. Concretely, for each prior pruning method (EAGLES, LightGaussians, PUP-3DGS), we generate pruning masks that indicate which 3D Gaussians to remove. These masks are then supplied to our Sensitivity-Aware Decoder, and the resulting models are trained end-to-end under the same losses and schedules used for our method. Evaluation is performed on RE10K and ACID.

\begin{figure}[!htb]
\begin{minipage}{\linewidth}
\centering
    \begin{minipage}[t]{0.49\linewidth}
        \centering
        \includegraphics[width=\columnwidth]{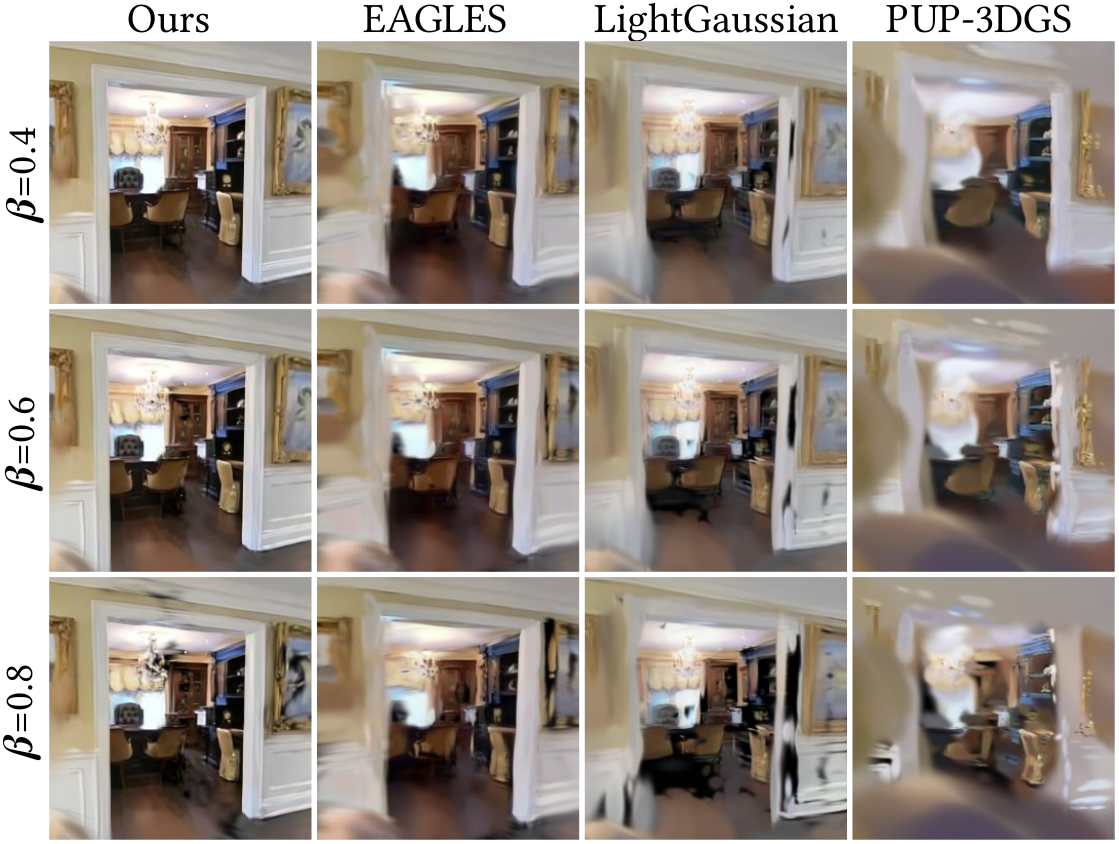}
    \end{minipage}
    \hfill
    \begin{minipage}[t]{0.49\linewidth}
        \centering
        \includegraphics[width=\columnwidth]{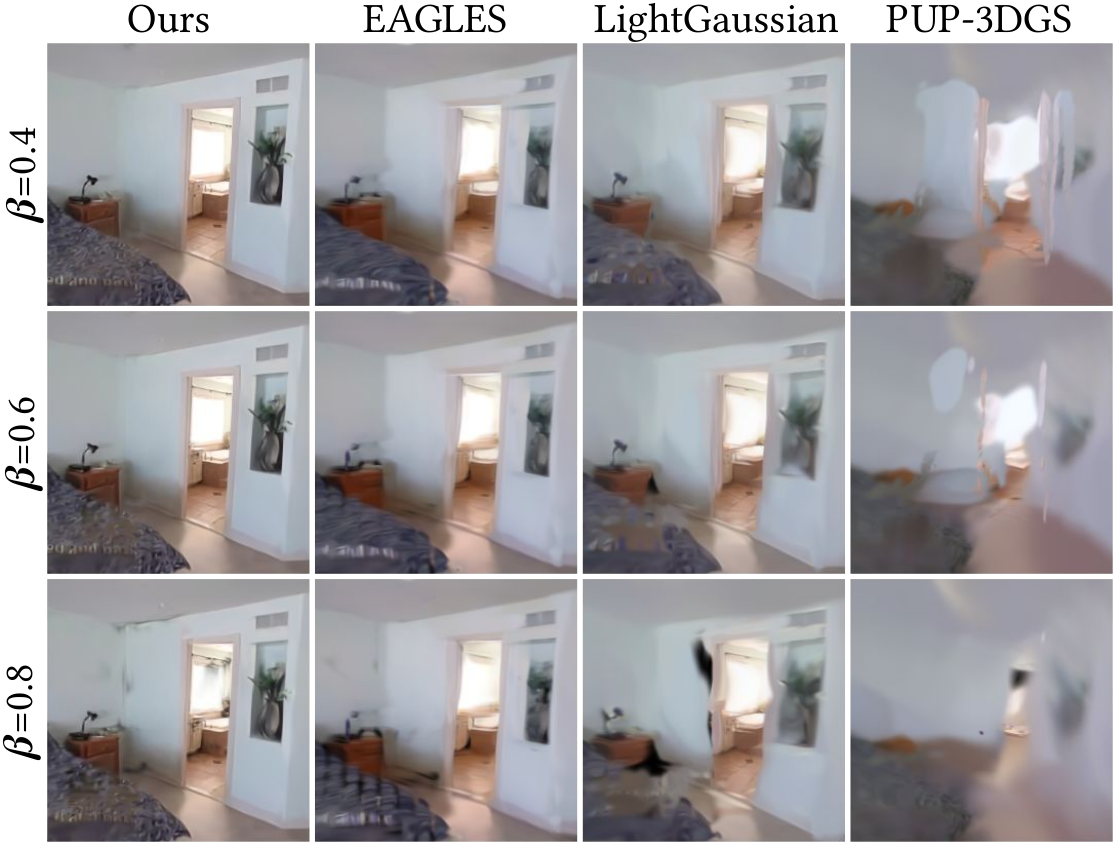}
    \end{minipage}

    \captionof{figure}{
    \textbf{Additional baseline comparison on RE10K} We compare our method against EAGLES, LightGaussian, and PUP-3DGS integrated with our Sensitivity-Aware Decoder (SAD). While the SAD reduces coverage gaps in baselines, structural artifacts persist: baselines exhibit "blobby" smooth surfaces and distorted geometry (e.g., doors/furniture in (a)). Furthermore, baselines suffer from content loss (PUP-3DGS) and blurry reconstructions ((b)). Our full method consistently preserves structural integrity and visual fidelity across all $\beta=0.4\text{ - }0.8$.
    }
    \label{fig:RE10K_mask}
    \vspace{20pt}
\end{minipage}
\hfill\\~
\begin{minipage}{\linewidth}
\centering
    \begin{minipage}[t]{0.49\linewidth}
        \centering
        \includegraphics[width=\columnwidth]{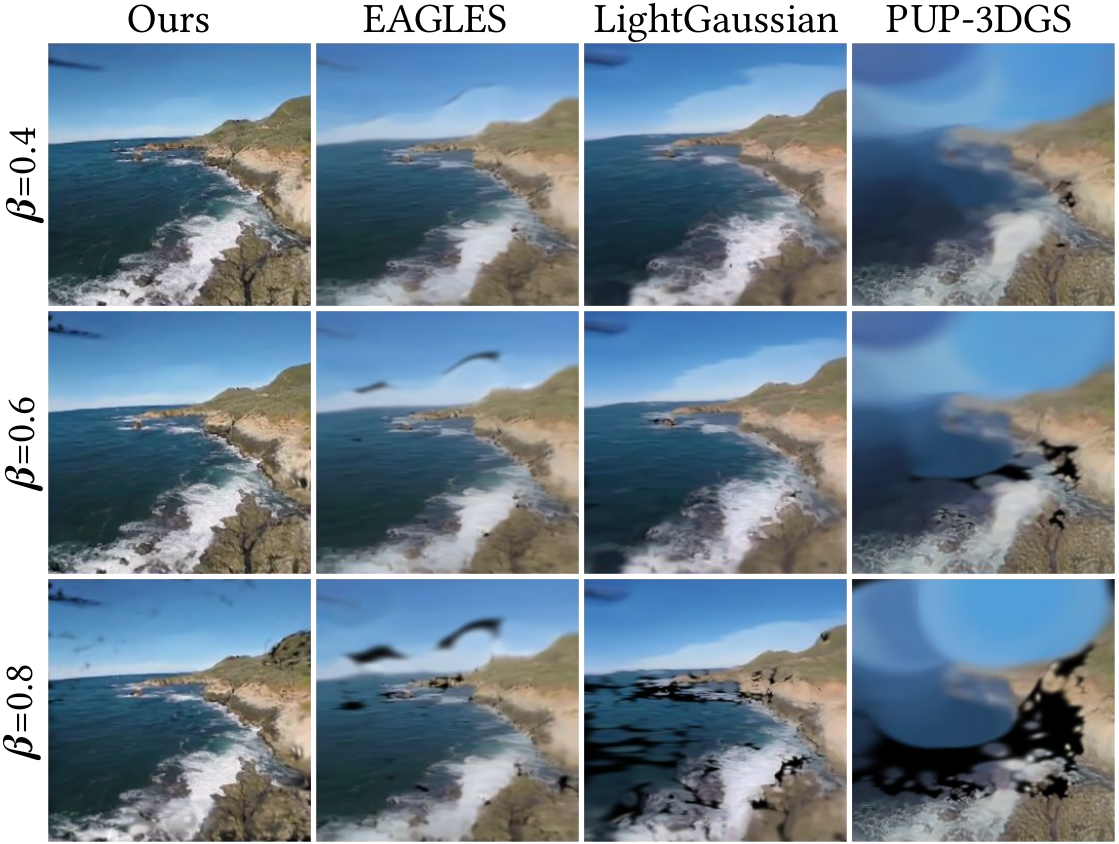}
        \subcaption{\label{fig:ACID_mask_1_sub1}}
    \end{minipage}
    \hfill
    \begin{minipage}[t]{0.49\linewidth}
        \centering
        \includegraphics[width=\columnwidth]{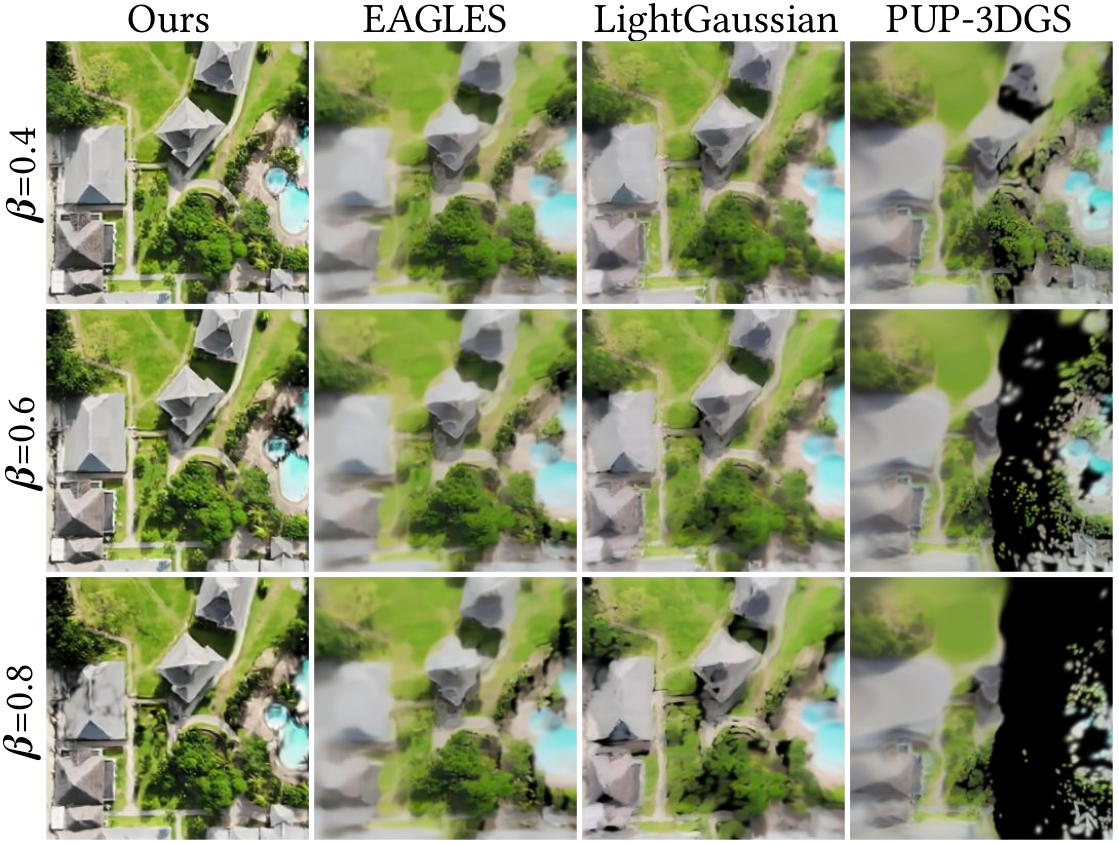}
        \subcaption{\label{fig:ACID_mask_1_sub2}}
    \end{minipage}

    \captionof{figure}{
    \textbf{Additional baseline comparison on ACID} We compare our method against EAGLES, LightGaussian, and PUP-3DGS enhanced by our Sensitivity-Aware Decoder (SAD) across $\beta=0.4\text{ - }0.8$. While the SAD improves baseline coverage, these methods still suffer from reduced sharpness and substantial texture loss. In contrast, our full approach (left column) consistently preserves high-frequency details and geometric fidelity across all budgets.
    }
    \label{fig:ACID_mask_merged}
\end{minipage}
\end{figure}

Figure~\ref{fig:RE10K_mask} and Figure~\ref{fig:ACID_mask_merged} show qualitative comparisons on RE10K and ACID, and Table~\ref{tab:additional-baselines-withmask-re10k} and~Table~\ref{tab:additional-baselines-withmask-acid} report these results. While these augmented baselines outperform their original, non-masked counterparts from the main paper, our method still consistently yields higher reconstruction quality across all pruning strengths. We attribute this gap to a fundamental difference in pruning granularity: existing methods tend to remove all Gaussians in a region, leaving no residual support for that region; by contrast, our approach selectively retains a small fraction of Gaussians per region, providing a minimal geometric scaffold that the decoder can expand to recover the pruned content. These results demonstrate that even when coupled with our decoder and training regime, prior pruning heuristics are suboptimal for the feed-forward setting, underscoring the practical need for our sensitivity-guided scheme.

\section{Comparison of Sensitivity and 3DGS Viewspace positional gradients}
\label{sec:sensitivity_viewspace_suppl}

We define sensitivity metric as:
\begin{equation}
S_i= \sum_{(x,y) \in \Omega} \left\{ \left| \frac{\partial I^{v_1}_{x,y}}{\partial \mu_i} \right| + \left| \frac{\partial I^{v_2}_{x,y}}{\partial \mu_i} \right| + \dots + \left| \frac{\partial I^{v_m}_{x,y}}{\partial \mu_i} \right| \right\}
\label{eq:sensitivity_suppl}
\end{equation}

where $I^v$ is the rendered image and $v_1, \dots v_m$ are camera pose. Our sensitivity metric measures the first-order change in the rendered image $I^v$ with respect to perturbations in a Gaussian’s $\mathcal{G}$ mean, making it entirely reference-image free. In contrast, 3DGS and in Generative Densification (Gen. Dens.) computes view-space positional gradients with respect to a supervised reconstruction loss, which requires ground-truth images. Moreover, 3DGS evaluates these gradients during iterative scene refinement, where Gaussians are not yet optimally positioned, and primarily uses them to guide densification i.e., identifying regions that require additional primitives rather than estimating the significance of existing Gaussians.

Another related approach, PUP-3DGS, estimates Gaussian importance via a second-order approximation of the Hessian of reconstruction loss. However, this method is computationally expensive and computes importance independently for each image tile using Gaussian mean and scales. In contrast, our sensitivity metric aggregates first-order contributions across all rendered views, providing a global measure of each Gaussian’s influence on the scene while remaining computationally efficient. Table~\ref{tab:sensitivity_comparison} summarizes these differences across gradient-based importance metrics.

\begin{table}
\centering
\small
\caption{Comparison of gradient-based importance metrics. Unlike prior works, our sensitivity metric is reference-free, first-order, globally aggregated across views, and fully compatible with feed-forward inference.}
\resizebox{\linewidth}{!}{
\begin{tabular}{lccc}
\toprule
\textbf{Feature} & \textbf{3DGS / Gen. Dens.} & \textbf{PUP-3DGS} & \textbf{Ours} \\
\midrule
Requires GT images          & \checkmark & \checkmark & \texttimes \\
Used for densification      & \checkmark & \texttimes & \texttimes \\
Used for pruning            & \texttimes & \checkmark & \checkmark \\
Gradient order              & First-order & Second-order & First-order \\
Computed during refinement  & \checkmark & \checkmark & \texttimes \\
Tile-wise computation       & \checkmark & \checkmark & \texttimes \\
Global view aggregation     & \texttimes & \texttimes & \checkmark \\
Feed-forward compatible     & \texttimes & \texttimes & \checkmark \\
\bottomrule
\end{tabular}
}
\label{tab:sensitivity_comparison}
\end{table}

\section{Additional Ablations}
\label{sec:add_abl}
We further evaluate the contribution of key components of our framework on the ACID dataset. In particular, we ablate (i) the self-distillation loss and (ii) the binary mask used to guide the Sensitivity Aware Decoder. The results in Table~\ref{tab:additional-ablation-acid} show that removing either component leads to a consistent and substantial drop in performance across all pruning levels.

\begin{figure*}[!htb]
    \centering
    \begin{minipage}{0.32\linewidth}
        \centering
        \includegraphics[width=\linewidth]{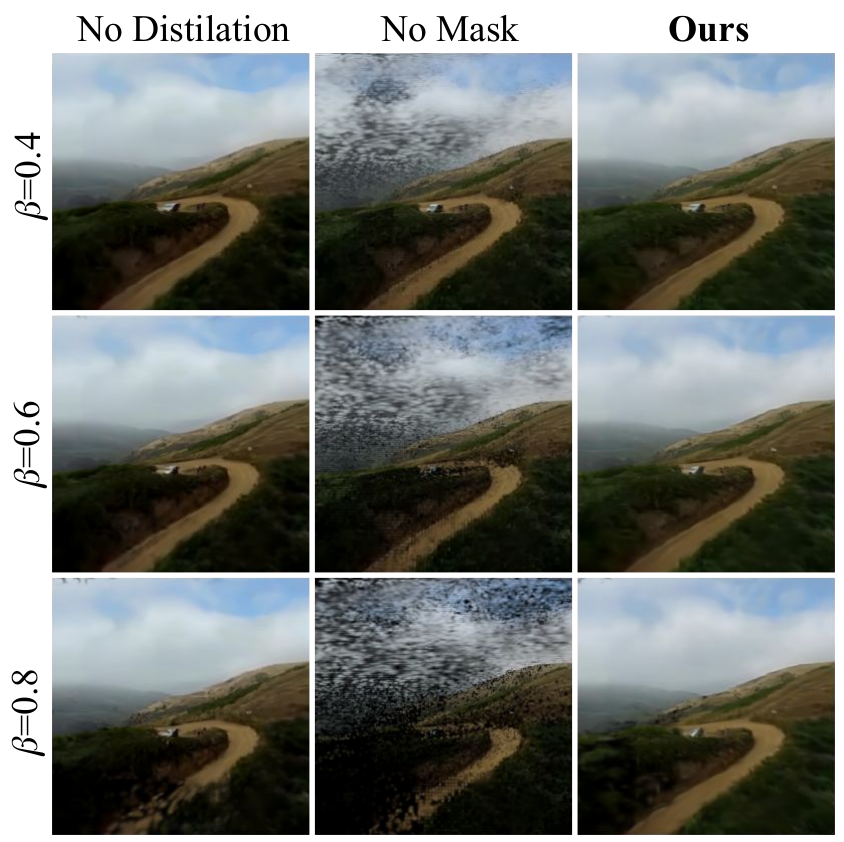}
        \centerline{(a)}
    \end{minipage}
    \hfill
    \begin{minipage}{0.32\linewidth}
        \centering
        \includegraphics[width=\linewidth]{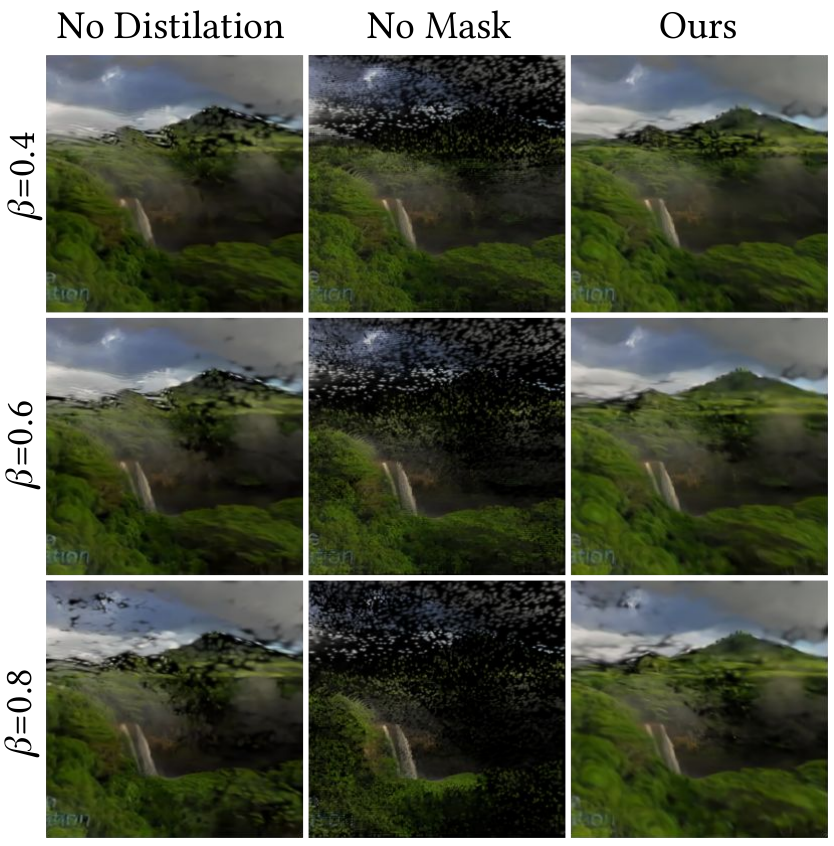}
        \centerline{(b)}
    \end{minipage}
    \hfill
    \begin{minipage}{0.32\linewidth}
        \centering
        \includegraphics[width=\linewidth]{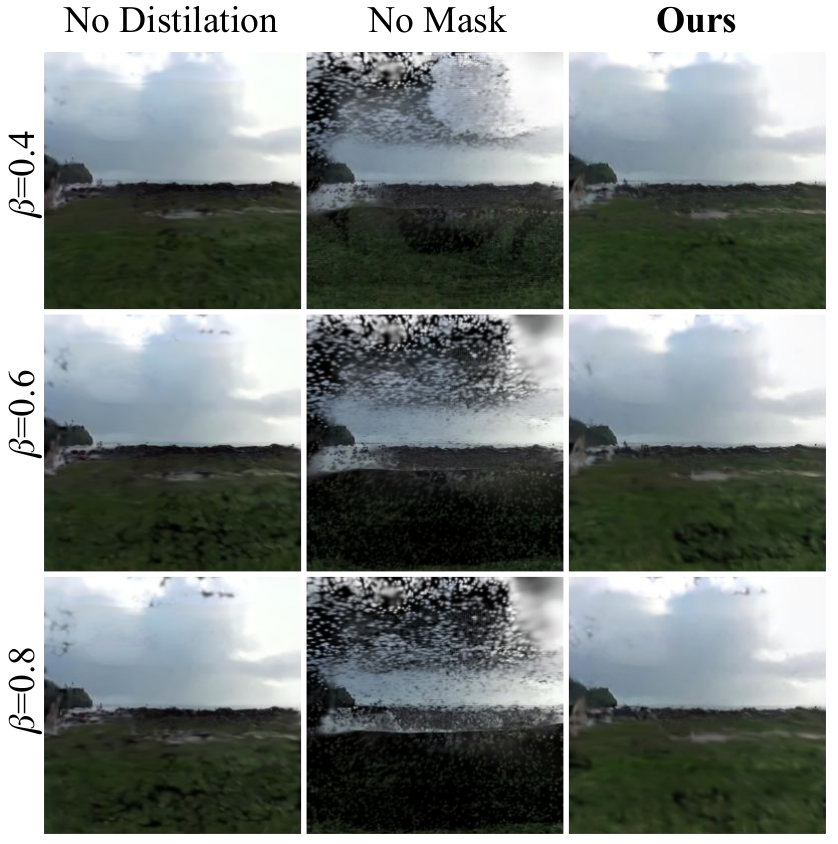}
        \centerline{(c)}
    \end{minipage}
    \captionof{figure}{\textbf{Ablation study of key components on the ACID dataset.} We evaluate the contribution of the self-distillation loss and the binary mask. As observed, removing either component leads to a consistent drop in performance across all pruning levels. The full model maintains higher reconstruction quality, validating that these components are essential for preventing Gaussian attribute drift and preserving structural coverage.}
    \label{fig:Ablation_additional}
\end{figure*}

As shown in Figure~\ref{fig:Ablation_additional}, without self-distillation, the decoder lacks the priors from the pretrained backbone, resulting in drift in Gaussian attributes and degraded reconstruction quality, especially under higher $\beta$ value. Similarly the effect of binary mask can also be seen from the table: since the decoder no longer receives explicit information about which Gaussians need to expand to cover pruned regions, it fails to preserve structural coverage, producing large errors at moderate and high pruning levels (e.g., \textbf{10.32 dB} at $\beta=0.8$). In contrast, our full model maintains significantly better PSNR, LPIPS, and SSIM at all sparsity settings, demonstrating that both components are essential for stable, controllable, one-shot pruning.

\begin{table}
\centering
\setlength{\tabcolsep}{8pt}
\caption{\textbf{Ablation study on ACID dataset} We evaluate our components across three $\beta$ values ($0.4,0.6, 0.8$). While removing self-distillation causes consistent drops, eliminating the binary mask severely degrades performance at high pruning levels. Our full model consistently performs best, validating the necessity of both components for robust, budget-controllable reconstruction.}
\resizebox{\linewidth}{!}{
\begin{tabular}{l ccc ccc ccc}
\toprule
& \multicolumn{3}{c}{$\beta=0.4$} & \multicolumn{3}{c}{$\beta=0.6$} & \multicolumn{3}{c}{$\beta=0.8$} \\
\cmidrule(lr){2-4} \cmidrule(lr){5-7} \cmidrule(lr){8-10}
Ablation & PSNR$\uparrow$ & LPIPS$\downarrow$ & SSIM$\uparrow$ & PSNR$\uparrow$ & LPIPS$\downarrow$ & SSIM$\uparrow$ & PSNR$\uparrow$ & LPIPS$\downarrow$ & SSIM$\uparrow$ \\
\midrule
No Distillation      & \cellcolor{orange!40}22.03 & \cellcolor{orange!40}0.319 & \cellcolor{orange!40}0.647 & \cellcolor{orange!40}21.37 & \cellcolor{orange!40}0.336 & \cellcolor{orange!40}0.632 & \cellcolor{orange!40}19.26 & \cellcolor{orange!40}0.400 & \cellcolor{orange!40}0.562 \\
No Contextual Mask   & 17.16 & 0.398 & 0.539 & 13.80 & 0.501 & 0.401 & 10.32 & 0.616 & 0.218 \\
\midrule
\textbf{Ours}        & \cellcolor{red!40}22.55 & \cellcolor{red!40}0.288 & \cellcolor{red!40}0.668 & \cellcolor{red!40}21.99 & \cellcolor{red!40}0.313 & \cellcolor{red!40}0.652 & \cellcolor{red!40}20.48 & \cellcolor{red!40}0.371 & \cellcolor{red!40}0.604 \\
\bottomrule
\end{tabular}
}
\label{tab:additional-ablation-acid}
\end{table}

\begin{table}
\centering
\small
\setlength{\tabcolsep}{10pt}
\caption{\textbf{Ablation on RE10K dataset.} We ablate on different $K$ values and retained percentage $\gamma$ as well as role of Distillation and Contextual Mask.}
\resizebox{0.7\linewidth}{!}{
\begin{tabular}{l ccc}
\toprule
Variant & PSNR$\uparrow$ & LPIPS$\downarrow$ & SSIM$\uparrow$ \\
\midrule
\multicolumn{4}{l}{\textit{Number of neighbors ($K$)}} \\
$K=10$              & 22.15 & 0.240 & 0.746 \\
$K=20$              & 22.22 & 0.234 & 0.750 \\
$K=50$              & 22.15 & 0.241 & 0.747 \\
$K=150$             & 22.29 & 0.237 & 0.750 \\
\addlinespace[0.5em]

\multicolumn{4}{l}{\textit{Pruning ratio ($\gamma$)}} \\
$\gamma=1\%$        & 21.47 & 0.264 & 0.732 \\
$\gamma=5\%$        & 22.00 & 0.250 & 0.742 \\
$\gamma=15\%$       & 20.39 & 0.293 & 0.700 \\
$\gamma=20\%$       & \textbf{22.49} & 0.229 & 0.755 \\
\addlinespace[0.5em]

\multicolumn{4}{l}{\textit{Component Ablation}} \\
w/o Distillation    & 22.27 & 0.238 & 0.740 \\
w/o Context. Mask   & 18.12 & 0.348 & 0.643 \\
\midrule
\textbf{Ours (Full)} & 22.30 & \textbf{0.223} & \textbf{0.756} \\
\bottomrule
\end{tabular}
}
\label{tab:ablation_k-r-combined_results}
\end{table}

\subsection{Hyperparameter Selection}
\label{sec:hyperparameters}
\begin{table}[t!]
\centering
\caption{\textbf{Ablation on RE10K dataset.} Horizontal comparison of $K$ and $\gamma$ parameters alongside overall component performance.}
\setlength{\tabcolsep}{3.5pt}
\small
\begin{tabular}{cccc|cccc}
\toprule
\multicolumn{4}{c|}{\textbf{A.} Number of neighbors ($K$)} & \multicolumn{4}{c}{\textbf{B.} Pruning ratio ($\gamma$)} \\
\cmidrule(r){1-4} \cmidrule(l){5-8}
$K$ & PSNR$\uparrow$ & LPIPS$\downarrow$ & SSIM$\uparrow$ & $\gamma$ & PSNR$\uparrow$ & LPIPS$\downarrow$ & SSIM$\uparrow$ \\
\midrule
$10$  & 22.15 & 0.240 & 0.746 & $0.01$ & 21.47 & 0.264 & 0.732 \\
$20$  & 22.22 & \cellcolor{orange!40}0.234 & \cellcolor{orange!40}0.750 & $0.05$ & \cellcolor{orange!40}22.00 & 0.250 & 0.742 \\
$50$  & 22.15 & 0.241 & 0.747 & $0.10$ & 22.30 & \cellcolor{red!40}0.220 & \cellcolor{red!40}0.760 \\
$100$ & \cellcolor{red!40}22.30 & \cellcolor{red!40}0.220 & \cellcolor{red!40}0.760 & $0.15$ & 20.39 & 0.290 & 0.700 \\
$150$ & \cellcolor{orange!40}22.29 & 0.240 & \cellcolor{orange!40}0.750 & $0.20$ & \cellcolor{red!40}22.49 & \cellcolor{orange!40}0.229 & \cellcolor{orange!40}0.750 \\
\bottomrule
\end{tabular}
\label{tab:ablation_horizontal_stack}
\end{table}

Table~\ref{tab:ablation_k-r-combined_results} shows ablation experiments for value of $K$ and $\gamma$.

\begin{figure*}[!htb]
\centering
\begin{minipage}[t]{0.49\linewidth}
\centering
\includegraphics[width=0.95\columnwidth]{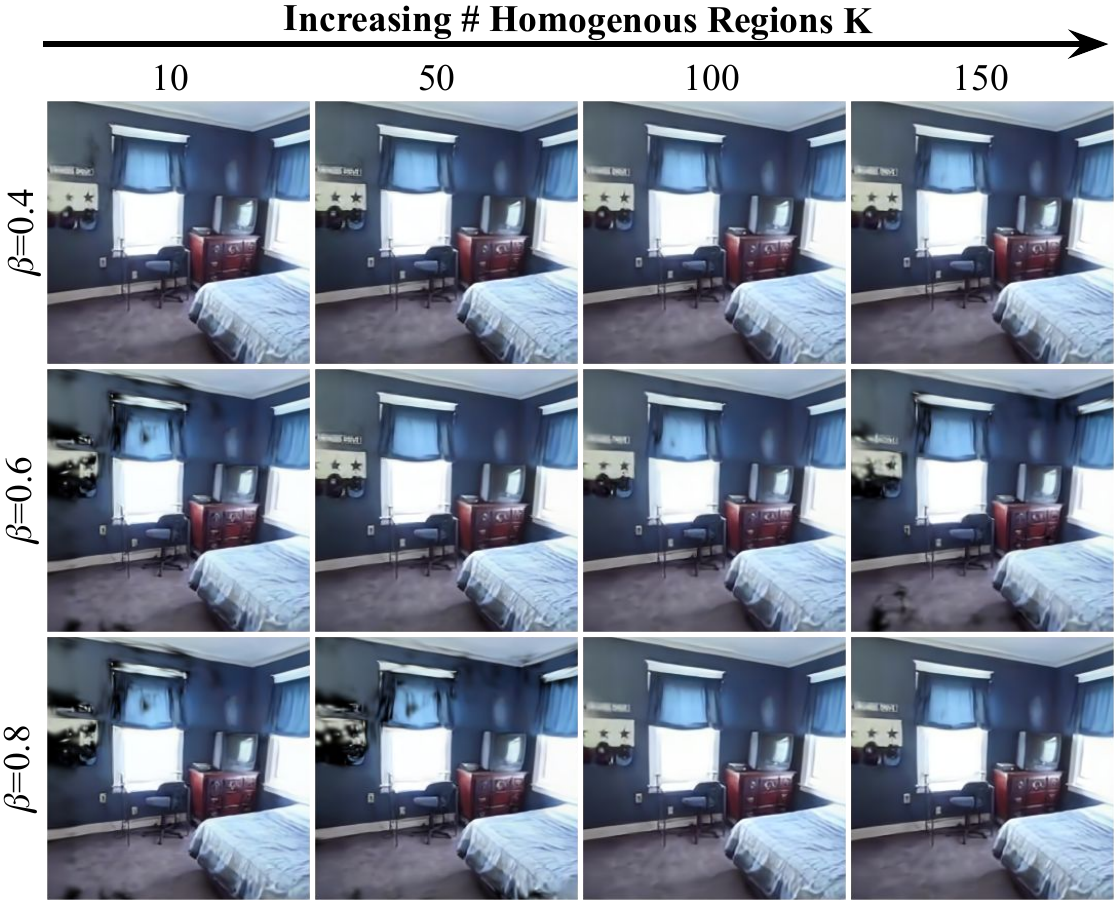}
\centerline{(a)}
\end{minipage}
\hfill
\begin{minipage}[t]{0.49\linewidth}
\centering
\includegraphics[width=0.93\columnwidth]{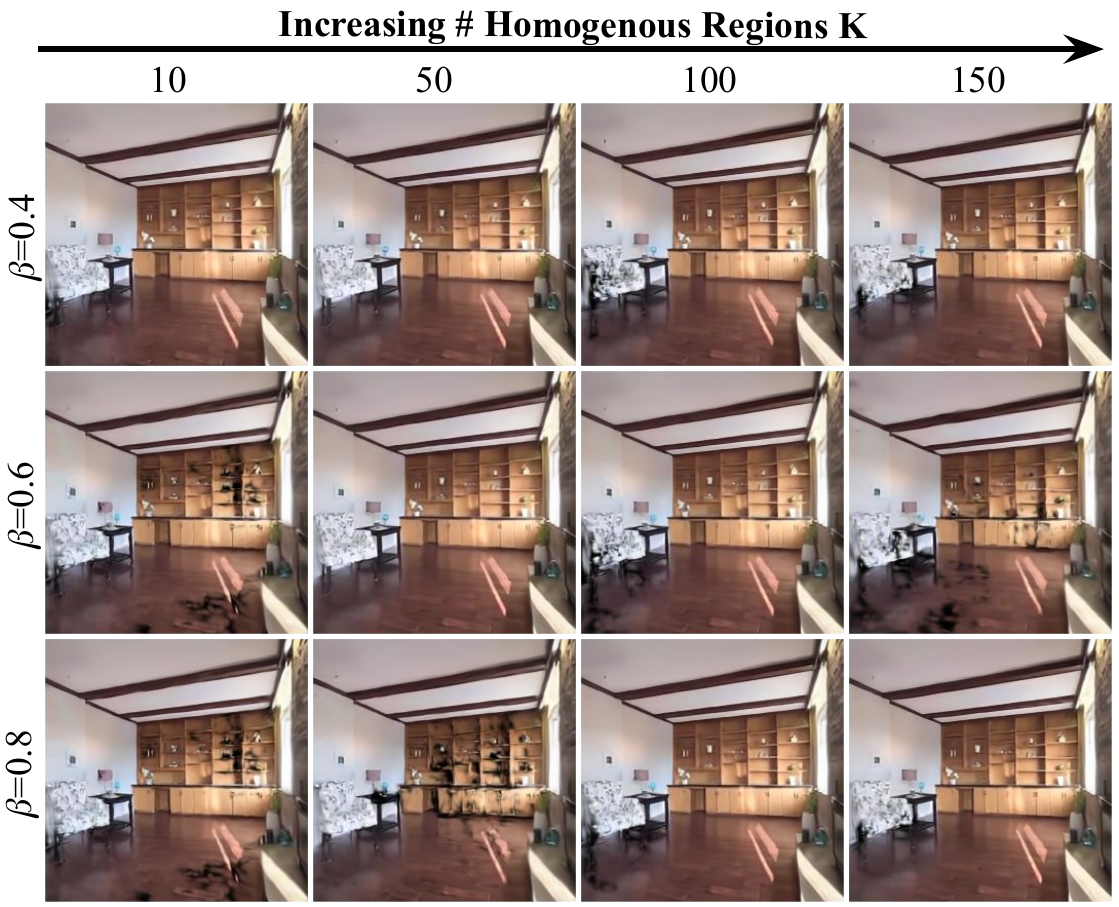}
\centerline{(b)}
\end{minipage}

\vspace{0.3cm}

\begin{minipage}[t]{0.49\linewidth}
\centering
\includegraphics[width=0.95\columnwidth]{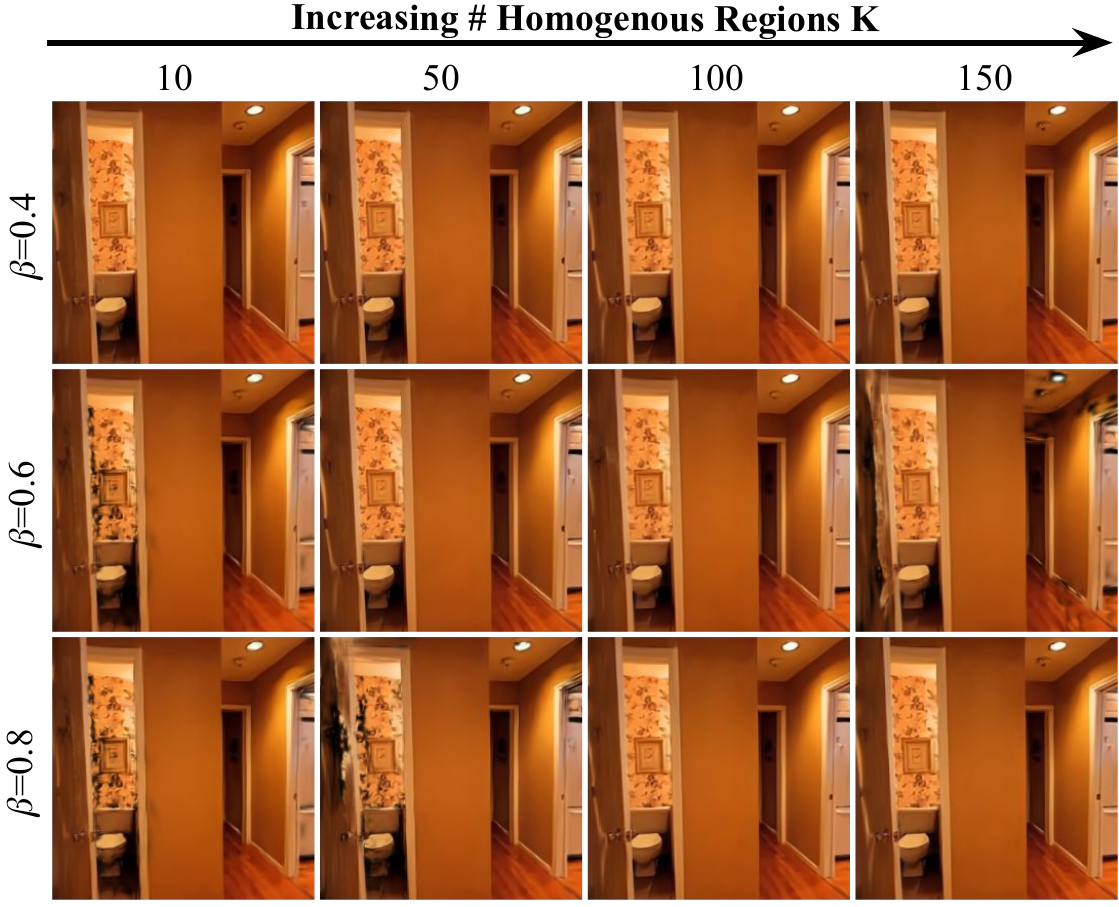}
\centerline{(c)}
\end{minipage}
\hfill
\begin{minipage}[t]{0.49\linewidth}
\centering
\includegraphics[width=0.93\columnwidth]{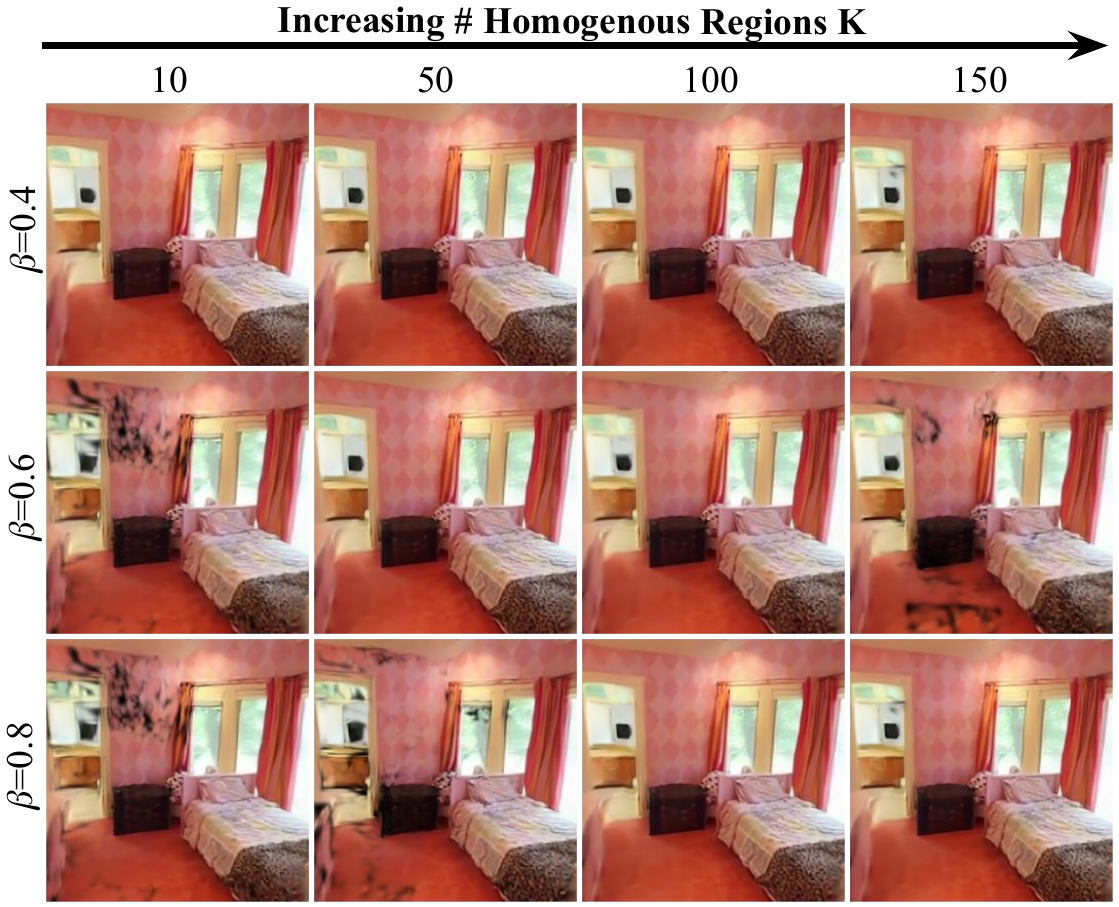}
\centerline{(d)}
\end{minipage}
\caption{\textbf{Ablation on Number of Homogeneous Regions ($K$).} Visual comparison demonstrating the impact of $K$ on pruning quality. Sub-optimal $K$ values lead to either insufficient pruning (low $K$ overshadowing) or unstable sensitivity estimates (high $K$ fragmentation), highlighting the empirical balance achieved by the selected $K=100$.}
\label{fig:Ablation_cluster}
\end{figure*}

\noindent \textbf{Choosing the number of homogeneous regions $K$:}
The parameter $K$ implicitly controls the spatial granularity at which pruning decisions are made. Small $K$ produces large regions, aggregating spatially diverse regions into coarse partitions. In this, region-level sensitivity is dominated by a few high-sensitivity Gaussians, preventing effective pruning because low-sensitivity areas become overshadowed by their high-sensitivity neighbors. As $K$ increases, regions become smaller and spatially more homogeneous, enabling finer-grained pruning decisions. However, excessively large $K$ fragments the scene into many tiny regions, reducing the stability of the aggregated region sensitivity $S_{r_j}$ and causing increased variance in pruning decisions.  From a geometric perspective, the optimal $K$ balances spatial locality, ensuring that each region contains a sufficient number of Gaussians to estimate a reliable mean sensitivity. Empirically, we find that $K=100$ achieves this balance: regions are fine-grained enough to capture local structure yet large enough to yield stable sensitivity aggregation. This choice consistently provides the best trade-off between pruning precision and reconstruction stability, as reflected in Table~\ref{tab:ablation_k-r-combined_results}. 
Figures \ref{fig:Ablation_cluster} visualize the impact of varying the number of clustering regions $K$. 

\begin{figure*}[!htb]
\centering
\begin{minipage}[t]{0.49\linewidth}
\centering
\includegraphics[width=0.95\columnwidth]{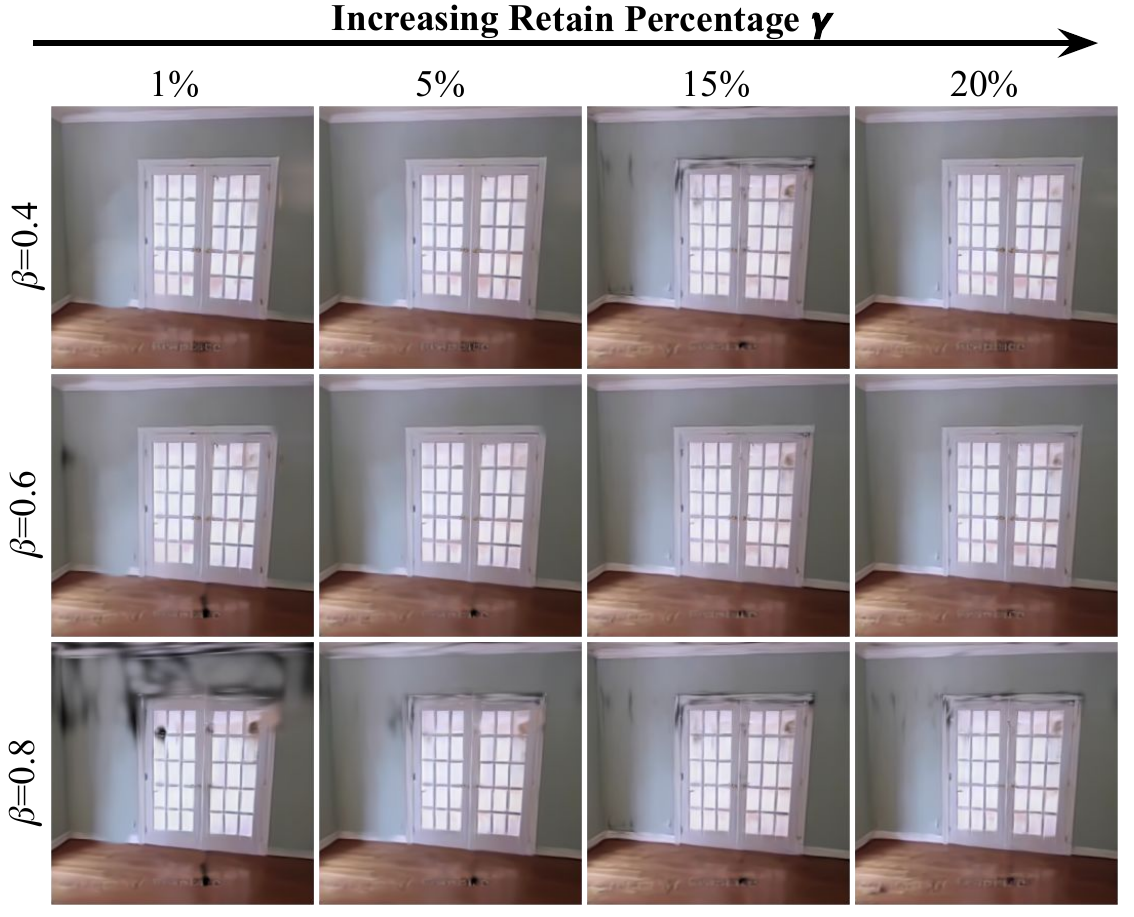}
\centerline{(a)}
\label{fig:Ablation_gauss_1}
\end{minipage}
\hfill
\begin{minipage}[t]{0.49\linewidth}
\centering
\includegraphics[width=0.93\columnwidth]{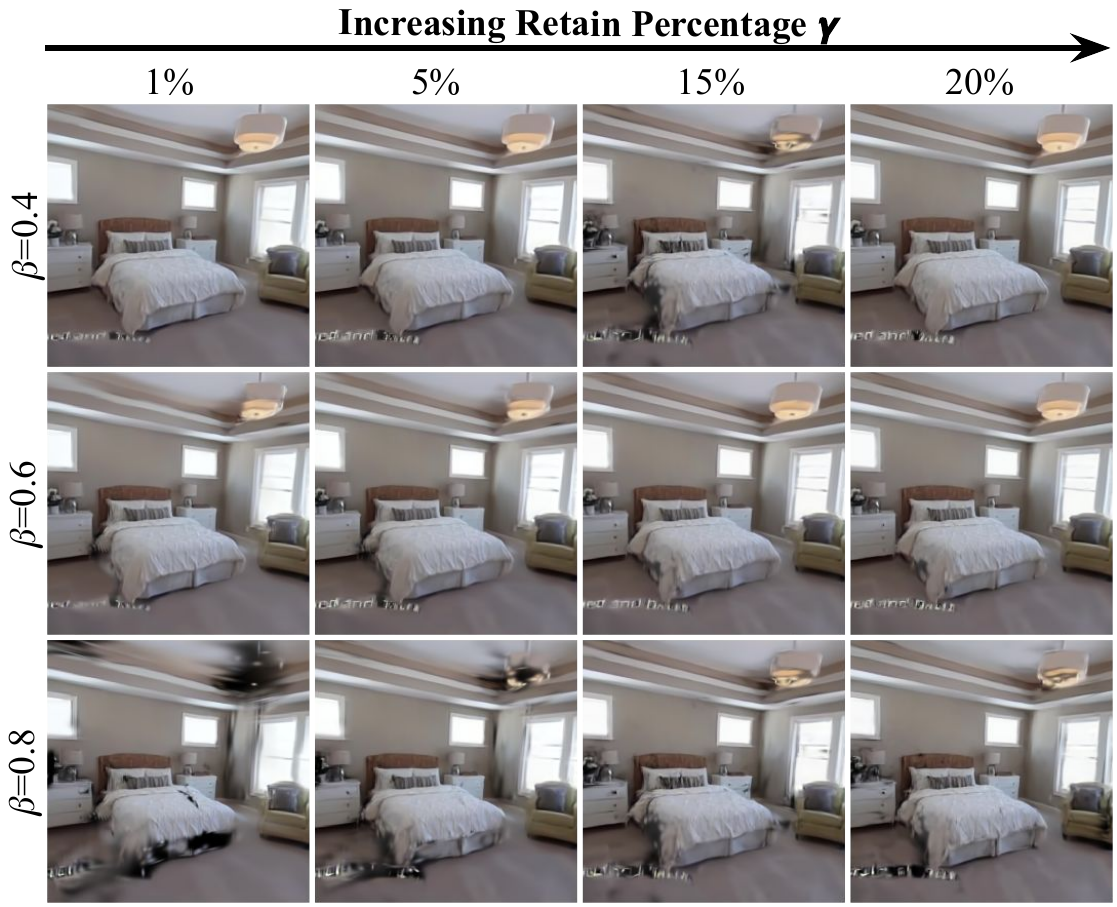}
\centerline{(b)}
\label{fig:Ablation_gauss_2}
\end{minipage}

\vspace{0.3cm}

\begin{minipage}[t]{0.49\linewidth}
\centering
\includegraphics[width=0.95\columnwidth]{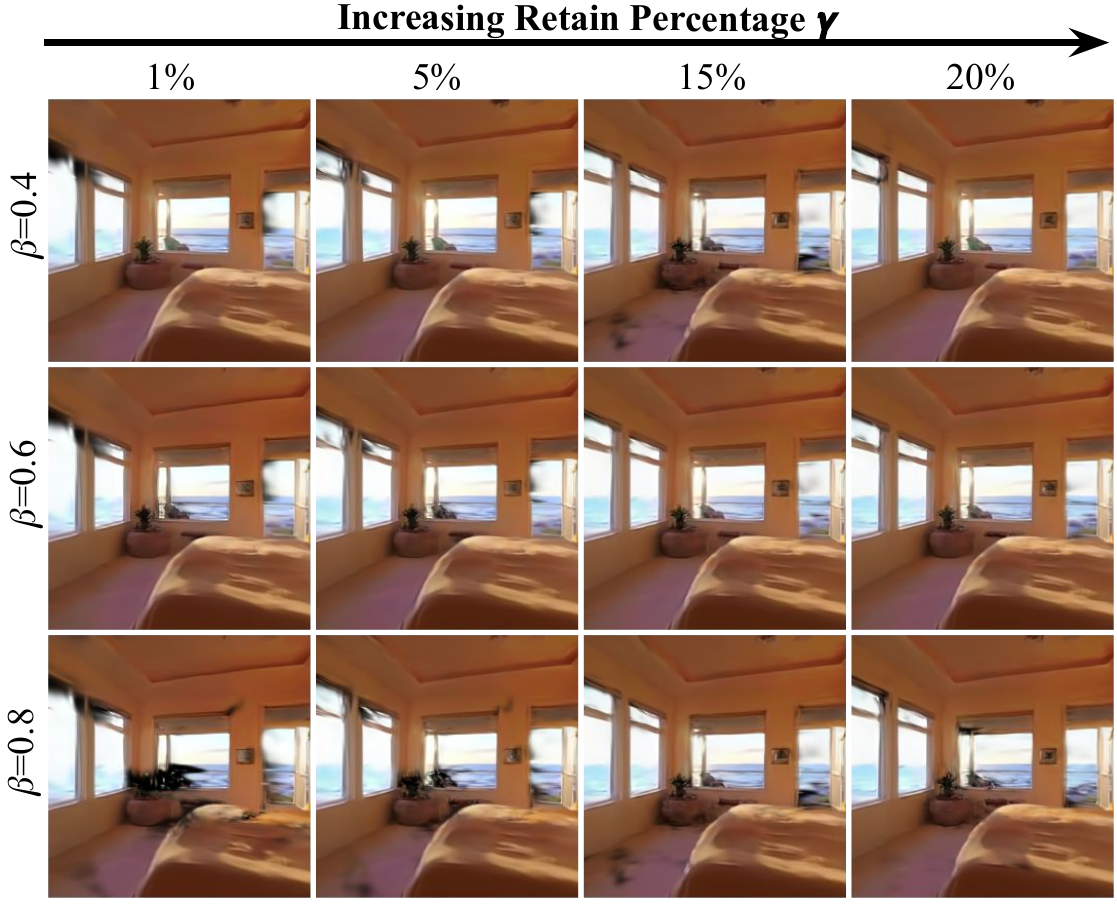}
\centerline{(c)}
\label{fig:Ablation_gauss_3}
\end{minipage}
\hfill
\begin{minipage}[t]{0.49\linewidth}
\centering
\includegraphics[width=0.93\columnwidth]{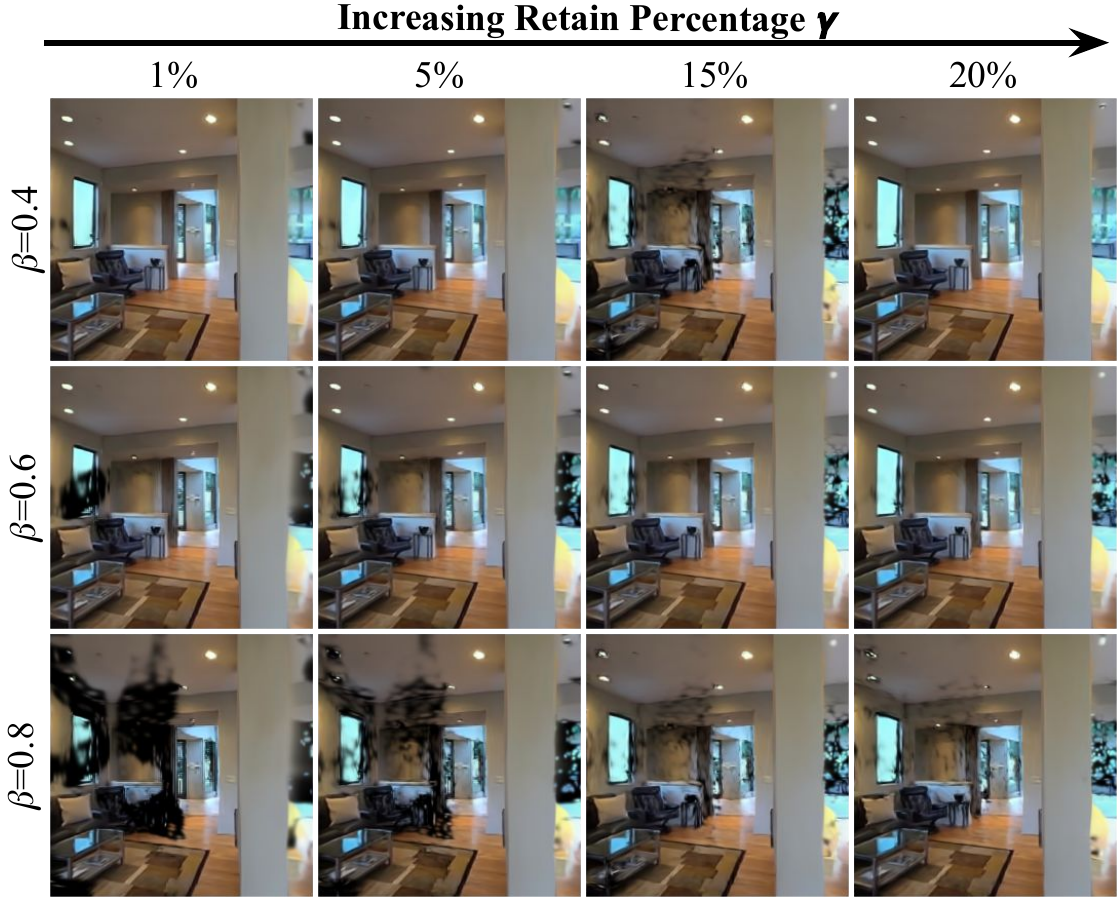}
\centerline{(d)}
\label{fig:Ablation_gauss_4}
\end{minipage}
\caption{\textbf{Ablation on Retention Percentage ($\gamma$).} Visual comparison illustrating the effect of the retention ratio $\gamma$. A low $\gamma$ leads to structural collapse, while a high $\gamma$ retains too much redundancy. The figures support the choice of a moderately sized $\gamma$ as the optimal balance for maintaining scene support and achieving aggressive, yet high-fidelity, pruning.}
\label{fig:Ablation_gauss}
\end{figure*}

\noindent \textbf{Choosing the retention ratio $\gamma$.}
The retention ratio $\gamma$ determines the fraction of Gaussians preserved within each selected low-sensitivity region. It maintains a minimal geometric scaffold for each pruned region while still allowing substantial pruning. A very small $\gamma$ (\textit{e.g.}, $\gamma < 5\%$) results in under-representation: pruned region lose critical spatial support, leading to structural collapse and degraded depth continuity. Conversely, overly large $\gamma$ (\textit{e.g.}, $\gamma > 15\%$) retains redundant Gaussians, diminishing pruning efficiency without notable gain. Additionally, $\gamma$ also influences how effectively the Sensitivity-Aware Decoder can expand retained Gaussians to fill pruned regions. A moderate ratio provides enough spatial anchors for smooth interpolation of attributes. This ensures that remaining Gaussians can adjust their scales and colors to approximate the visual contribution of the removed ones. Empirically, $\gamma = 10\%$ achieves this balance, maintaining high-fidelity reconstruction while permitting aggressive pruning (see Table~\ref{tab:ablation_k-r-combined_results}).
Figures \ref{fig:Ablation_gauss} show the influence of the retention ratio $\gamma$, which determines the fraction of Gaussians preserved within each low-sensitivity region. 

\noindent In summary, $K$ controls the spatial resolution of pruning and $r$ governs the minimum density of retained Gaussians. Effective pruning requires jointly optimizing both: (i) sufficiently fine spatial partitions to isolate low-sensitivity regions and (ii) a small but adequate retained subset to preserve structural cues. Our chosen configuration ($K=100$, $r=10\%$) satisfies these constraints, offering both stability and controllability across diverse scenes.

\textbf{Choosing the number of homogeneous regions $K$:}
The parameter $K$ determines the spatial granularity of our scene segregation. Increasing $K$ partitions the scene into finer regions, which enables more precise Gaussian allocation and directly improves overall reconstruction performance. However, as $K$ continues to increase, these performance gains eventually saturate, while the computational overhead and training time grow significantly. Empirically, we find that $K=100$ provides the optimal balance between reconstruction quality and training efficiency (Tab.~\ref{tab:ablation_horizontal_stack}).

\noindent \textbf{Choosing the retention ratio $\gamma$.}
The retention ratio $\gamma$ defines the fraction of Gaussians preserved within each pruned region to maintain a minimal geometric scaffold. An excessively small ratio induces structural collapse due to spatial under-representation. Conversely, a large ratio retains redundant primitives, diminishing pruning efficiency without visual benefit. A moderate $\gamma$ provides sufficient spatial anchors for the Sensitivity-Aware Decoder, enabling it to smoothly expand retained Gaussians and interpolate missing attributes to compensate for removed primitives. Empirically, $\gamma = 0.10$ achieves the optimal balance, it permits aggressive pruning in low-sensitivity regions while preserving high-fidelity reconstruction even under aggressive pruning regimes (Tab.~\ref{tab:ablation_horizontal_stack}).

\section{Dense View Input}
\label{sec:multiview}

\subsection{Extension to Instant Splat Per Scene 3DGS Representation}
To evaluate whether our pruning framework generalizes reliably under multi view input, we also tested the method using 3, 4 and 10 view inputs on the Horse scene from the Tanks and Temples dataset. Results can be seen in Table~\ref{tab:multiview-input-sensitivity}

\begin{table}
\centering
\setlength{\tabcolsep}{4pt}
\caption{InstantSplat extension for Multi-view reconstruction under varying pruning strengths. We evaluate our framework using 3, 4, and 10-view inputs on the Horse scene, comparing against InstantSplat. While InstantSplat exhibits rapid degradation at high pruning rates due to indiscriminate Gaussian removal, our method maintains significantly higher fidelity and degrades smoothly. Increasing input views improves absolute quality for both, yet our approach consistently outperforms the baseline across all budgets, demonstrating that sensitivity-guided pruning generalizes effectively to multi-view settings.}
\vspace{-0.15cm}
\resizebox{\linewidth}{!}{
\begin{tabular}{ll ccc ccc ccc}
\toprule
& & \multicolumn{3}{c}{$\beta=0.5$} & \multicolumn{3}{c}{$\beta=0.6$} & \multicolumn{3}{c}{$\beta=0.8$} \\
\cmidrule(lr){3-5} \cmidrule(lr){6-8} \cmidrule(lr){9-11}
Input & Method & PSNR$\uparrow$ & LPIPS$\downarrow$ & SSIM$\uparrow$ & PSNR$\uparrow$ & LPIPS$\downarrow$ & SSIM$\uparrow$ & PSNR$\uparrow$ & LPIPS$\downarrow$ & SSIM$\uparrow$ \\
\midrule
\multirow{2}{*}{3 Views} 
& InstantSplat & 20.46 & \cellcolor{red!40}0.258 & 0.706 & 19.32 & 0.321 & 0.662 & 15.48 & 0.479 & 0.508 \\
& \textbf{Ours} & \cellcolor{red!40}20.10 & 0.294 & \cellcolor{red!40}0.714 & \cellcolor{red!40}20.10 & \cellcolor{red!40}0.294 & \cellcolor{red!40}0.714 & \cellcolor{red!40}20.31 & \cellcolor{red!40}0.314 & \cellcolor{red!40}0.711 \\
\addlinespace[0.5em]

\multirow{2}{*}{4 Views} 
& InstantSplat & 21.37 & 0.248 & 0.738 & 19.67 & 0.310 & 0.681 & 15.56 & 0.469 & 0.510 \\
& \textbf{Ours} & \cellcolor{red!40}22.11 & \cellcolor{red!40}0.240 & \cellcolor{red!40}0.778 & \cellcolor{red!40}22.12 & \cellcolor{red!40}0.263 & \cellcolor{red!40}0.766 & \cellcolor{red!40}22.23 & \cellcolor{red!40}0.282 & \cellcolor{red!40}0.760 \\
\addlinespace[0.5em]

\multirow{2}{*}{10 Views} 
& InstantSplat & 22.99 & 0.187 & 0.811 & 20.66 & 0.249 & 0.746 & 14.83 & 0.416 & 0.558 \\
& \textbf{Ours} & \cellcolor{red!40}26.59 & \cellcolor{red!40}0.160 & \cellcolor{red!40}0.872 & \cellcolor{red!40}26.55 & \cellcolor{red!40}0.164 & \cellcolor{red!40}0.870 & \cellcolor{red!40}22.34 & \cellcolor{red!40}0.167 & \cellcolor{red!40}0.866 \\
\bottomrule
\end{tabular}
}
\label{tab:multiview-input-sensitivity}
\end{table}

\paragraph{Implementation.}
We integrate our pruning strategy into the InstantSplat pipeline as follows. Given $V \in \{3,4,10\}$ input views, we first train InstantSplat for 1000 iterations with densification disabled so that the number of Gaussians remains identical to the MASt3R point predictions.  
We then apply our sensitivity-based pruning once to remove a fraction of Gaussians according to the specified pruning strength, and subsequently fine-tune the remaining Gaussians for an additional 1000 iterations under the same training setup.  
This procedure isolates the effect of pruning under multi-view supervision while ensuring a consistent Gaussian budget across view counts.

\paragraph{Observations.}
Table~\ref{tab:multiview-input-sensitivity} summarizes the reconstruction quality at pruning strengths of $50\%$, $60\%$, and $80\%$.  
As expected, absolute performance improves with more input views, since multi-view supervision provides stronger geometric constraints and reduces inherent sparsity-related ambiguities.  
More importantly, for each view count, the reconstruction quality decreases smoothly and consistently as pruning becomes more aggressive, demonstrating stable controllability under multi-view input.

The gap between our method and InstantSplat widens substantially at higher pruning strengths, especially in the 4-view and 10-view settings.  
While InstantSplat exhibits steep degradation when aggressively pruned often collapsing due to the removal of structurally important Gaussians our region-aware sensitivity formulation selectively preserves minimal geometric support within each region, enabling the remaining Gaussians to adapt effectively during fine-tuning.  
Notably, even at $80\%$ pruning with 10-view input, visual fidelity remains high, indicating that multi-view redundancy allows for extremely compact representations without compromising perceptual quality.

Overall, these results show that our sensitivity-guided pruning generalizes robustly across varying numbers of input views and remains compatible with feed-forward reconstruction pipelines beyond the standard 2-view setting.

\subsection{Results of ours on Dl3DV and RE10K dataset}
Results for AnySplat on DL3DV dataset where we do not finetune the remaining Gaussians are included in Table~\ref{tab:results_withoutfinetuning_anysplatt_comparison_dl3dv}, and zero-shot results on RE10K for AnySplat are reported in Table~\ref{tab:anysplat_vs_ours}.

\begin{table}
\centering
\setlength{\tabcolsep}{4pt}
\caption{\textbf{Results with AnySplat on DL3DV dataset: } Here we do not finetune the remaining Gaussians.}
\resizebox{\linewidth}{!}{
\begin{tabular}{llccccccccc}
\toprule
& & \multicolumn{3}{c}{$\beta=0.4$} & \multicolumn{3}{c}{$\beta=0.6$} & \multicolumn{3}{c}{$\beta=0.8$} \\
\cmidrule(lr){3-5} \cmidrule(lr){6-8} \cmidrule(lr){9-11}
 & Method & PSNR$\uparrow$ & LPIPS$\downarrow$ & SSIM$\uparrow$ & PSNR$\uparrow$ & LPIPS$\downarrow$ & SSIM$\uparrow$ & PSNR$\uparrow$ & LPIPS$\downarrow$ & SSIM$\uparrow$ \\ 
\midrule
\multirow{4}{*}{\rotatebox[origin=c]{90}{3 Views}}
& EAGLES        & 5.59  & 0.721 & 0.02 & 5.43  & 0.727 & 0.01 & 5.36  & 0.727 & 0.00 \\
& LightGaussian & \cellcolor{orange!40}5.78 & \cellcolor{orange!40}0.706 & \cellcolor{orange!40}0.04 & \cellcolor{orange!40}5.60 & \cellcolor{orange!40}0.720 & \cellcolor{orange!40}0.02 & \cellcolor{orange!40}5.44 & 0.729 & \cellcolor{orange!40}0.01 \\
& PUP3DGS       & 5.68  & 0.712 & 0.03 & 5.51  & 0.720 & 0.01 & 5.40  & \cellcolor{orange!40}0.725 & \cellcolor{orange!40}0.01 \\
& \textbf{Ours} & \cellcolor{red!40}20.87 & \cellcolor{red!40}0.360 & \cellcolor{red!40}0.61 & \cellcolor{red!40}20.15 & \cellcolor{red!40}0.441 & \cellcolor{red!40}0.56 & \cellcolor{red!40}19.34 & \cellcolor{red!40}0.529 & \cellcolor{red!40}0.50 \\
\midrule
\multirow{4}{*}{\rotatebox[origin=c]{90}{6 Views}}
& EAGLES        & 5.89  & 0.709 & 0.03 & 5.58  & 0.723 & 0.01 & 5.41  & 0.725 & 0.01 \\
& LightGaussian & \cellcolor{orange!40}6.38 & \cellcolor{orange!40}0.673 & \cellcolor{orange!40}0.08 & \cellcolor{orange!40}5.98 & \cellcolor{orange!40}0.702 & \cellcolor{orange!40}0.04 & \cellcolor{orange!40}5.61 & 0.722 & \cellcolor{orange!40}0.02 \\
& PUP3DGS       & 6.15  & 0.690 & 0.05 & 5.77  & 0.709 & 0.03 & 5.51  & \cellcolor{orange!40}0.720 & 0.01 \\
& \textbf{Ours} & \cellcolor{red!40}19.80 & \cellcolor{red!40}0.379 & \cellcolor{red!40}0.56 & \cellcolor{red!40}19.47 & \cellcolor{red!40}0.438 & \cellcolor{red!40}0.53 & \cellcolor{red!40}19.02 & \cellcolor{red!40}0.506 & \cellcolor{red!40}0.49 \\
\midrule
\multirow{4}{*}{\rotatebox[origin=c]{90}{9 Views}}
& EAGLES        & 6.05  & 0.703 & 0.04 & 5.64  & 0.720 & 0.02 & 5.44  & 0.726 & 0.01 \\
& LightGaussian & \cellcolor{orange!40}6.69 & \cellcolor{orange!40}0.656 & \cellcolor{orange!40}0.10 & \cellcolor{orange!40}6.18 & \cellcolor{orange!40}0.688 & \cellcolor{orange!40}0.06 & \cellcolor{orange!40}5.73 &  \cellcolor{orange!40}0.717 & \cellcolor{orange!40}0.03 \\
& PUP3DGS       & 6.44  & 0.675 & 0.08 & 5.93  & 0.702 & 0.04 & 5.59  &0.718 & 0.02 \\
& \textbf{Ours} & \cellcolor{red!40}19.14 & \cellcolor{red!40}0.391 & \cellcolor{red!40}0.54 & \cellcolor{red!40}18.94 & \cellcolor{red!40}0.439 & \cellcolor{red!40}0.52 & \cellcolor{red!40}18.66 & \cellcolor{red!40}0.496 & \cellcolor{red!40}0.49 \\
\midrule
\multirow{4}{*}{\rotatebox[origin=c]{90}{16 Views}}
& EAGLES        & 6.14  & 0.699 & 0.05 & 5.69  & 0.719 & 0.02 & 5.48  & 0.726 & 0.01 \\
& LightGaussian & \cellcolor{orange!40}7.13 & \cellcolor{orange!40}0.639 & \cellcolor{orange!40}0.12 & \cellcolor{orange!40}6.50 & \cellcolor{orange!40}0.673 & \cellcolor{orange!40}0.08 & \cellcolor{orange!40}5.90 & \cellcolor{orange!40}0.709 & \cellcolor{orange!40}0.04 \\
& PUP3DGS       & 6.80  & 0.661 & 0.10 & 6.13  & 0.694 & 0.05 & 5.65  & 0.717 & 0.02 \\
& \textbf{Ours} & \cellcolor{red!40}18.60 & \cellcolor{red!40}0.424 & \cellcolor{red!40}0.49 & \cellcolor{red!40}18.49 & \cellcolor{red!40}0.458 & \cellcolor{red!40}0.48 & \cellcolor{red!40}18.33 & \cellcolor{red!40}0.504 & \cellcolor{red!40}0.46 \\
\midrule
\multirow{4}{*}{\rotatebox[origin=c]{90}{32 Views}}
& EAGLES        & 6.46  & 0.683 & 0.07 & 5.77  & 0.711 & 0.03 & 5.43  & 0.723 & 0.01 \\
& LightGaussian & \cellcolor{orange!40}7.48 & \cellcolor{orange!40}0.629 & \cellcolor{orange!40}0.15 & \cellcolor{orange!40}6.83 & \cellcolor{orange!40}0.657 & \cellcolor{orange!40}0.10 & \cellcolor{orange!40}6.04 & \cellcolor{orange!40}0.697 & \cellcolor{orange!40}0.04 \\
& PUP3DGS       & 7.24  & 0.642 & 0.13 & 6.39  & 0.682 & 0.07 & 5.67  & 0.714 & 0.03 \\
& \textbf{Ours} & \cellcolor{red!40}17.24 & \cellcolor{red!40}0.476 & \cellcolor{red!40}0.45 & \cellcolor{red!40}17.19 & \cellcolor{red!40}0.502 & \cellcolor{red!40}0.44 & \cellcolor{red!40}17.19 & \cellcolor{red!40}0.502 & \cellcolor{red!40}0.44 \\
\bottomrule
\end{tabular}
}
\label{tab:results_withoutfinetuning_anysplatt_comparison_dl3dv}
\end{table}

\begin{table}
    \centering
    \setlength{\tabcolsep}{12pt}

    \caption{Zero Shot Results on AnySplat for RE10K dataset}
    \resizebox{\linewidth}{!}{
    \begin{tabular}{l ccc ccc}
    \toprule
    & \multicolumn{3}{c}{AnySplat} & \multicolumn{3}{c}{Ours} \\
    \cmidrule(lr){2-4} \cmidrule(lr){5-7}
    Input & PSNR$\uparrow$ & LPIPS$\downarrow$ & SSIM$\uparrow$ & PSNR$\uparrow$ & LPIPS$\downarrow$ & SSIM$\uparrow$ \\
    \midrule
    3 Views  & 21.35 & \cellcolor{red!40}0.147 & 0.552 & \cellcolor{red!40}21.47 & 0.148 & \cellcolor{red!40}0.554 \\
    6 Views  & 23.22 & \cellcolor{red!40}0.137 & 0.662 & \cellcolor{red!40}23.33 & \cellcolor{red!40}0.137 & \cellcolor{red!40}0.669 \\
    16 Views & 24.29 & \cellcolor{red!40}0.140 & 0.739 & \cellcolor{red!40}25.04 & \cellcolor{red!40}0.140 & \cellcolor{red!40}0.764 \\
    \bottomrule
    \end{tabular}
    }
    \label{tab:anysplat_vs_ours}
\end{table}

\section{Algorithm}
\label{sec:algo}
\cref{alg:one-shot-pruning} details our one-shot pruning and refinement procedure. Given context views and a target sparsity budget $\beta$ 1, we first generate a dense, pixel-aligned Gaussian field and compute per-primitive sensitivity scores via differentiable rendering. To preserve spatial coherence, Gaussians are clustered into $K$ homogeneous regions based on their 3D means. We then determine a sensitivity threshold by iteratively flagging the lowest-sensitivity regions for pruning until the total parameter count satisfies the budget. In these flagged regions, we retain only a minimal subset (ratio $\gamma$) to maintain spatial support, while high-sensitivity regions are preserved in full. Finally, the Sensitivity-Aware Decoder refines the attributes of the retained Gaussians to maximize reconstruction fidelity.

\begin{algorithm}[h]
\caption{One-Shot Sensitivity-Guided Gaussian Pruning}
\label{alg:one-shot-pruning}
\small
\begin{algorithmic}[1]
\REQUIRE Context views $I_1, I_2$, poses $v_1, v_2$; Budget $\beta$; Regions $K$; Ratio $\gamma$.
\ENSURE Pruned and refined Gaussian set $\{\hat{G}_i\}_{i \in R}$.
\STATE \textbf{Initialization:} $N \leftarrow 2HW$, $B \leftarrow \lfloor(1-\beta)N\rfloor$
\STATE $F \leftarrow \text{MASt3R}(I_1, I_2)$
\STATE Obtain $\mathcal{G}$ from $F$
\STATE Render $I_{v_1}^{r}, I_{v_2}^{r}$ from $\mathcal{G}$
\STATE $\{S_i\} \leftarrow \left\{ \left| \frac{\partial I_{v_1}^{r}}{\partial G_{\mu_i}} \right| + \left| \frac{\partial I_{v_2}^{r}}{\partial G_{\mu_i}}\right| \dots \left|\frac{\partial I_{v_m}^{r}}{\partial G_{\mu_i}} \right| \mid \forall G_i \in \mathcal{G} \right\}$
\STATE Cluster $\mathcal{G}$ by $\mu_i$ into $K$ regions $\{r_j\}_{j=1}^K$
\STATE Compute region sensitivity: $S_{r_j} = \sum_{G_i \in r_j} S_i$
\STATE Order regions by increasing sensitivity: $r_1, r_2, \dots, r_K$
\STATE $\ell \leftarrow 1,\ \mathcal{G}_{\mathrm{ret}} \leftarrow \emptyset$
\WHILE{$N_{\mathrm{curr}} > B$ \AND $\ell \leq K$}
    \STATE $\mathrm{Reduction} \leftarrow |r_\ell| - \lfloor \gamma |r_\ell| \rfloor$
    \STATE $N_{\mathrm{curr}} \leftarrow N_{\mathrm{curr}} - \mathrm{Reduction}$
    \STATE $\ell \leftarrow \ell + 1$
\ENDWHILE
\STATE $\mathcal{G}_{\mathrm{ret}} \leftarrow \emptyset$
\FOR{$j = 1$ \TO $K$}
    \IF{$j < \ell$}
        \STATE Obtain $\{G_i\}$ as top $\gamma|r_j|$ Gaussians from $r_j$ sorted by $S_i$ $\triangleright$ \textit{Pruned Region: Keep only top $\gamma\%$}
        \STATE $\mathcal{G}_{\mathrm{ret}} \leftarrow \mathcal{G}_{\mathrm{ret}} \cup \{G_i\}$
    \ELSE
        \STATE $\mathcal{G}_{\mathrm{ret}} \leftarrow \mathcal{G}_{\mathrm{ret}} \cup r_j$ $\triangleright$ \textit{High Sensitivity Region: Keep All}
    \ENDIF
\ENDFOR
\STATE $M_{i,j} = \mathds{1}\!\left[G_j \in \mathcal{G}_{\mathrm{ret}} \cap \mathcal{G}_i\right],\ j \in \{1,\dots,HW\},\ i \in \{1,2\}$
\STATE Form retained set $\mathcal{G}_{\mathrm{ret}}$ and binary masks $M_1, M_2$
\STATE $f_\theta(F, M) \rightarrow \{\hat{\mu}_i, \hat{\Sigma}_i, \hat{\alpha}_i, \widehat{\rho}_i\}_{i \in \mathcal{G}_{\mathrm{ret}}}$
\STATE \textbf{Output:} Return $\{\hat{G}_i\}_{i \in R}$
\end{algorithmic}
\end{algorithm}

\section{Rendering Speed analysis} 
\label{sec:speed}
Efficient rendering is a central motivation for controllable pruning in feed-forward 3D Gaussian pipelines. Reducing the number of Gaussians directly lowers rasterization cost, enabling significant speedups without sacrificing structural fidelity. To quantify this, we measure average Frame Per Second (FPS) across different pruning strengths. Specifically we rendered $1000$ novel views for each pruning percentage and report the average FPS. 
Table~\ref{tab:fps-multiview-input-results} and Figure~\ref{fig:FPS-Combined} summarize the results. FPS increases monotonically with pruning strength, validating the computational benefit of removing low-sensitivity Gaussians. The benefit is even more pronounced: FPS jumps from $117.2$ ($\beta=0.0$) to $282.9$ at $\beta=0.8$ pruning, yielding more than a $2.4$ times speedup and effectively transforming a heavy multi view renderer into a real-time system.

Despite these substantial gains, reconstruction quality remains stable over moderate pruning ranges, thanks to our sensitivity-guided region selection and the decoder’s ability to adaptively redistribute representational capacity. This enables a practical trade-off controlled at inference time:
high sparsity for interactive settings (e.g., AR/VR preview, robotics, rapid exploration) or lower sparsity for high-fidelity offline rendering.

In summary, the results demonstrate that our method not only enhances representational compactness but also unlocks significant real-time rendering benefits across a broad range of multi-view configurations substantially outperforming standard feed-forward 3DGS models in speed–quality trade-offs. 

Similarly we compare the latency of our method along with baselines in generating 3D Gaussians given multi view input. Table~\ref{tab:latency-of-method} and Figure~\ref{fig:pareto_plot} reports the same where we can see that while our method takes similar time compared to the traditional feed forward pipeline to generate 3D Gaussians, we are substantially better than the baselines where we need to fine tune the baselines. Our Sensitivity Aware Decoder uses $84$M parameter adding to about $0.3$GB of GPU memory. Thus demonstrating that our one-shot sensitivity aware based pruning method is practical in every feed forward reconstruction scenarios.

\subsection{Inference Time Analysis}
\begin{figure}
\centering
    \includegraphics[width=0.8\linewidth]{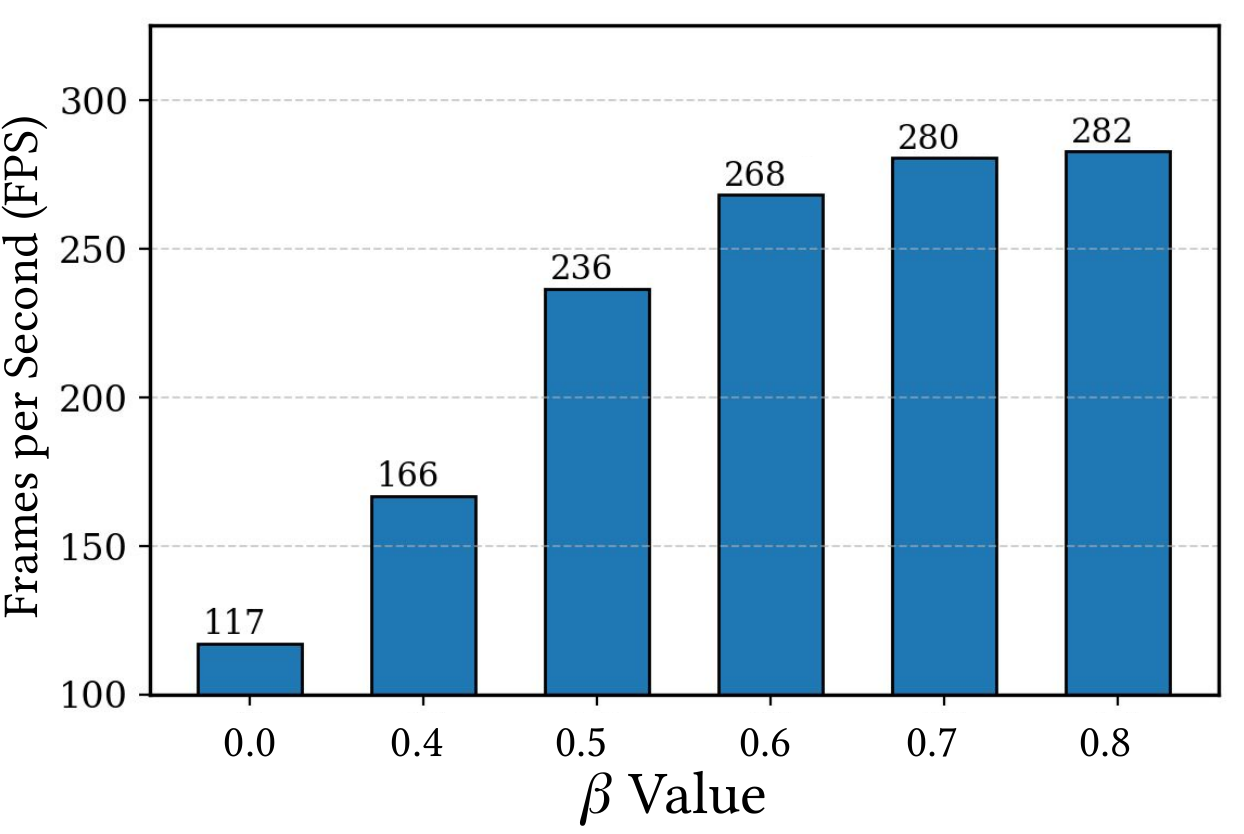}
    \caption{Frame-Per-Second analysis with different strength of $\beta$, we observe consistent increase in FPS as $\beta$ increases demonstrating significant gain in inference time performance}
    \label{fig:FPS-Combined}
    \vspace{-7mm}
\end{figure}

\begin{figure}
\centering
    \includegraphics[width=0.8\linewidth]{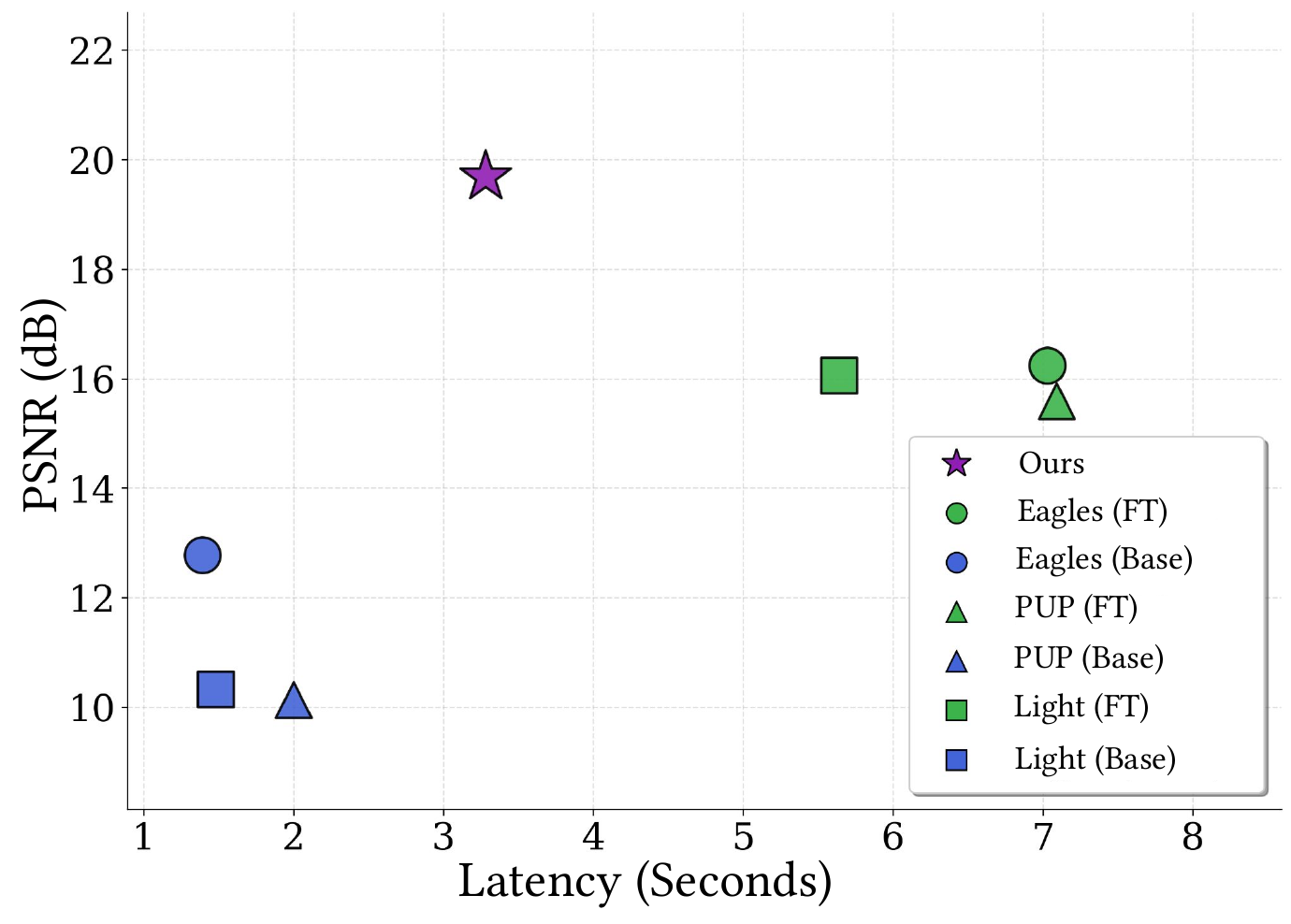}
    \caption{Pareto Plot to compare inference time latency with quality of ours with existing methods for $\beta=0.8$}
    \label{fig:pareto_plot}
\end{figure}

Figure~\ref{fig:FPS-Combined} shows that rendering throughput increases monotonically with the pruning ratio, yielding up to a $2.4\times$ speedup at $\beta = 0.8$ relative to the unpruned backbone. By systematically eliminating low-sensitivity Gaussians, our method drastically reduces the rendering cost while preserving structural fidelity. The frame rate accelerates yielding a $2.4\times$ speedup. Figure~\ref{fig:pareto_plot} plots PSNR against end-to-end latency for our method and the post-hoc pruning baselines, evaluated both with and without per-scene fine-tuning. The baselines fall into two regimes, neither competitive with our method. Without fine-tuning, they are fast but reconstruction quality collapses; with fine-tuning, quality partially recovers but latency roughly doubles ours, since per-scene optimization is the dominant cost. Our method outperforms in both regimes, achieving the highest PSNR ($\sim 19.7$\,dB) at moderate latency ($\sim 3.3$ s). The substantially reduced active primitive count also lowers GPU memory consumption, facilitating more efficient resource utilization. Comprehensive evaluations of rendering speed, memory footprint, and end-to-end latency are provided in the supplementary.

\begin{table}
\centering
\setlength{\tabcolsep}{16pt}
\caption{\textbf{Frames Per Second (FPS) Analysis for Multi-View Input.} Frames Per Second achieved by our method across varying levels of \textbf{pruning strength}.}
\vspace{-0.15cm}
\resizebox{0.4\linewidth}{!}{
\begin{tabular}{@{}l|l@{}}
\toprule
$\beta$ value & FPS \\ \midrule
$0.0$ & 117 \\
$0.4$ & 166 \\
$0.5$ & 236 \\
$0.6$ & 268 \\
$0.7$ & 280 \\
$0.8$ & 282 \\ \bottomrule
\end{tabular}
}
\label{tab:fps-multiview-input-results}
\end{table}

\begin{table}[h]
\centering
\setlength{\tabcolsep}{8pt}
\caption{Latency Comparison of ours with baselines. Latency of our one shot sensitivity based pruning method is similar to the traditional feed forward pipeline and substantially lower than the baseline when we fine tune the remaining Gaussians.}
\resizebox{0.6\linewidth}{!}{
\begin{tabular}{@{}l|l@{}}
\toprule
\textbf{Method}                & \textbf{Time (s)} \\ \midrule
EAGLES (With Finetuning)    & 7.03 \\
PUP3DGS (With Finetuning)   & 7.09  \\
LightGaussian (With Finetuning) & 5.64 \\
EAGLES (Without Finetuning) & 1.39 \\
PUP3DGS (Without Finetuning) & 2.00 \\ 
LightGaussian (Without Finetuning) & 1.48 \\
Ours                           & 3.28              \\ \bottomrule
\end{tabular}
}

\label{tab:latency-of-method}
\end{table}

\begin{table}
\centering
\setlength{\tabcolsep}{6pt}
\caption{\textbf{ACID results on pixelSplat and MVSplat backbones without finetuning.}
Consistent with RE10K, baselines deteriorate with higher pruning levels due to region-level 
coverage loss, whereas our method retains structural fidelity even at extreme sparsity.}

\resizebox{\linewidth}{!}{
\begin{tabular}{ll ccc ccc ccc}
\toprule
& & \multicolumn{3}{c}{$\beta=0.4$} & \multicolumn{3}{c}{$\beta=0.6$} & \multicolumn{3}{c}{$\beta=0.8$} \\
\cmidrule(lr){3-5} \cmidrule(lr){6-8} \cmidrule(lr){9-11}
\cmidrule(lr){3-5} \cmidrule(lr){6-8} \cmidrule(lr){9-11}
Baseline & Method & PSNR$\uparrow$ & LPIPS$\downarrow$ & SSIM$\uparrow$ & PSNR$\uparrow$ & LPIPS$\downarrow$ & SSIM$\uparrow$ & PSNR$\uparrow$ & LPIPS$\downarrow$ & SSIM$\uparrow$ \\
\midrule
\multirow{3}{*}{pixelSplat} 
& LightGaussian & \cellcolor{orange!40}23.27 & 0.379 & \cellcolor{orange!40}0.684 & \cellcolor{red!40}22.34 & 0.428 & 0.643 & \cellcolor{orange!40}20.21 & \cellcolor{orange!40}0.498 & \cellcolor{orange!40}0.582 \\
& EAGLES        & \cellcolor{red!40}25.14 & \cellcolor{red!40}0.249 & \cellcolor{red!40}0.795 & 19.63 & \cellcolor{orange!40}0.376 & \cellcolor{red!40}0.667 & 13.58 & 0.551 & 0.434 \\
& PUP-3DGS      & 19.65 & 0.340 & 0.660 & 13.78 & 0.451 & 0.535 & 11.65 & 0.512 & 0.450 \\
\addlinespace[0.5em]
\multirow{3}{*}{MVSplat}   
& LightGaussian & 8.09  & 0.720 & 0.094 & 7.54  & 0.736 & 0.072 & 6.88  & 0.757 & 0.048 \\
& EAGLES        & 14.86 & 0.507 & 0.460 & 11.56 & 0.601 & 0.294 & 8.80  & 0.684 & 0.139 \\
& PUP-3DGS      & 11.43 & 0.395 & 0.563 & 9.32  & 0.488 & 0.410 & 7.81  & 0.590 & 0.239 \\
\midrule
\textbf{Ours} & & 22.55 & \cellcolor{orange!40}0.288 & 0.668 & \cellcolor{orange!40}21.99 & \cellcolor{red!40}0.313 & \cellcolor{orange!40}0.652 & \cellcolor{red!40}20.48 & \cellcolor{red!40}0.371 & \cellcolor{red!40}0.604 \\
\bottomrule
\end{tabular}
}
\label{tab:pixel_mvsplat_acid_woft}
\end{table}

\begin{table}
\centering
\setlength{\tabcolsep}{6pt}
\caption{\textbf{RE10K results on pixelSplat and MVSplat backbones without finetuning.}
Our one-shot pruning method maintains strong reconstruction quality across all pruning strengths,
while baseline pruning heuristics exhibit severe degradation as sparsity increases.}

\resizebox{\linewidth}{!}{
\begin{tabular}{ll ccc ccc ccc}
\toprule
& & \multicolumn{3}{c}{$\beta=0.4$} & \multicolumn{3}{c}{$\beta=0.6$} & \multicolumn{3}{c}{$\beta=0.8$} \\
\cmidrule(lr){3-5} \cmidrule(lr){6-8} \cmidrule(lr){9-11}
Baseline & Method & PSNR$\uparrow$ & LPIPS$\downarrow$ & SSIM$\uparrow$ & PSNR$\uparrow$ & LPIPS$\downarrow$ & SSIM$\uparrow$ & PSNR$\uparrow$ & LPIPS$\downarrow$ & SSIM$\uparrow$ \\
\midrule
\multirow{3}{*}{pixelSplat} 
& LightGaussian & 21.32 & 0.349 & 0.720 & 19.83 & 0.413 & 0.670 & \cellcolor{orange!40}16.23 & 0.517 & \cellcolor{orange!40}0.570 \\
& EAGLES        & \cellcolor{red!40}24.75 & \cellcolor{red!40}0.193 & \cellcolor{red!40}0.840 & \cellcolor{orange!40}20.52 & \cellcolor{orange!40}0.313 & \cellcolor{red!40}0.753 & 13.58 & \cellcolor{orange!40}0.492 & 0.468 \\
& PUP-3DGS      & 16.21 & 0.382 & 0.619 & 14.16 & 0.417 & 0.587 & 11.01 & 0.502 & 0.469 \\
\addlinespace[0.5em]
\multirow{3}{*}{MVSplat}   
& LightGaussian & 7.71  & 0.693 & 0.132 & 7.02  & 0.711 & 0.100 & 6.19  & 0.730 & 0.068 \\
& EAGLES        & 7.52  & 0.724 & 0.073 & 10.51 & 0.599 & 0.284 & 7.84  & 0.685 & 0.133 \\
& PUP-3DGS      & 11.51 & 0.375 & 0.587 & 9.13  & 0.467 & 0.434 & 7.14  & 0.567 & 0.248 \\
\midrule
\textbf{Ours} & & \cellcolor{orange!40}22.30 & \cellcolor{orange!40}0.223 & \cellcolor{orange!40}0.756 & \cellcolor{red!40}21.55 & \cellcolor{red!40}0.244 & \cellcolor{orange!40}0.737 & \cellcolor{red!40}19.69 & \cellcolor{red!40}0.298 & \cellcolor{red!40}0.683 \\
\bottomrule
\end{tabular}
}
\label{tab:pixel_mvsplat_re10k_woft}
\end{table}

\begin{table}
\centering
\setlength{\tabcolsep}{6pt}
\caption{\textbf{RE10K results on pixelSplat and MVSplat backbones with finetuning.}
Even after optimization, baselines remain limited by missing region support and exhibit over-smoothed,
distorted reconstructions. Our method avoids these artifacts and preserves high-quality geometry.}

\resizebox{\linewidth}{!}{
\begin{tabular}{ll ccc ccc ccc}
\toprule
& & \multicolumn{3}{c}{$\beta=0.4$} & \multicolumn{3}{c}{$\beta=0.6$} & \multicolumn{3}{c}{$\beta=0.8$} \\
\cmidrule(lr){3-5} \cmidrule(lr){6-8} \cmidrule(lr){9-11}
Base & Method & PSNR$\uparrow$ & LPIPS$\downarrow$ & SSIM$\uparrow$ & PSNR$\uparrow$ & LPIPS$\downarrow$ & SSIM$\uparrow$ & PSNR$\uparrow$ & LPIPS$\downarrow$ & SSIM$\uparrow$ \\
\midrule
\multirow{2}{*}{pixelSplat} 
& EAGLES        & 12.16 & 0.703 & 0.104 & 11.85 & 0.670 & 0.131 & \cellcolor{orange!40}13.03 & \cellcolor{orange!40}0.612 & 0.240 \\
& PUP-3DGS      & \cellcolor{orange!40}14.31 & \cellcolor{orange!40}0.610 & \cellcolor{orange!40}0.282 & \cellcolor{orange!40}14.15 & \cellcolor{orange!40}0.607 & \cellcolor{orange!40}0.290 & 12.48 & 0.623 & \cellcolor{orange!40}0.271 \\
\addlinespace[0.5em]
\multirow{3}{*}{MVSplat}   
& LightGaussian & 10.94 & 0.702 & 0.113 & 10.40 & 0.702 & 0.126 & 9.05  & 0.710 & 0.109 \\
& EAGLES        & 11.44 & 0.686 & 0.116 & 11.20 & 0.683 & 0.140 & 9.79  & 0.706 & 0.122 \\
& PUP-3DGS      & 9.20  & 0.683 & 0.055 & 8.25  & 0.683 & 0.053 & 7.12  & 0.685 & 0.052 \\
\midrule
\textbf{Ours} & & \cellcolor{red!40}22.30 & \cellcolor{red!40}0.223 & \cellcolor{red!40}0.756 & \cellcolor{red!40}21.55 & \cellcolor{red!40}0.245 & \cellcolor{red!40}0.737 & \cellcolor{red!40}19.69 & \cellcolor{red!40}0.298 & \cellcolor{red!40}0.683 \\
\bottomrule
\end{tabular}
}
\label{tab:pixel_mvsplat_re10k_ft_1}
\end{table}

\begin{table}[!htb]
\centering
\setlength{\tabcolsep}{6pt}
\caption{\textbf{ACID results on pixelSplat and MVSplat backbones with finetuning.}
Finetuning improves baseline performance moderately but cannot recover missing structural information
from aggressively pruned regions. Our approach continues to deliver stable, high-quality reconstructions
under all pruning strengths.}

\resizebox{\linewidth}{!}{
\begin{tabular}{ll ccc ccc ccc}
\toprule
& & \multicolumn{3}{c}{$\beta=0.4$} & \multicolumn{3}{c}{$\beta=0.6$} & \multicolumn{3}{c}{$\beta=0.8$} \\
\cmidrule(lr){3-5} \cmidrule(lr){6-8} \cmidrule(lr){9-11}
Base & Method & PSNR$\uparrow$ & LPIPS$\downarrow$ & SSIM$\uparrow$ & PSNR$\uparrow$ & LPIPS$\downarrow$ & SSIM$\uparrow$ & PSNR$\uparrow$ & LPIPS$\downarrow$ & SSIM$\uparrow$ \\
\midrule
\multirow{2}{*}{pixelSplat}
& EAGLES        & 12.61 & 0.688 & 0.069 & 12.99 & 0.637 & 0.166 & \cellcolor{orange!40}13.99 & \cellcolor{orange!40}0.607 & 0.247 \\
& PUP-3DGS      & \cellcolor{orange!40}14.31 & \cellcolor{orange!40}0.610 & \cellcolor{orange!40}0.282 & \cellcolor{orange!40}14.15 & \cellcolor{orange!40}0.607 & \cellcolor{orange!40}0.290 & 12.48 & 0.623 & \cellcolor{orange!40} 0.271 \\
\addlinespace[0.5em]
\multirow{3}{*}{MVSplat}
& LightGaussian & 11.99 & 0.688 & 0.136 & 10.80 & 0.703 & 0.119 & 9.28  & 0.729 & 0.085 \\
& EAGLES        & 12.50 & 0.677 & 0.122 & 12.15 & 0.679 & 0.144 & 10.62 & 0.705 & 0.118 \\
& PUP-3DGS      & 9.26  & 0.680 & 0.046 & 8.27  & 0.687 & 0.037 & 7.52  & 0.697 & 0.037 \\
\midrule
\textbf{Ours} & & \cellcolor{red!40}22.55 & \cellcolor{red!40}0.288 & \cellcolor{red!40}0.668 & \cellcolor{red!40}21.99 & \cellcolor{red!40}0.313 & \cellcolor{red!40}0.652 & \cellcolor{red!40}20.48 & \cellcolor{red!40}0.371 & \cellcolor{red!40}0.604 \\
\bottomrule
\end{tabular}
}
\label{tab:pixel_mvsplat_acid_ft_1}
\end{table}

\begin{table}[!htb]
    \centering
    \begin{minipage}{0.48\linewidth}
        \centering
        \setlength{\tabcolsep}{10pt}
        \caption{\textbf{ACID 0\% pruning performance.} For marginal pruning we use the pretrain decoder used to calculate sensitivity as our 3D Gaussian prediction.}
        \resizebox{\linewidth}{!}{
            \begin{tabular}{@{}l|ccc@{}}
            \toprule
            \textbf{0\% Pruning} & \textbf{PSNR$\uparrow$} & \textbf{LPIPS$\downarrow$} & \textbf{SSIM$\uparrow$} \\ \midrule
            NoPoSplat & 25.999 & 0.190 & 0.782 \\
            Ours      & 25.999 & 0.190 & 0.782 \\ \bottomrule
            \end{tabular}
        }
        \label{tab:noprune_acid}
    \end{minipage}
    \hfill
    \begin{minipage}{0.48\linewidth}
        \centering
        \setlength{\tabcolsep}{10pt}
        \caption{\textbf{RE10K 0\% pruning performance.} We use pretrained frozen decoder incase of marginal pruning to maintain the quality.}
        \resizebox{\linewidth}{!}{
            \begin{tabular}{@{}l|ccc@{}}
            \toprule
            \textbf{0\% Pruning} & \textbf{PSNR$\uparrow$} & \textbf{LPIPS$\downarrow$} & \textbf{SSIM$\uparrow$} \\ \midrule
            NoPoSplat & 25.086 & 0.161 & 0.839 \\
            Ours      & 25.086 & 0.161 & 0.839 \\ \bottomrule
            \end{tabular}
        }

        \label{tab:noprune_re10k}
    \end{minipage}
\end{table}

\section{Results on Additional Backbones}
\label{sec:add_backbone}

We further evaluate our method on two additional feed-forward backbones, pixelSplat and MVSplat, which represent dataset-level and multiview aggregation priors, respectively. Table~\ref{tab:pixel_mvsplat_re10k_woft} ,~\ref{tab:pixel_mvsplat_acid_woft} report the results on RE10K and ACID with and without finetuning., while Table~\ref{tab:pixel_mvsplat_re10k_ft_1},~\ref{tab:pixel_mvsplat_acid_ft_1} present the corresponding finetuned results.

Across all pruning levels and for both backbones, our method delivers consistently strong performance, particularly in the high-pruning regime where baselines degrade sharply. pixelSplat and MVSplat pruning heuristics often remove entire regions of the scene, producing large missing-coverage artifacts that cannot be recovered without optimization. In contrast, our sensitivity-guided pruning preserves a minimal set of structurally important Gaussians per region, enabling faithful reconstruction under aggressive sparsity.
When we finetune, baseline methods continue to exhibit pronounced over-smoothing and “blobby’’ deformation due to the lack of structural support after pruning. Our method avoids these artifacts, maintaining detailed geometry even at $\beta=0.8$. These experiments demonstrate that our framework generalizes robustly across very different feed-forward backbones and consistently yields reliable reconstructions independent of the underlying priors.

While our method consistently outperforms all baselines across moderate and high pruning strengths, we also include results for $\beta=0$. When there is no pruning to be applied (i.e. $\beta=0)$ As shown in Table~\ref{tab:noprune_acid},~\ref{tab:noprune_re10k}, our model is slightly below the pretrained feed forward backbone at 0\% pruning. This behavior is expected: unlike the backbone which is explicitly optimized for dense Gaussian prediction our decoder is trained to handle a distribution of pruning strengths, including highly sparse configurations. Consequently, the decoder learns to allocate representational capacity flexibly rather than exclusively optimizing for the dense $\beta=0.0$ regime. This mild trade-off enables strong generalization across all pruning ratios and is negligible compared to the large gains achieved under realistic budget constrained settings.

\section{Qualitative results}
\label{sec:add_qual}
This section presents qualitative comparisons and visualizations to further validate the effectiveness of our sensitivity-guided pruning framework and the necessity of its core components, complementing the main paper's results.

\subsection{Baselines comparisons with Finetuning.}
\label{ssec:ft}
\begin{figure*}[!htb]
\centering
\begin{minipage}[t]{0.49\linewidth}
\centering
\includegraphics[width=0.95\columnwidth]{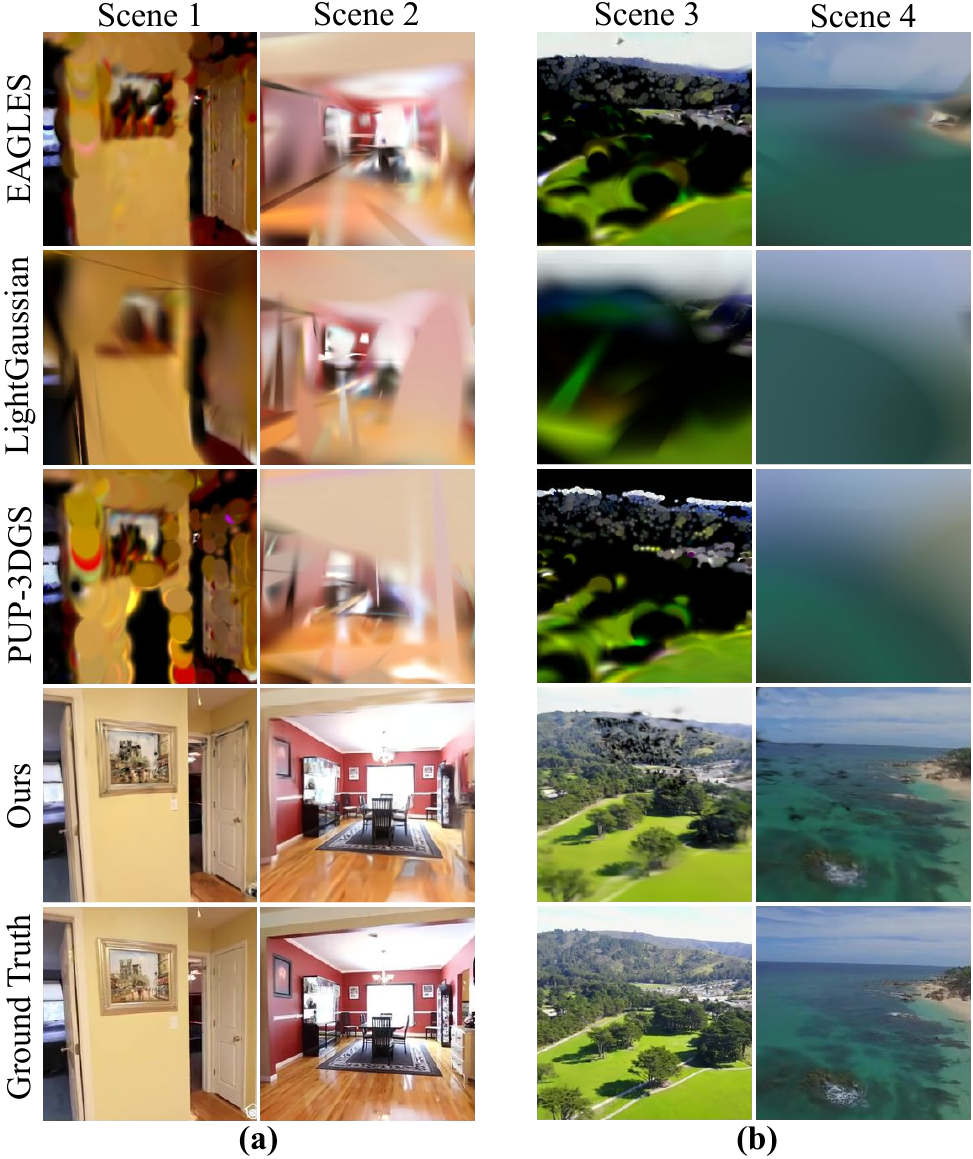}
\centerline{(i)}
\end{minipage}
\hfill
\begin{minipage}[t]{0.49\linewidth}
\centering
\includegraphics[width=0.93\columnwidth]{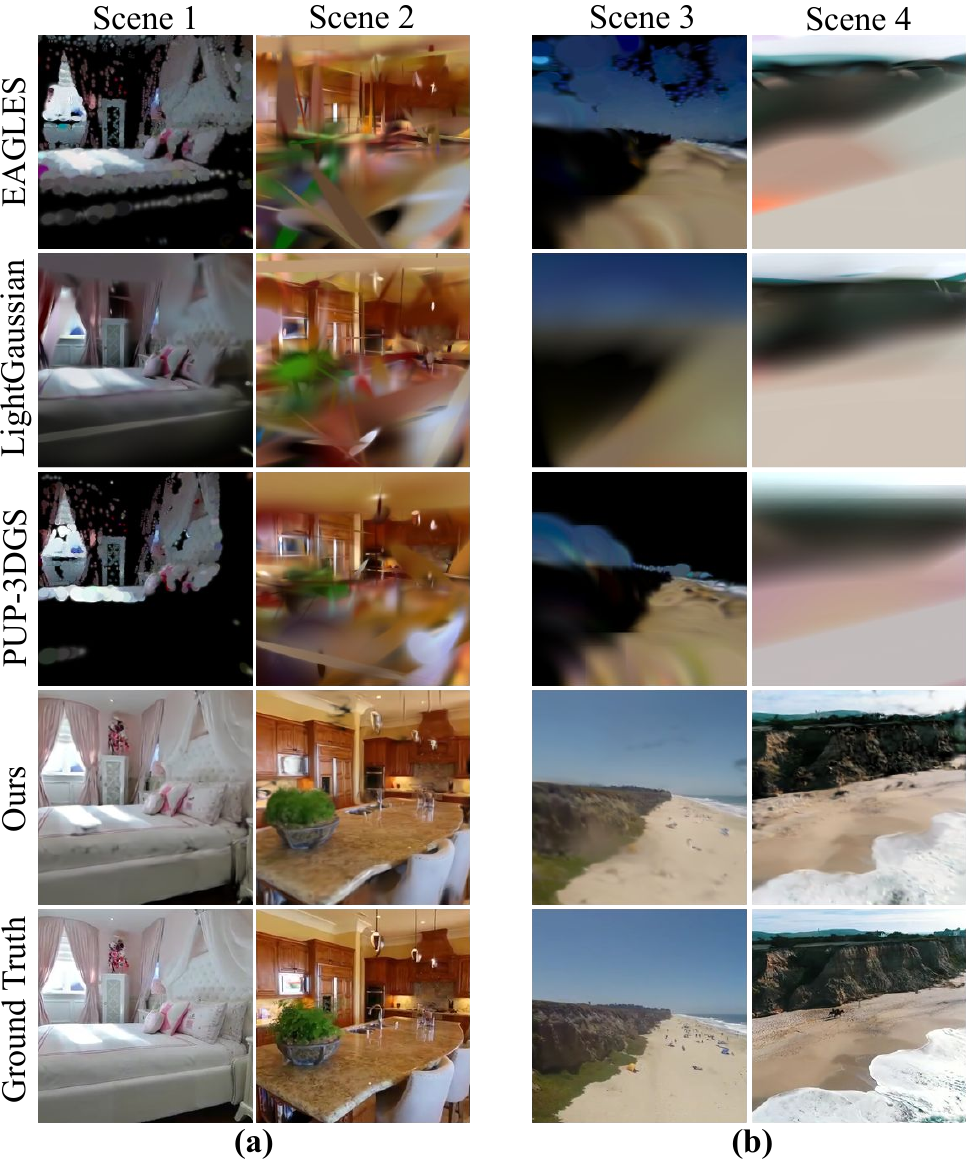}
\centerline{(ii)}
\end{minipage}

\vspace{0.3cm}

\begin{minipage}[t]{0.49\linewidth}
\centering
\includegraphics[width=0.95\columnwidth]{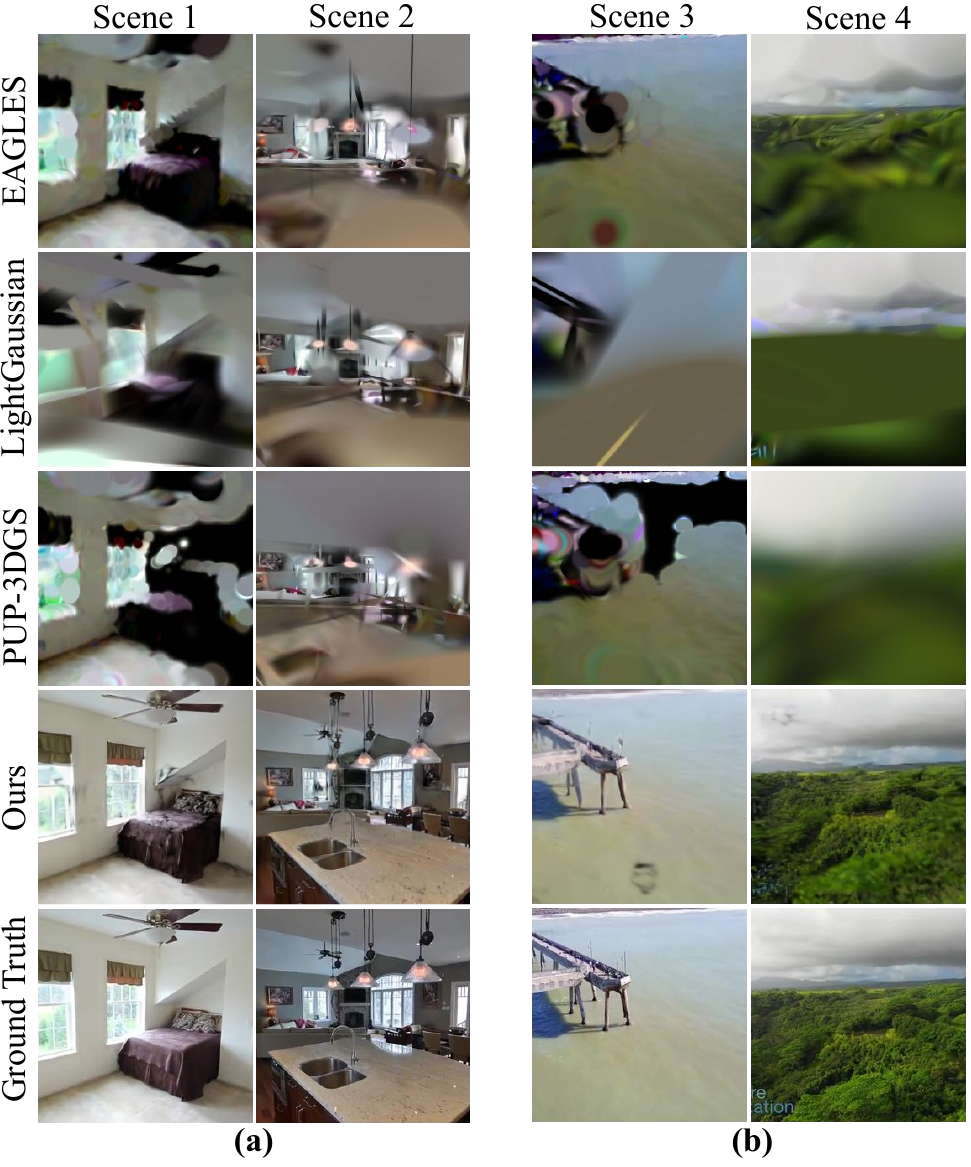}
\centerline{(iii)}
\end{minipage}
\hfill
\begin{minipage}[t]{0.49\linewidth}
\centering
\includegraphics[width=0.93\columnwidth]{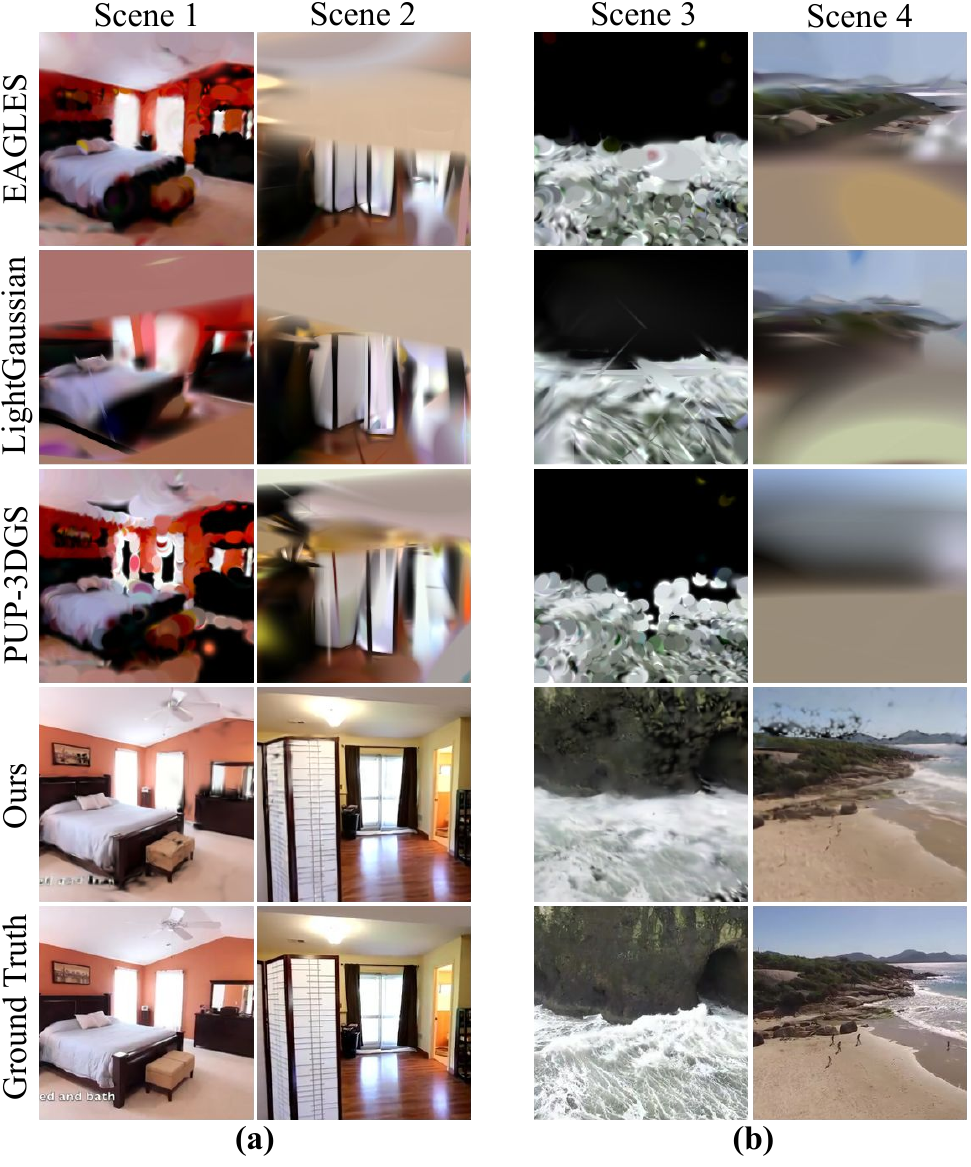}
\centerline{(iv)}
\end{minipage}
\caption{\textbf{Qualitative Comparisons with Finetuning.} Extended visual results for baselines that undergo per-scene fine-tuning after pruning on RE10K and ACID datasets. These figures highlight the persistent issue of "blobby" artifacts and geometric distortion that arise when non-adaptive pruning methods create voids, forcing remaining Gaussians to over-expand during optimization.}
\label{fig:ACID_RE10K_finetuning}
\end{figure*}

\noindent
We provide extended qualitative results for baseline pruning methods applied in the optimized (With Finetuning) regime. Figure \ref{fig:ACID_RE10K_finetuning} illustrate the qualitative outcomes when the remaining Gaussians from baseline methods are fine-tuned to convergence. Surprisingly, fine-tuning often yields minimal improvement or even \textbf{degrades} the visual quality compared to our one-shot result. This is attributed to the non-adaptive pruning of baselines, which creates empty \textbf{``voids''} by removing all Gaussians from certain spatial regions. During optimization, adjacent surviving Gaussians over-expand their scales to fill these voids, resulting in characteristic \textbf{``blobby'' artifacts} and a loss of fine high-frequency details. Our method, by explicitly retaining a minimal scaffold of Gaussians in every region via the sensitivity metric, avoids these severe distortions entirely.

\subsection{Baselines comparisons Without Finetuning.}
\label{ssec:woft}
\begin{figure*}[!htb]
\centering
\begin{minipage}[t]{0.49\linewidth}
\centering
\includegraphics[width=0.95\columnwidth]{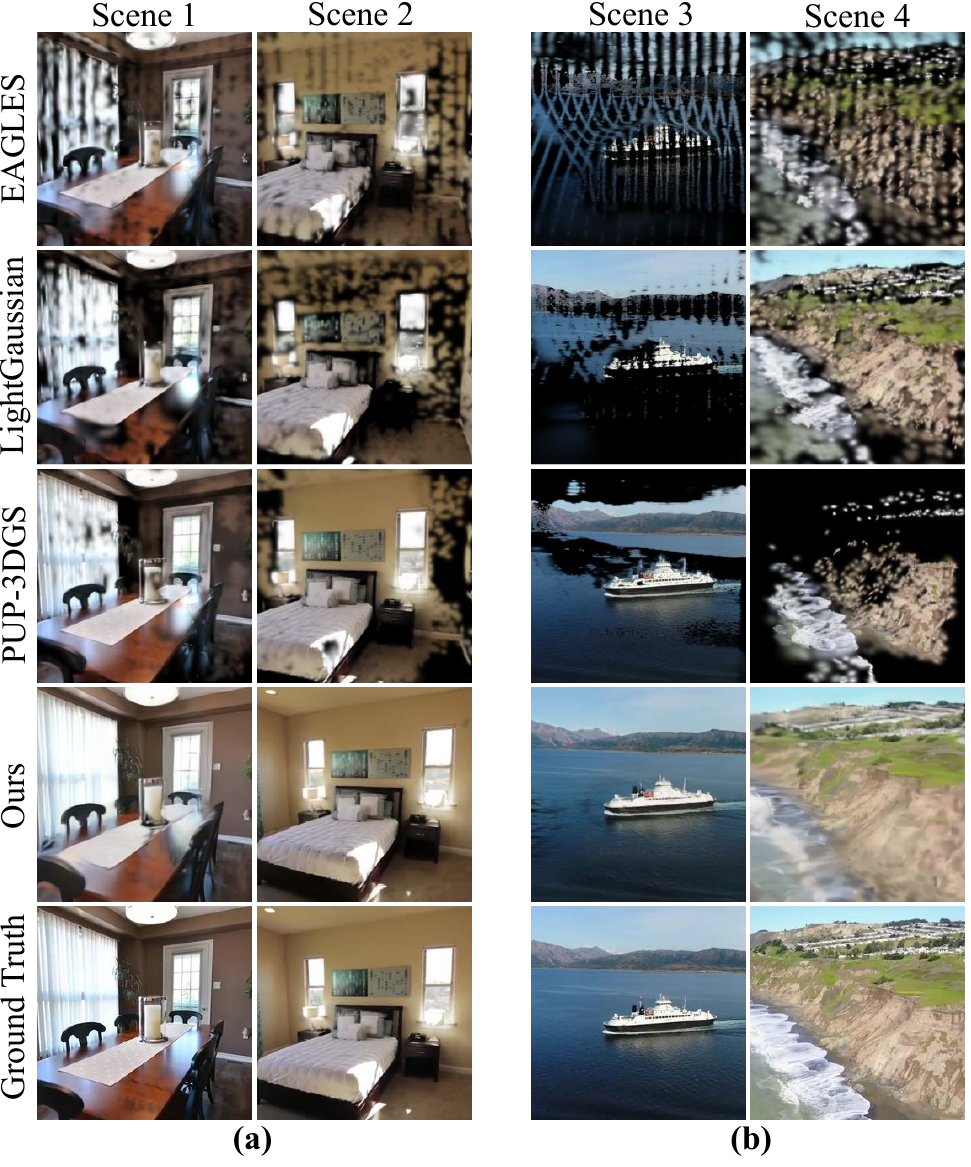}
\centerline{(i)}
\end{minipage}
\hfill
\begin{minipage}[t]{0.49\linewidth}
\centering
\includegraphics[width=0.93\columnwidth]{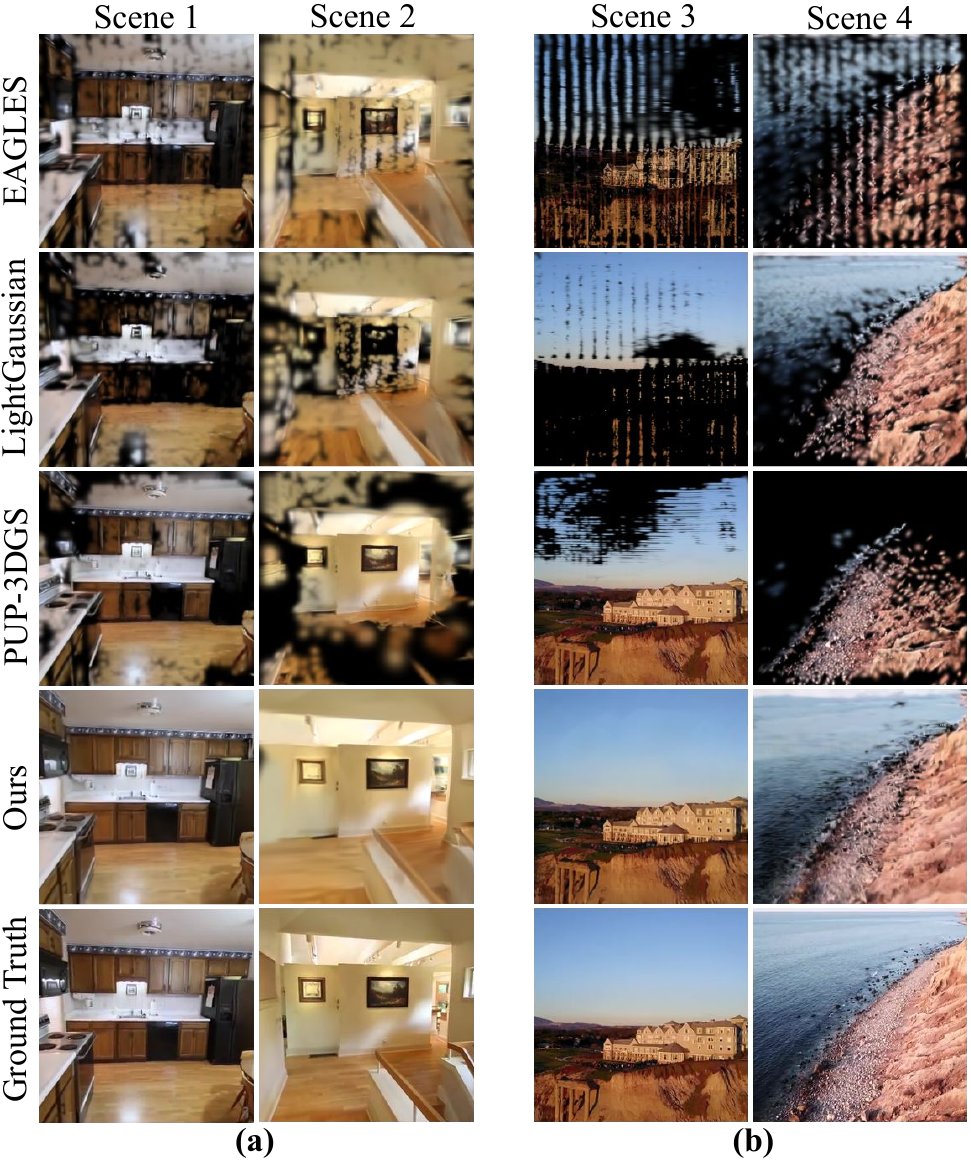}
\centerline{(ii)}
\end{minipage}

\vspace{0.3cm}

\begin{minipage}[t]{0.49\linewidth}
\centering
\includegraphics[width=0.95\columnwidth]{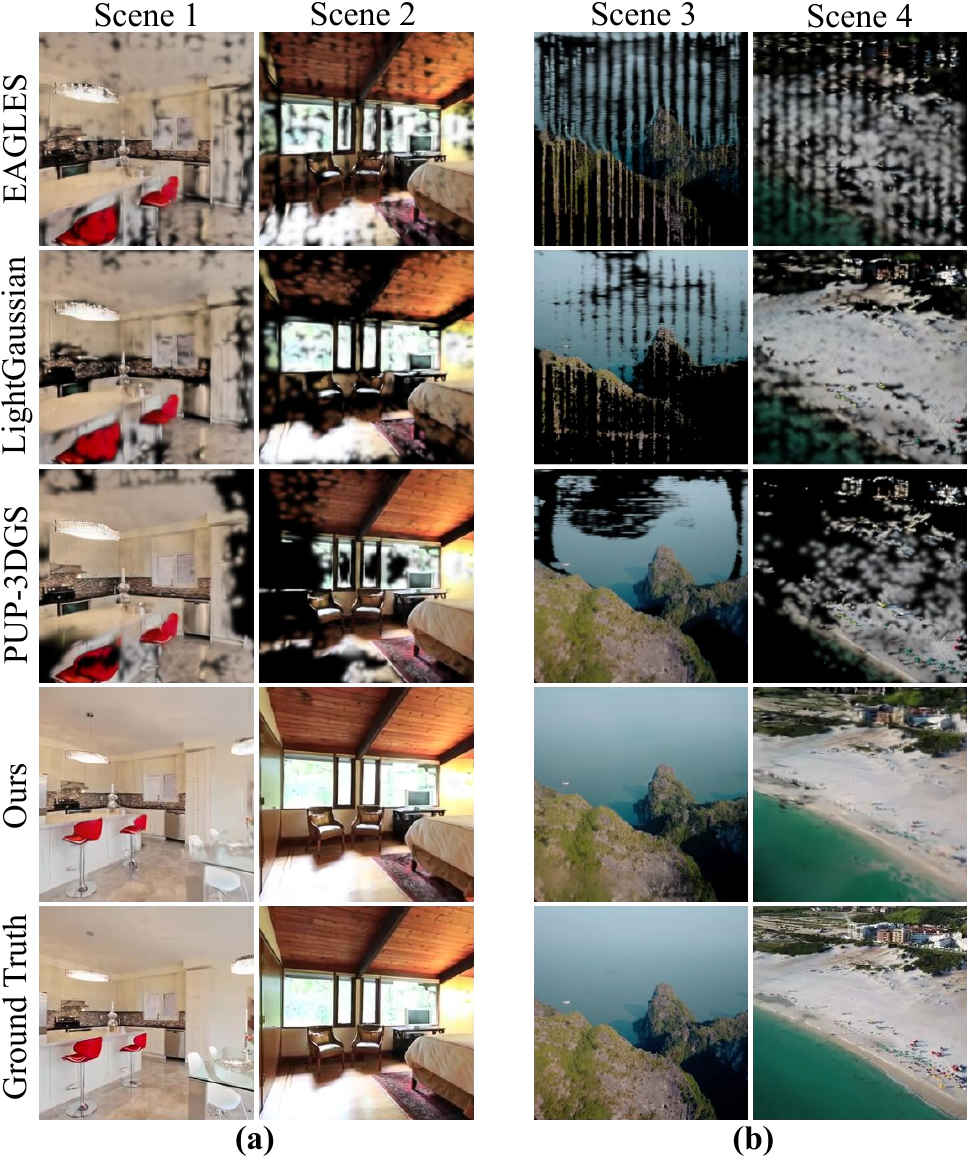}
\centerline{(iii)}
\end{minipage}
\hfill
\begin{minipage}[t]{0.49\linewidth}
\centering
\includegraphics[width=0.93\columnwidth]{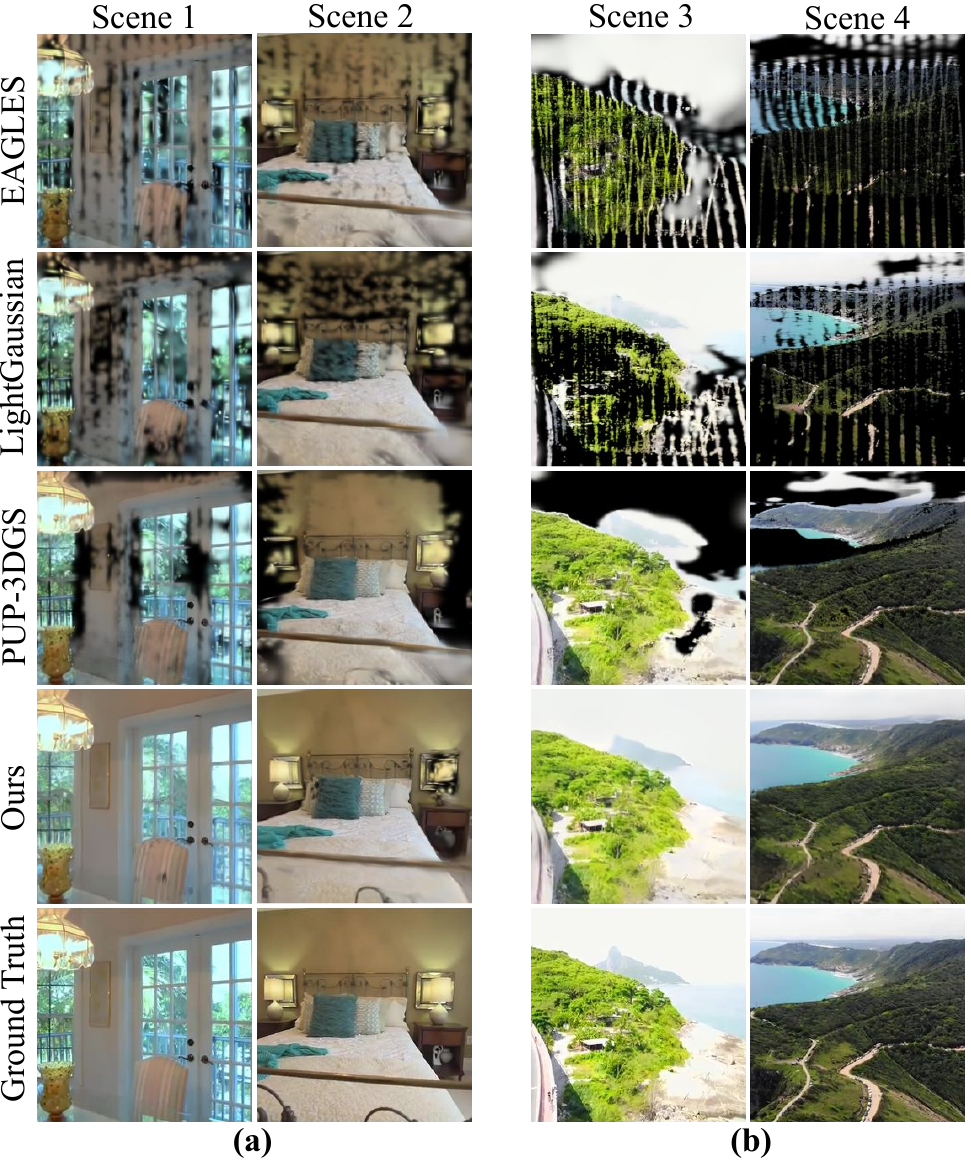}
\centerline{(iv)}
\end{minipage}
\caption{\textbf{Qualitative Comparisons Without Finetuning.} Extended visual results demonstrating the failure mode of baselines in the feed-forward setting. Non-adaptive pruning results in catastrophic coverage degradation, manifesting as severe "black patches" in novel view synthesis, especially at high sparsity levels.}
\label{fig:ACID_RE10K_wofinetuning}
\end{figure*}

\noindent
Figures \ref{fig:ACID_RE10K_wofinetuning} showcase the performance of our method against SOTA pruning baselines when applied in the intended feed-forward manner (no subsequent optimization). The results clearly demonstrate the catastrophic failure of non-adaptive pruning strategies. As the pruning strength increases from $\beta=0.4$ to $\beta=0.8$, baselines like \textit{EAGLES}, \textit{LightGaussian}, and \textit{PUP-3DGS} exhibit significant \textbf{coverage degradation}, resulting in large, visible \textbf{``black patches''} or unrepresented regions in the rendered novel views. In contrast, our \textbf{sensitivity-guided and budget-controlled} approach maintains superior structural coherence and scene coverage across all sparsity levels, confirming its ability to adaptively redistribute representational capacity.

\end{document}